\documentclass[10pt,letterpaper]{article}
\ifdefined\pdfminorversion\pdfminorversion=7\fi
\usepackage[T1]{fontenc}
\usepackage{times}
\usepackage[letterpaper,left=1.03in,right=1.03in,top=1.025in,bottom=1.045in,columnsep=0.25in]{geometry}
\usepackage{microtype}
\usepackage{graphicx}

\usepackage{booktabs}
\usepackage{natbib}
\usepackage{xcolor}
\usepackage{caption}
\usepackage{amsmath,amssymb,mathtools,amsthm}
\usepackage{enumitem}
\usepackage{placeins}
\definecolor{linkink}{HTML}{134B66}
\usepackage[unicode,hyperfootnotes=false,bookmarksnumbered=true,colorlinks=true,allcolors=linkink]{hyperref}
\ifdefined\pdftrailerid\pdftrailerid{}\fi
\ifdefined\pdfinfoomitdate\pdfinfoomitdate=1\fi
\ifdefined\pdfsuppressptexinfo\pdfsuppressptexinfo=15\fi
\setcitestyle{authoryear,round,citesep={;},aysep={,},yysep={;}}
\makeatletter
\renewcommand{\section}{\@startsection{section}{1}{\z@}{-9pt plus 2pt minus 1pt}{2pt}{\large\bfseries\raggedright}}
\renewcommand{\subsection}{\@startsection{subsection}{2}{\z@}{-7pt plus 1pt minus 1pt}{1.5pt}{\normalsize\bfseries\raggedright}}
\renewcommand{\paragraph}{\@startsection{paragraph}{4}{\z@}{1.4ex plus .2ex minus .2ex}{-.7em}{\normalsize\bfseries}}
\makeatother

\renewenvironment{abstract}{\par\centerline{\large\bfseries Abstract}\nobreak\smallskip\noindent\ignorespaces}{\par\medskip}
\title{Dual-Fovea Retrieval and the Role of Object Scale in Frozen Vision Encoders}
\newcommand{\AuthorNames}{Binhan Luo, Wenhua Nie, Ching-Wen Ma}
\newcommand{\AuthorLine}{Binhan Luo\textsuperscript{1}\qquad Wenhua Nie\textsuperscript{2}\qquad Ching-Wen Ma\textsuperscript{1,*}}
\newcommand{\AffiliationLines}{\textsuperscript{1}National Yang Ming Chiao Tung University\qquad \textsuperscript{2}National Taiwan University}
\newcommand{\ContactLine}{{\small\texttt{tarkoy.ai14@nycu.edu.tw}\quad\texttt{d13944014@ntu.edu.tw}\quad\texttt{machingwen@nycu.edu.tw}\par}{\small\textsuperscript{*}Corresponding author\par}}
\hypersetup{pdftitle={Dual-Fovea Retrieval and the Role of Object Scale in Frozen Vision Encoders},pdfauthor={\AuthorNames},pdfsubject={Research preprint},pdfkeywords={Image retrieval, object scale, frozen vision encoders, multi-view indexing, query-guided reranking}}
\author{\AuthorNames}
\date{}
\newcommand{\SubFovea}{\textsc{SubFovea}}
\newcommand{\ZoomRank}{\textsc{ZoomRank}}
\newcommand{\DualFovea}{\textsc{Dual-Fovea}}

\newcommand{\topic}[1]{\paragraph{#1}}

\newcommand{\widebody}[4][9]{\par\begingroup\centering\small\setlength{\tabcolsep}{2.4pt}
\begin{tabular*}{\linewidth}{@{\extracolsep{\fill}}#2@{}}\toprule
#3\\\midrule
#4
\bottomrule\end{tabular*}\par\endgroup}
\newcommand{\dftitle}[2]{\caption{#2}\label{#1}}
\begin{document}
\twocolumn[
\begin{center}
{\small\sffamily\color{linkink}\textbf{PREPRINT}\par}
\smallskip
{\fontsize{17}{19.5}\selectfont\bfseries Dual-Fovea Retrieval and the Role of Object Scale\\in Frozen Vision Encoders\par}
\medskip
{\large\bfseries\AuthorLine\par}
{\normalsize\AffiliationLines\par}
\ContactLine
\end{center}
\medskip
]

\begin{abstract}
A tight crop can reveal a small object to a frozen encoder or cut a large one in half. \DualFovea{} stores a global view and four crops chosen by weighted coverage, then uses the query to place three new crops in each of 50 shortlisted images. On four ILIAS vision--language tasks a fixed-width variant with 640 code bytes per image outperforms a static 21\,KiB grid at the cost of online reads. With equal reranking, the adaptive index leads a five-view wide grid by 6.47 mAP points on tiny targets and trails by 1.49 on large ones. A test on 64 logo queries supports this relative size effect on two encoders, although saliency peaks reproduce the trend. In an exploratory comparison, the adaptive index gains 1.46 and 1.09 points over peaks overall, but the gap on tiny logos nearly vanishes at equal window width.
\end{abstract}

\section{Introduction}
\label{sec:intro}
A shop sign can fill a photograph or occupy a few patches on a busy street. A tight crop can enlarge the distant sign and cut a word in half in the close-up. The gallery must choose what to store before it knows which sign a user will ask for.

A regular multiscale grid spends storage on every region. Encoding the full frame and two grids takes fourteen descriptors per image~\citep{choi2026patchify}. Can we keep a smaller index and look again once we have a query?

\DualFovea{} divides the work. \SubFovea{} (SF) chooses four complementary regions and stores them alongside the full frame. \ZoomRank{} (ZR) finds two query-specific peaks in each shortlisted image and re-encodes three crops. Both stages use the same frozen encoder. On two image tasks, extracting crops from a source already reduced to 224 pixels retains 77--80\% of the gain over a single view.
\begin{figure}[!t]
\centering\includegraphics[width=\linewidth,trim=0 0 0 15bp,clip]{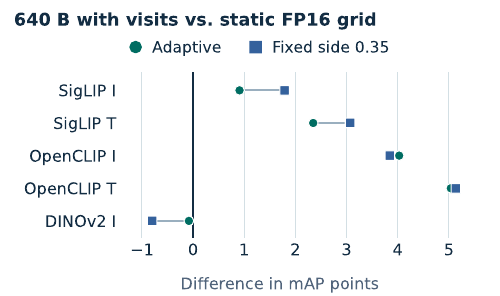}
\caption{Five views (640 bytes) with ZR versus fourteen static FP16 views. Positive differences favor the compact index. The static grid uses 21\,KiB per image for SigLIP and OpenCLIP and 28\,KiB for DINOv2. I and T denote image and text queries. Points use the displayed scores in Table~\ref{tab:guidance}B.}\label{fig:memory}
\end{figure}
\paragraph{What the smaller index buys.}
With 128-byte product codes the index takes 640 bytes per image, excluding shared codebooks and originals. This is $1/33.6$ of the 21\,KiB static grid payload on two vision--language encoders. The price is a second pass over 50 candidates. A missed photograph stays out of reach. Given the same second pass and 2.8 times as much vector storage, the larger FP16 grid leads on ten of eleven paired tasks.

\paragraph{Why re-encoding helps.}
On DINOv2-L, using a 224-pixel source for all crops still beats a single 518-pixel view by 8.58 points on ILIAS image queries. To study how the method chooses those crops, we compare four greedy selections with alternating medoid updates under the same objective and center rule. With static centering, twenty restarts recover the gap to greedy in four vision--language tasks at the level of point estimates. This suggests sensitivity to initialization.

\paragraph{Where placement matters.}
We ask two questions. Does narrowing the window help more on tiny objects? Does coverage add anything over placing narrow windows at saliency peaks? On 64 logo queries the rules share a size trend but differ in overall ranking. We trace the difference on ILIAS by exchanging candidate lists and first-pass scores between the two methods. Separately, query guidance gains 0.75--2.40 points over saliency on fixed lists.

\section{Related Work and the Retrieval Budget}
\label{sec:setup}
\topic{Two costs of seeing more detail.}
Each extra view in the index adds a descriptor to every gallery image. Each visit at search time requires reading one candidate and encoding four inputs. We compare layouts at the same visit budget, then compare visit rules on the same candidate list.

\topic{Which regions enter the index?}
Regional pooling and attentive local features preserve spatial information in a gallery~\citep{tolias2016particular,noh2017large}. Late interaction can retain many descriptors per item and combine token-level matches~\citep{khattab2020colbert,faysse2025colpali}. We count a stored view as one vector from an independently encoded image or crop. Patchify~\citep{choi2026patchify} encodes regular grids at several scales and takes the best match to a single query vector. We retain this scoring rule and ask where to put four windows.

For text retrieval, MINER~\citep{alquwayfili2026miner} combines a full frame, a center crop and four corner crops. It blends the global and best regional scores and corrects for local density with two-sided CSLS. Our Wide control adopts its four corner windows of side 0.60. To keep five views and identical scoring across layouts, we omit the center and use a maximum without CSLS. This tests the geometry. We have no head-to-head result against the complete MINER system.

\topic{Query-guided crops.}
LARE~\citep{alquwayfili2026lare} extracts crops from low-attention regions. Our offline rule favors unusual patches that attract attention and discounts those already represented. Both place windows before seeing a query.

Candidate re-encoding offers a different use of computation. \citet{meivar2026beyond} use object proposals whose features can be cached across queries. ELIP~\citep{zhan2025elip} learns to condition the candidate encoder on text prompts. Guided visual search also aids visual question answering~\citep{wu2024vstar}. In ZR an image or text query determines the crop coordinates. Two queries can therefore require different pixels from the same candidate. This flexibility incurs fresh reads and encoding even when the gallery index is unchanged.

\topic{Reusing stored descriptors.}
SuperGlobal~\citep{shao2023superglobal} refines global features. AMES~\citep{suma2024ames} learns to match asymmetric sets of local descriptors. Our timing and accuracy controls include a frozen-feature adaptation of SuperGlobal, database augmentation, query expansion and reciprocal reranking~\citep{arandjelovic2012three,zhong2017reranking,radenovic2019finetuning}. The comparisons concern reuse of stored descriptors under our protocol. They do not rank the original learned matchers.

\topic{Encoders and evaluation.}
We evaluate 22 retrieval tasks on six frozen encoders, including SigLIP and SigLIP2, OpenCLIP trained on DataComp and DINOv2 with registers~\citep{gadre2023datacomp,zhai2023siglip,oquab2024dinov2,darcet2024registers,tschannen2025siglip2}. The primary score is full-ranking mean average precision (mAP). We use product quantization (PQ)~\citep{jegou2011product} where specified.

The index selects regions by weighted coverage. We use AP only to evaluate the resulting rankings.

\section{Dual-Fovea Retrieval with a Frozen Encoder}
\label{sec:method}
\begin{figure*}[!t]
{\small\renewcommand{\arraystretch}{1.12}\setlength{\tabcolsep}{3.2pt}
\begin{tabular*}{\linewidth}{@{\extracolsep{\fill}}p{.207\linewidth}p{.316\linewidth}p{.414\linewidth}@{}}
\toprule
Method & Gallery evidence & Role of the query\\\midrule
Patchify & Global and regular grid views & Selects the best stored view.\\
MINER & Global and five fixed regions & Blends scores and adjusts for local density.\\
LARE & Global and low-attention crops & Scores global and regional evidence.\\
SuperGlobal & Global features & Refines query and top-ranked representations.\\
AMES & Compressed local descriptor sets & Matches sets with a learned transformer.\\
ELIP & Shortlisted photographs & Guides re-encoding with learned prompts.\\
Beyond Resolution & Query-independent object boxes & Uses the best re-encoded region score.\\
\textbf{Dual-Fovea} & Full frame and four coverage crops & Places three new crops, keeping the stored score whenever it is higher.\\
\bottomrule
\end{tabular*}\par}
\medskip
\centering\includegraphics[width=\linewidth]{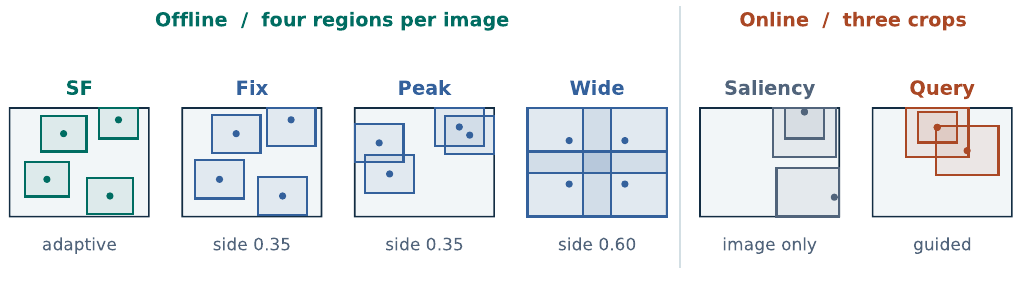}
\caption{Top, how different retrieval systems use the query. Their evaluation protocols differ. Bottom left, four stored windows per layout for one DAVIS frame. Bottom right, the three online windows on a different image, an ILIAS candidate for an image query. We plot recorded SigLIP coordinates, shifting windows at the boundary. Only SF and the query-guided windows are used in the full method.}\label{fig:design}
\end{figure*}
\topic{SubFovea chooses complementary crops.}
For each gallery image we store a global embedding and four crop embeddings. Each encoder input is $224\times224$. In the full frame, patch $i$ has feature $f_i$, normalized center $u_i$ and attention $a_i$ from the global readout. Let $r_i=1-\langle\hat f_i,\widehat{\sum_j f_j}\rangle$ measure how unusual it is within the image. Hats denote unit length. Min--max scale attention and rarity separately within the image (constant fields map to zero) and set $w_i=a_i^{0.25}r_i^{0.75}$.

Nearby patches can represent one another if their features agree. We use the affinity
\begin{equation}\label{eq:fl}
 A_{ij}=[\langle\hat f_i,\hat f_j\rangle]_+
 \exp\!\left(-\frac{\|u_i-u_j\|^2}{2(0.15)^2}\right),
\end{equation}
where $[x]_+=\max(x,0)$. For anchors $S$, let $c_i=\max_{j\in S}A_{ij}$, initially zero. The weighted facility-location objective $F(S)=\sum_i w_i c_i$ is monotone and submodular. At each step choose the unused $j$ with largest total gain $\sum_i\rho_i(j)$, where
\[
 \rho_i(j)=w_i[A_{ij}-c_i]_+ .
\]
For a positive total, normalize the gains to sum to one before updating $c$. Use them for the weighted mean $\mu$ and covariance $\Sigma$ of patch centers. Place the crop at $\mu$ with side fraction
\[
 s=\operatorname{clip}(2.8\sqrt{\lambda_{\max}(\Sigma)},0.28,0.52).
\]
Previously covered patches have little influence on this center. If the gain vanishes, use the anchor and side 0.28. Repeat for four anchors, then encode the crops from the original image. The greedy $1-1/e$ guarantee~\citep{nemhauser1978analysis} concerns anchor coverage alone. Neither crop geometry nor retrieval quality inherits the bound.

Scale enters through the spread of the newly covered patches. A tight group gives a smaller window. A diffuse group expands the window up to side 0.52. This spread estimates the extent of the selected evidence, with no access to object boxes.

\topic{ZoomRank chooses where to look again.}
With a unit image or text query $q$, rank each image $n$ by the best stored inner product $s_1(q,n)=\max_v\langle q,v_{nv}\rangle$, where $v_{nv}$ is its $v$-th view. Stored vectors are unit length before compression. The default search retains the length of each quantized reconstruction. For each of the first 50 images, reopen the original and obtain a grid of unit descriptors $d_i$ in one pass. Each uses the encoder's global readout restricted to a $3\times3$ neighborhood of patch keys plus prefix keys. Earlier layers keep their global context (Appendix~\ref{app:protocol}).

Smooth $\langle q,d_i\rangle$ with a $3\times3$ mean and replicated borders. Choose the highest peak and then the highest remaining peak at Chebyshev distance at least three cells. Crop at side fractions 0.45 and 0.28 at the first peak and 0.45 at the second. Encode each crop with the same frozen model. With their unit descriptors $\psi_{nz}$, use RawMax
\begin{equation}\label{eq:rawmax}
 s_2(q,n)=\max\{s_1(q,n),\max_{1\leq z\leq 3}\langle q,\psi_{nz}\rangle\}.
\end{equation}
Reorder the first 50 and retain the full tail. A new crop cannot admit a missed image.

\topic{Accounting for a second look.}
With $N$ images and $b$ bytes per descriptor, the index payload is $5Nb$. Each query requests 50 localization passes and 150 crop encodings. Increasing the number of visits can change more ranks. It leaves the original index and initial ordering unchanged. Better crop placement can help a positive or its competitors, so an increase in similarity need not improve average precision.

\begin{table*}[!t]
\centering
\dftitle{tab:budget}{First-pass and final mAP in percent, averaged equally over five ILIAS tasks. All layouts use FP16 views. The last row increases the descriptor budget by a factor of 2.8. Differences in the text use unrounded scores, in mAP points.}
\widebody[9]{lrrrrrr@{\hspace{12pt}}rrrrr}{& &\multicolumn{5}{c}{First pass}&\multicolumn{5}{c}{After query-guided visits}\\\cmidrule(lr){3-7}\cmidrule(lr){8-12}Index & Views & Tiny & Small & Medium & Large & All & Tiny & Small & Medium & Large & All}{%
L1 & 5 & 26.86 & 45.11 & 59.00 & 72.63 & 56.01 & 39.89 & 60.17 & 70.14 & 76.25 & 66.02 \\
Wide & 5 & 30.29 & 48.91 & 62.78 & 75.07 & 59.37 & 42.87 & 62.45 & 71.61 & 77.13 & 67.98 \\
Fix & 5 & 44.69 & 61.46 & 70.08 & 73.85 & 67.50 & 48.60 & 66.04 & 73.96 & 76.27 & 70.96 \\
\textbf{SF} & 5 & 46.07 & 61.21 & 69.47 & 73.06 & 67.32 & 49.34 & 66.27 & 73.57 & 75.64 & 70.88 \\
\midrule L2 & 14 & 41.92 & 58.90 & 68.41 & 74.69 & 66.34 & 50.13 & 66.66 & 73.50 & 76.45 & 71.53 \\
}
\end{table*}
\begin{figure*}[!t]
\noindent\begin{minipage}[c]{.49\linewidth}
\includegraphics[width=\linewidth]{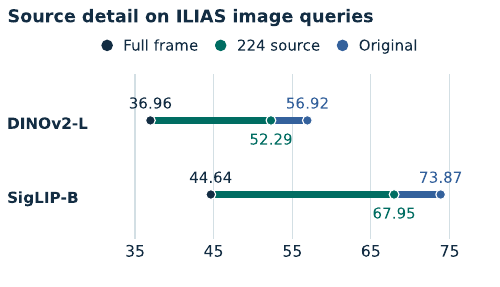}
\end{minipage}\hfill
\begin{minipage}[c]{.49\linewidth}
\includegraphics[width=\linewidth]{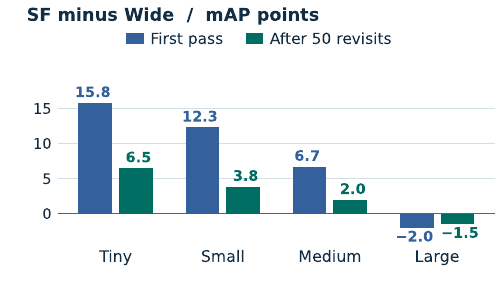}
\end{minipage}\par
\caption{Left, mAP for one 224-pixel view, then SF with ZR using either a 224-pixel source or the original photograph. Right, the SF lead over Wide on Core before and after ZR. Both banks receive the same visit budget.}\label{fig:scale}
\end{figure*}

\section{Retrieval with Five Stored Views}
\label{sec:results}\label{sec:res_canonical}
\topic{Protocol.}
ILIAS Core~\citep{kordopatis2025ilias} has 4,715 gallery images, 1,232 image queries and 1,000 text queries. We use SigLIP-B and OpenCLIP-L for both query types and DINOv2-L for images. Each bank stores the full frame. L1 adds four quadrants, Wide four overlapping corners at side 0.60, and L2 the cells of both a $2\times2$ and a $3\times3$ grid. Fix retains the proposed SF centers at side 0.35. Each index admits its own 50 candidates for ZR.

\topic{Measuring scale.}
We group positive gallery images by the fraction of the frame occupied by the annotated target. The cut points are approximately 6.88\%, 13.53\% and 27.30\%. We retain all negatives, ignore positives outside the group and omit queries without a positive in it. Groups can overlap in queries. All uses every positive and cannot be recovered by averaging group means (Appendix~\ref{app:objectscale}).

\topic{What survives at 224 pixels?}
We downsample the source once, then extract every crop from that bitmap. On DINOv2-L the gain retained is $(52.29-36.96)/(56.92-36.96)=76.8\%$. For SigLIP-B it is about 80\%. The 52.29 result still beats a single 518-pixel encoding (43.71) by 8.58 points. Reading fourteen views from that single pass also gives 43.71. Cropping changes framing, context and the number of tokens covering a target even with no new pixels (Appendix~\ref{app:shortnative}).

Separately, SF with ZR leads native single views on 21 of 22 correlated endpoints. The loss on SigLIP-SO text coincides with a 16-token context limit. Patch size and checkpoint can also differ (Table~\ref{tab:app_native_highres}).

\topic{What a static comparison can hide.}
Across ten ILIAS tasks on six encoders, replacing static L2 with SF gains 0.47 points on average. Visiting the shortlist adds 3.35 more. The 3.82-point gain thus combines a smaller index with extra query time. On the twelve Oxford and Paris tasks~\citep{radenovic2018revisiting}, the same system trails static L2 by 1.40 points (Appendix~\ref{app:canonical}).

For the five matched tasks in Table~\ref{tab:budget}, SF starts 15.77 points ahead of Wide on Tiny. Wide recovers much of the gap but finishes 6.47 points behind. On Large it finishes 1.49 ahead. Across eleven paired tasks, SF with ZR leads each five-view grid on all eleven point estimates. Six per grid pass Holm correction~\citep{holm1979simple}, including all five ILIAS comparisons (Table~\ref{tab:app_recall_oracle}).

\begin{table*}[!t]
\centering
\dftitle{tab:grid}{ILIAS Core. A compares first-pass mAP at fixed side. The first three scores use static local centering at side 0.35. $F_{\rm KM}/F_{\rm G}$ is the coverage ratio. The last two columns give G minus KM with the anchor as center. In B, R50 denotes recall at 50. Stars mark adjusted $p<0.05$ within the respective families. All differences precede rounding.}
\widebody[9]{lrrrrrr}{\multicolumn{7}{@{}l}{\textbf{A}\quad Alternating $k$-medoids (KM), four-step greedy (G), and best objective of 20 KM starts}\\
Task & KM & G & Best20 & $F_{\rm KM}/F_{\rm G}$ & G $-$ KM at 0.35 & G $-$ KM at 0.45}{%
SigLIP I & 69.13 & 71.39 & 71.66 & 0.950 & +1.86$^{*}$ & +1.69$^{*}$ \\
SigLIP T & 62.75 & 64.72 & 64.82 & 0.950 & +2.23$^{*}$ & +1.87$^{*}$ \\
OpenCLIP I & 75.80 & 76.93 & 77.22 & 0.960 & +1.42$^{*}$ & +0.99$^{*}$ \\
OpenCLIP T & 71.22 & 71.97 & 72.30 & 0.960 & +1.27$^{*}$ & +1.02$^{*}$ \\
DINOv2 I & 51.76 & 51.94 & 51.92 & 0.962 & +0.03 & -0.34 \\
}
\smallskip
\widebody[9]{lrrrrrr@{\hspace{12pt}}rrr}{\multicolumn{7}{@{}l}{\textbf{B}\quad FP16 mAP after ZR}&\multicolumn{3}{c}{PQ, Fix $-$ Peak}\\
Task & L1 & Wide & Fix & F45 & \textbf{DF} & L2 & $\Delta$first & $\Delta$R50 & $\Delta$final}{%
SigLIP I & 67.49 & 71.23 & 74.69 & 74.01 & 73.87 & 75.23 & +2.86$^{*}$ & +1.80$^{*}$ & +1.55$^{*}$ \\
SigLIP T & 63.58 & 66.27 & 69.00 & 68.83 & 68.23 & 69.54 & +1.85$^{*}$ & +2.35$^{*}$ & +0.85 \\
OpenCLIP I & 74.60 & 76.81 & 80.15 & 79.62 & 80.39 & 80.41 & +1.50$^{*}$ & +2.10$^{*}$ & +1.67$^{*}$ \\
OpenCLIP T & 70.07 & 72.45 & 74.99 & 74.58 & 74.98 & 74.44 & +0.91 & +1.12 & +0.82 \\
DINOv2 I & 54.37 & 53.15 & 55.99 & 54.06 & 56.92 & 58.05 & +1.46$^{*}$ & +2.44$^{*}$ & +1.71$^{*}$ \\
}
\end{table*}
\begin{figure*}[!t]
\centering\includegraphics[width=.91\linewidth]{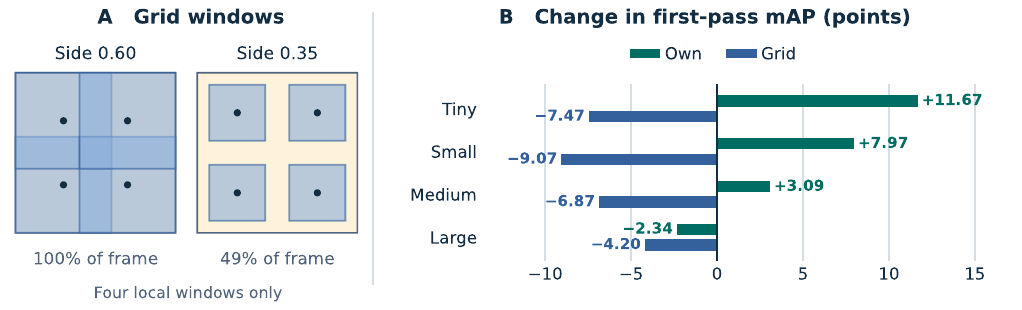}
\caption{An exploratory first-pass comparison in FP16. Own uses SF centers. Grid starts at the quadrant centers. Shrinking windows from 0.60 to 0.35 gains 11.67 points on Tiny with SF centers (Own) and loses 7.47 with Grid, a 19.14-point contrast. The grid leaves a central gap on each axis. The contrast falls to 13.90 against centers from other images. Window displacement and overlap also change (Appendix~\ref{app:placement}).}\label{fig:placement}
\end{figure*}

\section{Why Use Four Greedy Selections?}
\label{sec:res_offline}

\topic{Hold the objective and center rule fixed.}
With $d_{ij}=1-A_{ij}$ the weighted medoid cost is $\sum_i w_i-F(S)$. This gives two ways to solve the same problem. KM alternates assignment and medoid updates. We report the mean of three $D^2$ starts. Greedy selects four anchors in sequence. To compare them fairly we apply either direct anchor centers or the same static weights $w_i A_{ij}$ to both.

KM stopped before the 15-step limit on every image, yet reached lower coverage than greedy on 89--98\% of images (Table~\ref{tab:offline_disentangle}). With direct centers, greedy leads on all four vision--language tasks at both sizes (Holm $p\leq0.0030$). With static weights at 0.35, three of four pass correction. Choosing the highest $F$ among twenty starts recovers all four static-readout point estimates. This suggests sensitivity to initialization. It does not establish equal cost, global optimality or equivalence.

\topic{What placing the crop adds.}
With the same greedy anchors at side 0.35, marginal weights add 0.05--0.19 first-pass points over static weights. All five intervals span zero (Appendix~\ref{app:centers}). A larger effect comes from suppressing weak assignments. With hard ownership fixed, dropping weights below affinity 0.01 adds 2.47--4.50 points on the four vision--language tasks (Table~\ref{tab:cut}).

\topic{What coverage adds over saliency peaks.}
Fix (side 0.35) averages 70.96 with ZR versus 70.88 for adaptive DF. F45 uses 0.45. Peak selects separated saliency maxima. At 640 bytes and side 0.35, Fix gains 0.82--1.71 points over Peak. Only the three image gains pass correction. The Tiny mean is +0.03 (Table~\ref{tab:sizeother}). With centering held fixed, coverage improves first-pass mAP at both center rules on DINOv2-L. On SigLIP-B, recentering helps even for peaks (Appendix~\ref{app:selectors}).

\begin{table*}[!t]
\centering
\dftitle{tab:guidance}{ILIAS Core mAP. A fixes the FP16 SF list and scoring query. Counts compare Q with Sal. Intervals are pointwise 95\%. B reports static L2 payload and mAP, then PQ scores at 128 bytes per view. DF includes ZR. The Fix column comes from the original storage comparison, separate from the Peak control in Table~\ref{tab:grid}B.}
\widebody{lrrrrcrrr}{\multicolumn{9}{@{}l}{\textbf{A}\quad Change only the localization map for three crops on each candidate}\\
Task & No visit & Wrong & Sal & Q & Q $-$ Sal & Better & Tied & Worse}{%
SigLIP I & 70.27 & 70.69 & 71.96 & 73.85 & $+1.89\,[1.36,2.43]$ & 403 & 576 & 253 \\
SigLIP T & 63.63 & 64.45 & 65.85 & 68.25 & $+2.40\,[1.69,3.13]$ & 379 & 376 & 245 \\
OpenCLIP I & 76.98 & 77.48 & 78.94 & 80.39 & $+1.46\,[0.96,1.96]$ & 368 & 590 & 274 \\
OpenCLIP T & 72.02 & 72.97 & 74.24 & 74.99 & $+0.75\,[0.22,1.32]$ & 285 & 448 & 267 \\
DINOv2 I & 53.73 & 55.04 & 55.73 & 56.92 & $+1.19\,[0.69,1.70]$ & 450 & 379 & 403 \\
}
\smallskip
\widebody{lrrrrrr}{\multicolumn{3}{@{}l}{\textbf{B}\quad Static grid}&\multicolumn{3}{c}{Five views, 640 bytes}&\multicolumn{1}{c}{1,792 bytes}\\
Task & L2 KiB & L2 FP16 & SF PQ & DF PQ & Fix PQ+ZR & L2 PQ+ZR}{%
SigLIP I & 21 & 70.19 & 67.00 & 71.10 & 71.98 & 71.73 \\
SigLIP T & 21 & 63.73 & 59.61 & 66.08 & 66.80 & 66.78 \\
OpenCLIP I & 21 & 74.51 & 73.47 & 78.54 & 78.36 & 78.27 \\
OpenCLIP T & 21 & 68.36 & 65.99 & 73.40 & 73.50 & 72.39 \\
DINOv2 I & 28 & 54.90 & 52.35 & 54.82 & 54.10 & 55.44 \\
}
\end{table*}
\begin{figure*}[!t]
\centering\includegraphics[width=.84\linewidth]{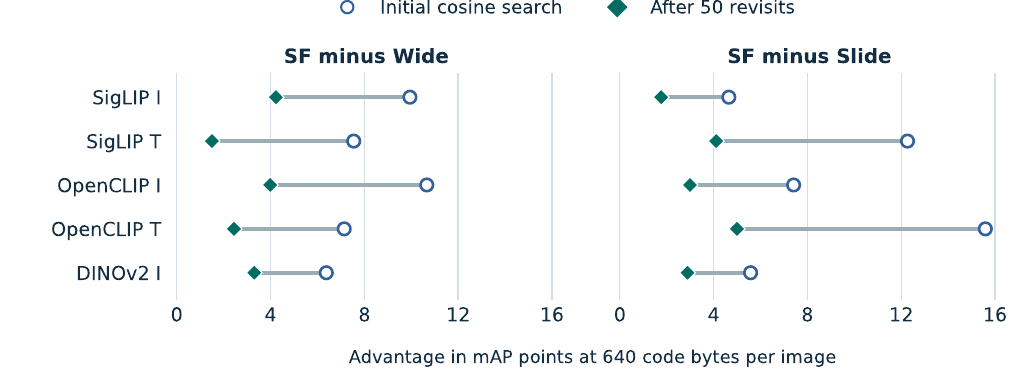}
\caption{Expanded ILIAS with 50,000 CC3M distractors~\citep{sharma2018cc3m}. Here we search by cosine on reconstructed views. SF and Wide store five 128-byte codes each. Slide stores ten 64-byte codes. All spend 640 bytes. Each index visits its own top 50. Both grids gain more from ZR, yet SF finishes 1.50--5.00 points ahead. The ten final contrasts are post hoc and condition on one fit per bank (Table~\ref{tab:follow_expanded}).}\label{fig:recovery}
\end{figure*}

\section{What the Second Pass Buys and What It Costs}
\label{sec:res_online}

\topic{How much does the query add?}
Wrong uses a same-modality query whose target is absent. Sal uses image saliency. Q uses the actual query. Only the map changes. The true query scores every crop. Q gains 0.75--2.40 points over Sal and 1.88--3.80 over Wrong. All five per family pass correction (Table~\ref{tab:follow_guidance}). On OpenCLIP text, 285 queries improve over Sal and 267 lose. Boundary shifts can duplicate crops, so Q might help by reducing overlap.

A single 448-pixel view of each admitted candidate uses 1.10--1.12 times the operations of ZR but trails it by 2.31--4.54 points on these tasks (Appendix~\ref{app:checkguidance}).

\topic{What fits in 640 bytes?}
Fix with ZR beats static L2 FP16 on four vision--language tasks with $1/33.6$ of the vector payload. The four original adjusted $p$ values are 0.0010. A later check grouping image queries by instance retains these decisions (Appendix~\ref{app:history}). Adaptive DF passes on three of five tasks. With PQ and ZR on both sides, L2 leads DF on three estimates and one after correction (Table~\ref{tab:sourcecheck}).

Within SF, ZR narrows the aggregate gap between FP16 and PQ by 42.59\%. Only one task recovers over half. Replacing the shortlist and tail first leaves 68--86\% of the residual attributable to the stored score in RawMax along that path (Table~\ref{tab:pqpath}).

\begin{table*}[!t]
\centering
\dftitle{tab:litw}{Logo retrieval. First-pass and final mAP after visiting each bank's own top 50. Each bank stores five FP16 views. Fix keeps SF centers at side 0.35. Peak uses four separated saliency maxima at the same side. All includes intermediate sizes.}
\widebody{llrrrrrr}{Encoder&Bank&Tiny first&Tiny final&Large first&Large final&All first&All final}{%
SigLIP-B & SF & 63.25 & 64.08 & 73.92 & 75.52 & 68.25 & 68.97 \\
 & Fix & 62.06 & 62.43 & 76.82 & 78.16 & 67.72 & 68.12 \\
 & Peak & 61.63 & 62.43 & 72.70 & 72.72 & 66.64 & 67.51 \\
 & Wide & 55.59 & 57.56 & 84.31 & 82.73 & 62.82 & 64.24 \\
\midrule DINOv2-L & SF & 13.56 & 14.10 & 23.09 & 22.84 & 18.32 & 18.84 \\
 & Fix & 13.13 & 13.57 & 22.68 & 23.25 & 17.88 & 18.39 \\
 & Peak & 13.19 & 13.54 & 19.02 & 22.13 & 17.23 & 17.75 \\
 & Wide & 12.98 & 13.36 & 23.07 & 25.91 & 17.24 & 17.91 \\
}
\end{table*}
\smallskip
\begin{figure*}[!t]
\centering\includegraphics[width=.97\linewidth]{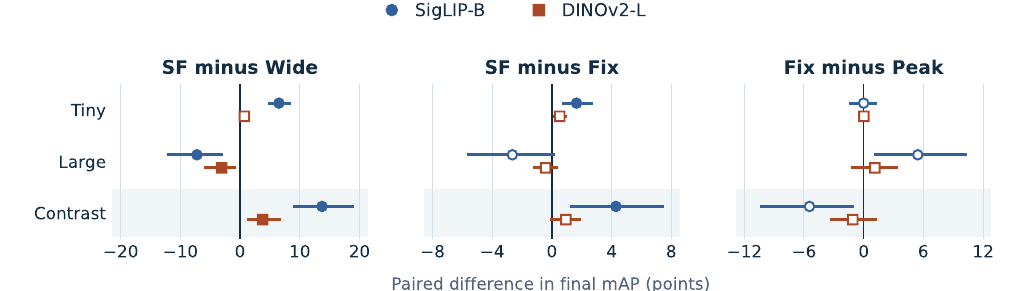}
\caption{Differences after ZR in mAP points. Contrast is the Tiny difference minus the Large difference. Axes differ. Intervals are pointwise 95\%. Filled markers pass Holm correction within six tests in each of the first two panels and eight in the third, including the two overall comparisons (Tables~\ref{tab:litwtests} and~\ref{tab:peakfinal}).}\label{fig:litweffects}
\end{figure*}

\section{Testing the Scale Prediction on a New Gallery}
\label{sec:transfer}
\topic{Hold query identity fixed.}
The ILIAS groups overlap but have different query sets. On Logos in the Wild~\citep{tuzko2018}, we search 8,177 full images using 64 logo crops from separate photographs. Every query has positives with a Tiny box (below 6.88\% of the image) and a Large box (at least 27.30\%, cutoffs rounded). A design may appear on different physical objects.

\topic{A prediction and a later control.}
Before scoring, we predicted a larger SF advantage over Wide on Tiny than on Large. The size contrast subtracts the Large difference from the Tiny difference. A reversal also requires a positive Tiny effect and a negative Large effect. All three must pass Holm correction. We tested SF against Wide and Fix separately across both encoders, using 20,000 paired bootstrap draws of 53 brand groups. This tests the SF versus Wide prediction after ZR. It leaves the first-pass crossing in Figure~\ref{fig:placement} untested here. We added Peak after observing these results. Its comparisons are exploratory.

\topic{Both encoders support the size contrast.}
The SF versus Wide contrast is $+13.73$ points on SigLIP-B and $+3.80$ on DINOv2-L (adjusted $p=0.0006$ and $0.0099$). Only SigLIP-B resolves both signs, gaining 6.52 on Tiny and losing 7.21 on Large. DINOv2-L loses 3.06 on Large. Its 0.74-point Tiny lead is unresolved ($p_{\rm adj}=0.0524$). SF leads Fix on Tiny by 1.65 and 0.53 points, respectively. Only the first passes correction.

Tiny has a median of 60 positives per query and Large only two. Scoring each positive separately against all negatives preserves the direction of the contrast (Table~\ref{tab:litwrobust}).

\topic{Do we need coverage for this size trend?}
Peak also leads Wide on Tiny and trails on Large. Its size contrasts are 14.88 and 3.96 points. SF leads Peak overall by 1.46 and 1.09 points. The mean favors SF in 35 and 36 of 53 brand groups. Removing any one group leaves a positive overall mean for both encoders (Appendix~\ref{app:brands}).

On Tiny, SF gains 1.65 and 0.55 points over Peak. At side 0.35, Fix minus Peak falls to $-0.004$ and $+0.026$. None of eight final Fix versus Peak tests passes correction. The exploratory SF versus Peak size contrast can change sign if one brand group is omitted.

\section{When to Trade Index Space for a Second Look}
\label{sec:systems}
\topic{What a stored crop can preserve.}
An SF crop covers at most $0.52^2=27.04\%$ of the frame before rounding. This falls just below the Large cutoff. A Wide crop can cover 36\%. A smaller window can magnify a distant target but lose part of a large one. Both layouts keep the full image. A ranking also depends on which scores rise for competing negatives.

\topic{Does seeing more improve ranking?}
On every positive logo image we measure the largest fraction of its target box retained in any one of the four local crops. We include images that miss the shortlist and average first within each query. On Tiny, Fix retains 77.92\% to Peak's 76.35\% for SigLIP-B and 64.56\% to 52.36\% for DINOv2-L (Table~\ref{tab:peakgeom}).

The 12.20-point DINOv2-L difference illustrates the limit of this measure. A crop may contain the entire logo but mostly show background. The mean best intersection over union is 9.50\% for Fix and 7.21\% for Peak. For Fix, recall at 50 is 0.31 points lower and final mAP just 0.026 points higher. Better retention alone does not ensure a better rank.

\topic{Where do the extra points come from?}
On ILIAS, Fix and Peak can deliver different candidates to the same reranker. We exchange the top 50 and the remaining ranking together, holding the bank that scores the head fixed. Averaged over both scoring banks, this exchange accounts for 1.23 of 1.55 points on SigLIP-B, 1.61 of 1.67 on OpenCLIP-L and 1.69 of 1.71 on DINOv2-L (image queries). This includes changes in competing negatives. The gains shrink on ABO and are unresolved on Holidays. Peak leads numerically on CUTE (Appendix~\ref{app:swaps}).

On DAVIS, query guidance beats saliency by 1.23 points on the SigLIP SF list, yet SF trails Wide by 3.07 after both revisit. None of eight interactions is resolved (Table~\ref{tab:newtests}). On ALOI, SigLIP trails Wide by 0.84 (Table~\ref{tab:follow_entities}). Neither test isolates size.

\topic{Choosing a visit budget.}
At fixed precision L2 stores 2.8 times the payload of SF. On SigLIP-B, indexing takes 10.3 versus 3.8 ms per image (Table~\ref{tab:app_systems}). Five 128-byte product codes total 640 bytes per image, excluding codebooks, buffers and originals. A median ILIAS JPEG occupies 53.6 KiB.

\begin{figure}[!t]
\centering\includegraphics[width=\linewidth]{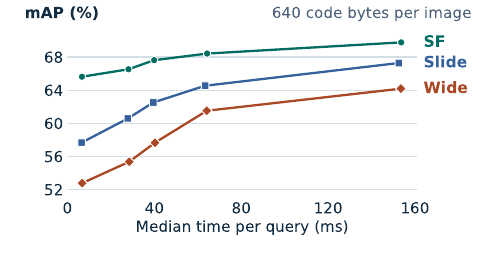}
\caption{Time and mAP in a 108-object SigLIP-B pilot on 54,715 images. Markers indicate 0, 5, 10, 20 and 50 visits (Table~\ref{tab:follow_small}).}\label{fig:pilot}
\end{figure}

In the pilot SF reaches 68.41 in 64.32 ms at 20 visits. Slide reaches 67.27 in 152.60 ms at 50. Only the pilot measured intermediate counts. In a separate sample of 882 paired objects, SF with query expansion scores 65.37 in 9.03 ms. Fifty visits yield 69.91 in 152.89 ms, a gain of 4.53 points before rounding at 16.94 times the median latency. These are single-request timings for 640-byte cosine indexes on an RTX 4090 with eight workers (Tables~\ref{tab:follow_live} and~\ref{tab:follow_quantiles}).

On Paris Hard, database augmentation with query expansion gains 7.43 and 8.34 points over SF on the two vision--language encoders without reopening images (Table~\ref{tab:app_sota_rerank}).

\topic{Limits on inference.}
Corrections apply within families and exclude exploratory choices. Of the 54 image tests originally resampled by query, 33 match all six fields on re-export. Grouping by instance widens every interval and leaves decisions unchanged (Appendix~\ref{app:cluster}). We chose geometry constants without a development split. The largest gallery has 54,715 images.

\topic{Conclusion.}
With five descriptors, narrow image-specific windows help most over a wide grid on tiny targets. Simple peaks share this pattern. Coverage can still improve the shortlist. Query guidance then improves mean ranking on fixed ILIAS lists. For a small index with fast access to originals, start with fixed windows and measure shortlist recall against Peak. With room for fourteen views, a grid with the same visits usually leads.

\section*{Impact Statement}
This study uses research datasets. Fine-grained search can aid archive and collection management. Reopening images can also make faces, text and location cues easier to identify. We report the GPR1200 face subset in aggregate. Access controls for the original images should extend to crops and any cached copies.

\section*{AI Disclosure Statement}
We used generative AI assistants to develop hypotheses and control comparisons, plan experiments, implement and debug research code, and interpret retrieval results. We also used these tools to organize related work, prepare scientific figures and tables from stored outputs, draft and revise the manuscript, and simulate peer review.

Verification included matching query and gallery identifiers, checking file hashes and tracing table entries to archived records. For example, the logo comparison was checked against per-query outcomes, and the candidate-list comparison was checked by recomputing the reported differences from the four stored scores. Appendices~\ref{app:history} and~\ref{app:match} identify historical comparisons for which the original paired observations could not be recovered. Simulated reviews informed revisions. They supplied neither relevance labels nor retrieval scores. The authors take responsibility for the submission.

\clearpage
\appendix
\setlength{\parskip}{3pt plus .2pt}
\setlength{\textfloatsep}{10pt plus 1pt}
\setlength{\intextsep}{10pt plus 1pt}
\setlength{\floatsep}{10pt plus 1pt}
\setlength{\abovecaptionskip}{5pt}
\captionsetup{skip=5pt}
\onecolumn
\captionsetup{hypcap=false}

\section{Implementation Details, Statistical Ledger and Extended Results}
\label{sec:appendix}

\subsection{Reproducibility and Implementation Protocol}
\label{app:protocol}
\paragraph{Patch grid, spatial kernel, and crop geometry.}
Every gallery image is resized via bicubic interpolation to $224{\times}224$, producing a $G{\times}G$ patch grid ($G{=}14$ for ViT-B/16, $G{=}16$ for ViT-L/14, SO400M/14, and ViT-G/14). Patch centers lie in normalized image coordinates $u_i = (\frac{y_i+0.5}{G}, \frac{x_i+0.5}{G}) \in [0,1]^2$ for $y_i, x_i \in \{0,\dots,G{-}1\}$. The spatial kernel in Eq.~\eqref{eq:fl} uses $\sigma_s = 0.15$ in normalized coordinates (identical to $0.15G$ grid cells), with $c_0(i)=0$. Responsibility-weighted crop geometry uses $\rho_{t,i} = w_i \max(0, A_{i,j_t^*} - c_{t-1}(i))$, center $\mu_t = \sum_i \rho_{t,i} u_i / \sum_i \rho_{t,i}$, and largest eigenvalue $\lambda_{\max}(\Sigma_t)$ of the $2{\times}2$ weighted coordinate covariance to compute $s_t = \mathrm{clip}(c_{\text{scale}}\sqrt{\lambda_{\max}(\Sigma_t)}, 0.28, 0.52)$. For image width $W$ and height $H$, use fractions $sW$ and $sH$. Shift the normalized top-left coordinate into $[0,1-s]^2$, floor the pixel boundaries and resize the resulting rectangle to $224\times224$. If the marginal weight vanishes, fall back to the anchor. In Stage 2 the peaks lie at least three cells apart in Chebyshev distance. All masked global readouts pass cosine parity verification ($\ge 0.999982$ across all 6 backbones).

\paragraph{Patch features and masked readout.}
For $f_i$ use SigLIP and SigLIP2 trunk outputs before attention pooling. For OpenCLIP and DINOv2 use patch tokens entering the last transformer block before its first normalization, excluding prefix tokens.
SigLIP and SigLIP2 use the latent pooling query on final patch features. OpenCLIP and DINOv2 use the last-block CLS query. Retain CLS and, on DINOv2, four register keys. Keep only in-bounds $3\times3$ patch neighbors plus prefix keys by masking other logits to $-\infty$ before each head's softmax. Earlier blocks retain global context. Concatenate head outputs and use the checkpoint's projection, residual, MLP and normalized embedding path. Average unrestricted attention over heads for the patch weights. Parity checks the unrestricted global slot against native encoding, not every local descriptor.

\paragraph{Reading the controls.}
Weak affinity need not mean background. Voronoi and static local readouts change both exclusivity and weights. That contrast alone cannot isolate the $0.01$ threshold. Appendix~\ref{app:cut} fixes the assignments and intervenes on that threshold directly. Alternating convergence does not certify swap optimality.

\paragraph{Matched $k$-medoids, PQ compression, and zero-decode rerankers.}
In identical-objective controls, \texttt{KMed} uses the \emph{exact same} min-max $w_i$ and $d_{ij} = 1 - A_{ij}$ as \SubFovea{}, initialized via weighted $D^2$ sampling~\citep{arthur2007kmeanspp} (or uniform random) over 3 seeds $\{1729, 1730, 1731\}$ followed by up to 15 alternating assignment/medoid-update iterations stopping upon convergence (100\% converge early in $3.19$--$3.47$ iters); \texttt{Best20} selects the maximum-$F(S)$ solution across 20 independent $D^2$ restarts. We evaluate identical center readouts on both greedy FL and $k$-medoids anchors: direct medoid ($u_{c_k}$), static local affinity ($w_i A_{i,c_k}$; also used for unweighted \texttt{KM-Unw} with $w_i{=}1$ during optimization), and hard Voronoi ($\mathbb{I}[\arg\max_m A_{i,c_m} = k] w_i$), alongside marginal responsibility $\rho_{t,i}$. Product quantization (\texttt{PQ-128B}/\texttt{PQ-64B})~\citep{jegou2011product} partitions $d$-dim descriptors into $M \in \{128, 64\}$ subvectors quantized to 256 centroids (8 bits/subvector, 12 $k$-means updates on up to 32,768 gallery vectors). For the original accuracy runs we score FP16 reconstructions. Payload counts omit shared codebooks, query buffers and original images. Offline \texttt{DBA}~\citep{arandjelovic2012three} expands global vectors using top-$k{=}5$ gallery neighbors ($\alpha{=}3.0$); online $\alpha$-QE~\citep{radenovic2019finetuning} expands $q$ using top-$k{=}5$ Stage-1 matches' best views and re-scores the stored 5v index (zero decode); $k$-reciprocal~\citep{zhong2017reranking} uses $k_1{=}20, k_2{=}6, \lambda{=}0.3$ on Top-200; our frozen-feature adaptation of \texttt{SuperGlobal}~\citep{shao2023superglobal} aggregates stored multi-view descriptors via sign-preserving GeM ($p{=}3$) followed by Top-100 mutual neighbor refinement ($K{=}10, \beta{=}0.15$) and query expansion. For $\bar{c}_5$, queries with $\bar{c}_5 \ge \tau_b$ route to $\alpha$-QE (else \ZoomRank{}), where unsupervised $\tau_b = \tfrac{1}{2}(\mathrm{med}_{\text{ILIAS-I}}(\bar{c}_5) + \mathrm{med}_{\text{ROx5k}}(\bar{c}_5))$ equals $0.633$ (\texttt{DINOv2-L}), $0.720$ (\texttt{OpenCLIP-L}), and $0.761$ (\texttt{SigLIP-B}).

\paragraph{Statistical testing details.}
Paired bootstrap intervals use 10,000 resamples. The sampling unit is the instance for grouped ILIAS and GPR1200 results, the building for landmark bootstraps and the query for the exceptions detailed in Appendix~\ref{app:sources}. In families tagged [exact], the landmark tests enumerate the $2^{11}$ possible signs of the building-level sums under sign symmetry. Their two-sided floor is $2/2048$. The tags refer to the landmark component only. ILIAS tests use the bootstrap. Holm correction applies within each listed family. No adjustment across families or selection decisions is implied. Seed averages do not measure uncertainty over new seeds.

\subsection{Statistical Ledger and Extended Ablation Tables}
\label{app:tables}

Appendix~\ref{app:sources} lists original inputs. Subsequent experiments begin in Appendix~\ref{app:later} and enter none of the original tests.

\begin{table}[ht]
\centering
\caption{\textbf{Within-family Holm--Bonferroni verification ledger} across all 51 reported families (top; step-down Holm applied \emph{within} each family, no cross-family FWER adjustment; \textbf{every row uses strict left-minus-right positive direction} and explicitly tags \texttt{[exact]} for exact $2^{11}{=}2{,}048$-perm cluster sign-flip $p_{\text{sf}}$ on landmarks vs.\ \texttt{[boot]} for bootstrap. See Appendix~\ref{app:sources} for query-level exceptions), full 22-pair CIs incl.\ \texttt{UniformSpread-3} (upper-middle), \texttt{DF$-$HR448}, \texttt{Patch-Chamfer} (6 image-query pairs, untested point estimates), and complete 8-pair \texttt{FPS} CIs (lower-middle), and \texttt{GPR1200} CIs (bottom). $^\dagger$: within-family Holm $p<0.05$.}
\label{tab:app_holm}
\renewcommand{\arraystretch}{0.96}
\scriptsize

\setlength{\tabcolsep}{2.0pt}
\begin{tabular}{lrc@{\hspace{6pt}}lrc}
\toprule
Hypothesis Family (Left $-$ Right) & $N$ & W/L/ns & Hypothesis Family (Left $-$ Right) & $N$ & W/L/ns \\
\midrule
DF-Z3 (5v) vs. Patchify-L2 (14v) [boot] & 22 & +10/-1/11 & Zero-Cov: Fix(0.35) vs. Adapt (S1) [exact] & 11 & +2/-1/8 \\
DF-Z3 (5v) vs. Sliding-10 (10v) [boot] & 22 & +12/-1/9 & Zero-Cov: Fix(0.35) vs. Adapt (S2+ZR) [exact] & 11 & +2/-1/8 \\
Pure SF (5v) vs. Patchify-L1 (5v) [boot] & 22 & +15/-0/7 & SF-Fix(0.35)+ZR vs. L2-FP16 (ILIAS) [boot] & 5 & +5/-0/0 \\
Pure SF (5v) vs. Overlap-Quad-5 (5v) [boot] & 22 & +14/-0/8 & SF-Fix(0.35)/PQ128+ZR vs. L2-FP16 [boot] & 5 & +4/-0/1 \\
DF-Z3 (5v) vs. L1+ZR (5v) [exact] & 11 & +6/-0/5 & Byte PQ-128B: DF-Z3 vs. L2 (ILIAS) [boot] & 5 & +5/-0/0 \\
DF-Z3 (5v) vs. OQ-5+ZR (5v) [exact] & 11 & +6/-0/5 & 0.63 KiB DF/PQ128 vs. 21-28 KiB L2-FP16 [boot] & 5 & +3/-0/2 \\
224px DF-Z3 vs. Native 1v (22 endpts) [exact] & 22 & +21/-1/0 & Equal-Online PQ128: DF-Z3 vs. L2+ZR [boot] & 5 & +0/-1/4 \\
Pure Opt (Ident. Medoid): SF vs. KM @.35 [exact] & 8 & +4/-0/4 & Byte INT8: DF-Z3 vs. L2 (ILIAS) [boot] & 5 & +5/-0/0 \\
Pure Opt (Ident. Medoid): SF vs. KM @.45 [exact] & 8 & +4/-0/4 & Causal Interv.: QG vs. Deranged (3s) [boot] & 5 & +5/-0/0 \\
Pure Opt (Ident. StatLoc): SF vs. KM @.35 [exact] & 8 & +3/-0/5 & Causal Interv.: QG vs. Random (3s) [boot] & 5 & +5/-0/0 \\
Pure Opt (Ident. StatLoc): SF vs. KM @.45 [exact] & 8 & +3/-0/5 & Causal Interv.: QG vs. Anti-Query [boot] & 5 & +5/-0/0 \\
Marg-Loc SF vs. Stat-Loc KM @.35 [exact] & 8 & +4/-0/4 & DF-Z3 vs. SF+SuperGlobal (ILIAS) [boot] & 5 & +5/-0/0 \\
Marg-Loc SF vs. Stat-Loc KM @.45 [exact] & 8 & +4/-0/4 & DF-Z3 vs. L2+SuperGlobal (ILIAS) [boot] & 5 & +5/-0/0 \\
Voronoi Leakage: SF-Loc vs. SF-Vor @.35 [exact] & 8 & +4/-0/4 & DF-Z3 vs. SF+DBA (ILIAS) [boot] & 5 & +5/-0/0 \\
Voronoi Leakage: SF-Loc vs. SF-Vor @.45 [exact] & 8 & +4/-0/4 & DF-Z3 vs. SF+alpha-QE (ILIAS) [boot] & 5 & +5/-0/0 \\
SF vs. Legacy SpAff-KM++ @.45 [exact] & 8 & +4/-0/4 & DF-Z3 vs. SF+DBA+alpha-QE (ILIAS) [boot] & 5 & +5/-0/0 \\
SF vs. Legacy SpAff-KM++ @.35 [exact] & 8 & +5/-0/3 & DF-Z3 vs. SF+k-Reciprocal (ILIAS) [boot] & 5 & +5/-0/0 \\
SF vs. FeatXY-KM++ (lam=1) @.45 [exact] & 8 & +5/-0/3 & DF-Z3 vs. Online HR-448 [boot] & 8 & +7/-0/1 \\
SF vs. FeatXY-KM++ (lam=1) @.35 [exact] & 8 & +4/-0/4 & DF-Z3 vs. Extra3-Salient (same Top-50) [boot] & 22 & +12/-0/10 \\
SF vs. Cosine-KM++ (3s) @.45 [boot] & 8 & +6/-0/2 & DF-Z3 vs. UniformSpread-3 (same Top-50) [boot] & 22 & +13/-0/9 \\
SF vs. Cosine-KM++ (3s) @.35 [boot] & 8 & +6/-0/2 & DF-Z3 vs. OTF-Dense224 (0-crop) [boot] & 22 & +14/-0/8 \\
SF vs. FPS @.45 [boot] & 8 & +5/-0/3 & GPR1200: DF-Z3 vs. L2 (14v) [boot] & 3 & +3/-0/0 \\
SF vs. FPS @.35 [boot] & 8 & +6/-0/2 & GPR1200: DF-Z3 vs. Extra3-Salient [boot] & 3 & +3/-0/0 \\
Scale Disentangle: SF-Adp vs. Fix(s-bar) [boot] & 8 & +1/-0/7 & GPR1200: Equal-Scale SF vs. KM++ (3s) [boot] & 3 & +0/-0/3 \\
Scale Disentangle: SF-Adp vs. Perm-W (3s) [boot] & 8 & +3/-0/5 & GPR1200: c5 Gate vs. Same-Rate Rnd [boot] & 6 & +0/-1/5 \\
Scale Disentangle: SF-Adp vs. Perm-X (3s) [boot] & 8 & +3/-0/5 &  & &  \\
\bottomrule
\end{tabular}

\vspace{3.5pt}
\setlength{\tabcolsep}{2.4pt}
\begin{tabular}{llccc}
\toprule
Backbone & Bench & DF-Z3 vs L2(14v) [95\% CI] (raw/Holm $p$) & Pure SF vs L1 (Holm $p$) & UnifSpread-3 mAP (DF$-$US, Holm $p$) \\
\midrule
SigLIP-B & ILIAS-I & +3.68 [+2.51,+4.84] (0.0002/0.0044)$^\dagger$ & +12.32 (0.0044)$^\dagger$ & 71.64 (+2.22, 0.0044)$^\dagger$ \\
SigLIP-B & ILIAS-T & +4.50 [+3.31,+5.67] (0.0002/0.0044)$^\dagger$ & +10.69 (0.0044)$^\dagger$ & 64.64 (+3.59, 0.0044)$^\dagger$ \\
SigLIP-B & ROx5k & -2.83 [-8.11,+2.77] (0.316/1.000) & +4.62 (0.576) & 33.75 (+0.51, 1.000) \\
SigLIP-B & RPar6k & -2.41 [-4.72,-0.30] (0.027/0.299) & +1.07 (1.000) & 65.02 (+0.01, 1.000) \\
SigLIP-SO & ILIAS-I & +3.51 [+2.31,+4.69] (0.0002/0.0044)$^\dagger$ & +12.20 (0.0044)$^\dagger$ & 77.95 (+2.26, 0.0044)$^\dagger$ \\
SigLIP-SO & ILIAS-T & +3.08 [+2.03,+4.08] (0.0002/0.0044)$^\dagger$ & +5.56 (0.0044)$^\dagger$ & 48.91 (+2.13, 0.0044)$^\dagger$ \\
SigLIP-SO & ROx5k & -0.95 [-3.69,+2.13] (0.549/1.000) & +1.66 (1.000) & 43.77 (+1.63, 0.0044)$^\dagger$ \\
SigLIP-SO & RPar6k & -1.86 [-3.69,-0.17] (0.030/0.300) & +3.02 (0.016)$^\dagger$ & 75.12 (+0.06, 0.227) \\
SigLIP2-SO & ILIAS-I & +3.41 [+2.60,+4.21] (0.0002/0.0044)$^\dagger$ & +8.92 (0.0044)$^\dagger$ & 79.20 (+1.66, 0.0044)$^\dagger$ \\
SigLIP2-SO & ILIAS-T & +3.57 [+2.66,+4.48] (0.0002/0.0044)$^\dagger$ & +7.09 (0.0044)$^\dagger$ & 77.78 (+2.55, 0.0044)$^\dagger$ \\
SigLIP2-SO & ROx5k & -1.16 [-2.96,+0.95] (0.275/1.000) & +5.09 (0.247) & 37.52 (+1.05, 0.0044)$^\dagger$ \\
SigLIP2-SO & RPar6k & -1.82 [-3.47,-0.08] (0.044/0.394) & +1.96 (0.183) & 71.51 (+0.00, 1.000) \\
OpenCLIP-L & ILIAS-I & +5.88 [+4.81,+6.94] (0.0002/0.0044)$^\dagger$ & +13.83 (0.0044)$^\dagger$ & 78.16 (+2.23, 0.0044)$^\dagger$ \\
OpenCLIP-L & ILIAS-T & +6.62 [+5.45,+7.83] (0.0002/0.0044)$^\dagger$ & +13.73 (0.0044)$^\dagger$ & 73.09 (+1.88, 0.0044)$^\dagger$ \\
OpenCLIP-L & ROx5k & -1.62 [-4.80,+2.41] (0.398/1.000) & +3.61 (1.000) & 41.39 (+1.05, 0.0044)$^\dagger$ \\
OpenCLIP-L & RPar6k & -3.66 [-6.67,-1.40] (0.0002/0.0044)$^\dagger$ & +0.61 (1.000) & 70.90 (-0.11, 1.000) \\
DINOv2-L & ILIAS-I & +2.02 [+1.09,+2.94] (0.0002/0.0044)$^\dagger$ & +5.97 (0.0044)$^\dagger$ & 54.82 (+2.10, 0.0044)$^\dagger$ \\
DINOv2-L & ROx5k & -0.26 [-2.23,+1.94] (0.808/1.000) & +3.93 (0.0044)$^\dagger$ & 74.88 (+0.80, 0.158) \\
DINOv2-L & RPar6k & -0.42 [-1.00,+0.09] (0.118/0.944) & +0.97 (0.0044)$^\dagger$ & 91.29 (+0.02, 0.135) \\
DINOv2-G & ILIAS-I & +1.89 [+1.05,+2.73] (0.0002/0.0044)$^\dagger$ & +6.43 (0.0044)$^\dagger$ & 56.95 (+1.53, 0.0044)$^\dagger$ \\
DINOv2-G & ROx5k & +0.25 [-1.56,+2.24] (0.786/1.000) & +4.20 (0.0044)$^\dagger$ & 75.92 (+0.20, 0.158) \\
DINOv2-G & RPar6k & -0.04 [-0.66,+0.66] (0.874/1.000) & +1.14 (0.029)$^\dagger$ & 91.87 (+0.00, 1.000) \\
\bottomrule
\end{tabular}

\vspace{3.5pt}
\setlength{\tabcolsep}{1.5pt}
\begin{tabular}{llccccc}
\toprule
Backbone & Bench & DF$-$HR448 [CI] (Holm) & Chamfer & FPS@.45 (SF$-$FPS [CI], Holm) & FPS@.35 (SF$-$FPS [CI], Holm) & FPS(Adp) ($\Delta$, raw boot $p$) \\
\midrule
DINOv2-L & ILIAS-I & +2.31 [+1.7,+2.9] (0.0016)$^\dagger$ & 48.83 & 48.96 (-0.11 [-0.7,+0.5], 1.000) & 51.32 (+0.75 [-0.1,+1.6], 0.151) & 49.41 (+4.32, 0.0002) \\
DINOv2-L & ROx5k & +0.18 [+0.0,+0.4] (0.034)$^\dagger$ & 74.03 & 71.57 (+1.10 [+0.1,+2.1], 0.082) & 71.81 (+3.26 [+1.5,+5.2], 0.0016)$^\dagger$ & 71.45 (+4.06, 0.0002) \\
OpenCLIP-L & ILIAS-I & +3.40 [+2.9,+3.9] (0.0016)$^\dagger$ & 68.80 & 71.78 (+3.94 [+3.0,+4.8], 0.0016)$^\dagger$ & 72.35 (+4.64 [+3.6,+5.6], 0.0016)$^\dagger$ & 71.31 (+5.67, 0.0002) \\
OpenCLIP-L & ILIAS-T & +2.79 [+2.2,+3.4] (0.0016)$^\dagger$ & --- & 66.67 (+3.49 [+2.5,+4.5], 0.0016)$^\dagger$ & 67.95 (+4.21 [+3.1,+5.3], 0.0016)$^\dagger$ & 68.17 (+3.83, 0.0002) \\
OpenCLIP-L & ROx5k & +1.62 [+0.6,+2.8] (0.0016)$^\dagger$ & 37.96 & 39.55 (+4.19 [+1.5,+8.1], 0.0020)$^\dagger$ & 39.08 (+2.93 [+0.8,+6.1], 0.0048)$^\dagger$ & 39.55 (+1.42, 0.528) \\
SigLIP-B & ILIAS-I & +3.81 [+3.2,+4.4] (0.0016)$^\dagger$ & 72.31 & 67.36 (+2.86 [+1.7,+4.0], 0.0020)$^\dagger$ & 66.94 (+4.56 [+3.3,+5.8], 0.0016)$^\dagger$ & 67.11 (+3.16, 0.0004) \\
SigLIP-B & ILIAS-T & +4.54 [+3.7,+5.4] (0.0016)$^\dagger$ & --- & 62.02 (+2.89 [+1.8,+4.0], 0.0016)$^\dagger$ & 61.44 (+3.33 [+2.2,+4.5], 0.0016)$^\dagger$ & 62.01 (+1.62, 0.011) \\
SigLIP-B & ROx5k & +1.27 [-2.7,+5.0] (0.478) & 34.67 & 31.99 (+0.06 [-5.1,+4.0], 1.000) & 33.07 (+0.31 [-3.3,+3.7], 0.855) & 32.75 (+0.01, 0.937) \\
\bottomrule
\end{tabular}

\vspace{3.5pt}
\setlength{\tabcolsep}{2.0pt}
\begin{tabular}{lcccc}
\toprule
GPR1200 (Strat 1.2K) & DF-Z3 vs L2(14v) (raw/Holm $p$) & DF-Z3 vs Extra3 (raw/Holm $p$) & SF$-$KM @.45 S1 (raw/Holm) & @.45 +ZR (raw $p$) \\
\midrule
DINOv2-L & +0.32 [+0.05,+0.58] (0.019/0.019) & +0.32 [+0.14,+0.50] (0.0006/0.0006) & -0.21 (0.025/0.074) & -0.22 (0.0060) \\
OpenCLIP-L & +0.91 [+0.67,+1.16] (0.0002/0.0006) & +0.66 [+0.48,+0.84] (0.0002/0.0006) & +0.06 (0.493/0.986) & -0.04 (0.653) \\
SigLIP-B & +0.74 [+0.45,+1.03] (0.0002/0.0006) & +0.44 [+0.26,+0.62] (0.0002/0.0006) & -0.04 (0.751/0.986) & -0.19 (0.090) \\
\bottomrule
\end{tabular}
\end{table}

\clearpage

\begin{table}[ht]
\centering
\caption{\textbf{Top: Offline controls ($s{=}0.35$ and $0.45$, 100\% Mean(M,H) on \texttt{ROx5k}, exact $p_{\text{sf}}$ on landmarks)}: \texttt{SF-Loc/Vor}, identical static local affinity (\texttt{SF/KM-StL}), identical direct medoid (\texttt{SF/KM-Med}: 4/4 VLM ILIAS Holm wins at \emph{both} scales), legacy max-normalized \texttt{SpAff-KM++} (@.45/@.35: 4/8 and 5/8), \texttt{Cos/FXY@.35}, and \texttt{Perm-W}.
\textbf{Upper-Middle: Exact sparse-affinity plateau physics and convergence} (off-diagonal $A_{ij}{=}0$ / ${<}0.01$, greedy coverage $F/\sum w_i$, Voronoi weight on $A_{i,\text{own}}<0.01$, center shifts $\|\mu_{\text{Vor}}-\mu_{\text{StL}}\|_2$ vs.\ $\|\mu_{\text{Marg}}-\mu_{\text{StL}}\|_2$, 15-step convergence \%, and $F/F_{\text{G}}$ for 3-seed vs.\ Best-of-20).
\textbf{Lower-Middle: $2\times 2$ Anchor $\times$ Responsibility cross} (\texttt{SF} vs.\ \texttt{SpFL}) and \texttt{SF-Masked(0-crop)}.
\textbf{Bottom: 11-pair zero-covariance audit using exact 2,048-perm $p_{\text{sf}}$ on all 6 landmark pairs} (\texttt{Dual} trails \texttt{SF-Adp} on 3/4 VLM ILIAS and \texttt{Multi} on 2/4; both aid 3/4 VLM landmarks).}
\label{tab:app_spatial_km}
\renewcommand{\arraystretch}{0.94}
\scriptsize

\setlength{\tabcolsep}{1.3pt}
\resizebox{\linewidth}{!}{%
\begin{tabular}{llcccccccc}
\toprule
Backbone & Bench & @.35 SF-L/V & @.35 SF/KM-StL (H) & \shortstack{@.35 SF/KM-Med\\($\Delta$,H)} & @.45 SF-L/V & \shortstack{@.45 SF/KM-Med\\($\Delta$,H)} & SpAff .45/.35 & Cos/FXY@.35 & PermW \\
\midrule
DINOv2-L & ILIAS-I & 52.07/52.65 & 51.94/51.76 (1.000) & 51.92/51.89 (+0.03,0.868) & 48.85/49.34 & 48.58/48.92 (-0.34,0.441) & 49.34/50.91 & 51.31/51.92 & 53.24 \\
DINOv2-L & ROx5k & 75.07/74.33 & 74.36/73.88 (1.000) & 74.63/73.84 (+0.79,0.844) & 72.67/72.85 & 72.77/72.54 (+0.23,0.750) & 72.16/73.15 & 71.61/73.49 & 74.34 \\
OpenCLIP-L & ILIAS-I & 76.99/73.68 & 76.93/75.80 (0.0016) & 76.35/74.92 (+1.42,0.0016) & 75.72/73.30 & 74.99/74.00 (+0.99,0.0016) & 69.94/68.76 & 68.35/69.99 & 76.54 \\
OpenCLIP-L & ILIAS-T & 72.16/68.87 & 71.97/71.22 (0.106) & 71.33/70.06 (+1.27,0.0030) & 70.16/67.61 & 69.47/68.45 (+1.02,0.0030) & 64.78/64.08 & 63.78/65.22 & 71.57 \\
OpenCLIP-L & ROx5k & 42.01/40.23 & 41.73/41.60 (1.000) & 41.95/41.11 (+0.84,0.844) & 43.74/42.02 & 43.54/42.79 (+0.74,0.694) & 42.06/38.90 & 37.38/38.85 & 40.99 \\
SigLIP-B & ILIAS-I & 71.50/66.35 & 71.39/69.13 (0.0016) & 69.50/67.64 (+1.86,0.0016) & 70.23/66.96 & 69.47/67.77 (+1.69,0.0016) & 64.64/62.74 & 63.70/64.68 & 69.51 \\
SigLIP-B & ILIAS-T & 64.77/59.78 & 64.72/62.75 (0.0016) & 63.89/61.66 (+2.23,0.0016) & 64.91/61.14 & 64.39/62.52 (+1.87,0.0016) & 59.34/56.80 & 57.88/59.36 & 62.63 \\
SigLIP-B & ROx5k & 33.38/31.58 & 33.78/33.43 (1.000) & 34.02/33.58 (+0.44,0.844) & 32.05/33.36 & 32.49/32.17 (+0.32,0.694) & 32.81/31.42 & 29.83/30.86 & 32.85 \\
\bottomrule
\end{tabular}}

\vspace{3.5pt}
\setlength{\tabcolsep}{2.6pt}
\begin{tabular}{llcccccc}
\toprule
Backbone & Gallery & $A_{ij}{=}0$ / ${<}.01$ & Cov $F/\sum w$ & VorBg\% & Shift V$-$L / M$-$S & Conv15 (iter) & $F_{\text{3s}}/F_{\text{G}}$ / $F_{\text{B20}}/F_{\text{G}}$ \\
\midrule
DINOv2-L & ILIAS & 0.1\% / 69.0\% & 0.259 & 11.5\% & 0.083 / 0.0238 & 100\% (3.45) & 0.962 / 1.011 \\
DINOv2-L & ROx5k & 0.1\% / 69.0\% & 0.236 & 11.3\% & 0.083 / 0.0263 & 100\% (3.47) & 0.966 / 1.013 \\
OpenCLIP-L & ILIAS & 2.7\% / 71.2\% & 0.204 & 15.8\% & 0.077 / 0.0170 & 100\% (3.29) & 0.960 / 1.007 \\
OpenCLIP-L & ROx5k & 7.3\% / 71.4\% & 0.210 & 17.8\% & 0.082 / 0.0142 & 100\% (3.31) & 0.959 / 1.008 \\
SigLIP-B & ILIAS & 5.2\% / 72.5\% & 0.189 & 33.0\% & 0.108 / 0.0067 & 100\% (3.19) & 0.950 / 0.999 \\
SigLIP-B & ROx5k & 3.3\% / 69.8\% & 0.206 & 29.9\% & 0.105 / 0.0067 & 100\% (3.24) & 0.958 / 0.999 \\
\bottomrule
\end{tabular}

\vspace{3.5pt}
\setlength{\tabcolsep}{3.0pt}
\begin{tabular}{llrrrrrrr}
\toprule
Backbone & Bench & SF(Sem-Adp) & SF(Sp-Adp) & SpFL(Sem-Adp) & SpFL(Sp-Adp) & SF$-$SpFL (Sem) & SF$-$SpFL (Sp) & SF-Mask(0c) \\
\midrule
DINOv2-L & ILIAS-I & 53.73 & 52.30 & 52.95 & 51.44 & +0.78 & +0.86 & 43.91 \\
DINOv2-L & ROx5k & 75.51 & 75.40 & 74.47 & 74.60 & +1.03 & +0.79 & 68.93 \\
OpenCLIP-L & ILIAS-I & 76.98 & 76.23 & 75.03 & 74.28 & +1.94 & +1.95 & 54.68 \\
OpenCLIP-L & ILIAS-T & 72.00 & 71.94 & 70.65 & 70.06 & +1.35 & +1.88 & 53.56 \\
OpenCLIP-L & ROx5k & 40.97 & 42.15 & 38.25 & 39.22 & +2.72 & +2.93 & 32.19 \\
SigLIP-B & ILIAS-I & 70.27 & 70.83 & 69.88 & 69.46 & +0.39 & +1.36 & 53.88 \\
SigLIP-B & ILIAS-T & 63.63 & 64.55 & 63.23 & 64.02 & +0.40 & +0.53 & 49.41 \\
SigLIP-B & ROx5k & 32.76 & 33.07 & 29.09 & 25.58 & +3.67 & +7.48 & 24.21 \\
\bottomrule
\end{tabular}

\vspace{3.5pt}
\setlength{\tabcolsep}{1.8pt}
\begin{tabular}{llrrcccc}
\toprule
Backbone & Bench & Adp & Fix35 & S1 Fix35$-$Adp [CI] (raw/Holm) & S2 +Z3 Fix35$-$Adp [CI] (raw/Holm) & Dual ($\Delta$) & Multi ($\Delta$) \\
\midrule
DINOv2-L & ILIAS-I & 53.73 & 52.07 & -1.66 [-2.32,-1.00] (0.0002/0.0022) & -0.93 [-1.37,-0.51] (0.0002/0.0022) & 49.99 (-3.74) & 49.42 (-4.31) \\
DINOv2-L & ROx5k & 75.51 & 75.07 & -0.44 [-0.89,+0.04] (0.109/0.766) & -0.48 [-0.80,-0.18] (0.012/0.082) & 73.95 (-1.56) & 74.19 (-1.32) \\
DINOv2-L & RPar6k & 91.25 & 91.04 & -0.20 [-0.63,+0.27] (0.421/1.000) & -0.22 [-0.64,+0.23] (0.345/1.000) & 90.38 (-0.87) & 90.61 (-0.64) \\
OpenCLIP-L & ILIAS-I & 76.98 & 76.99 & +0.01 [-0.53,+0.55] (0.976/1.000) & -0.24 [-0.67,+0.17] (0.251/1.000) & 75.99 (-0.98) & 74.49 (-2.48) \\
OpenCLIP-L & ILIAS-T & 72.00 & 72.16 & +0.16 [-0.48,+0.78] (0.645/1.000) & +0.02 [-0.46,+0.48] (0.946/1.000) & 69.71 (-2.29) & 70.00 (-2.01) \\
OpenCLIP-L & ROx5k & 40.97 & 42.01 & +1.04 [-0.07,+2.40] (0.164/0.984) & +0.15 [-1.67,+2.02] (0.869/1.000) & 41.56 (+0.59) & 41.89 (+0.93) \\
OpenCLIP-L & RPar6k & 70.85 & 71.58 & +0.72 [+0.32,+1.11] (0.011/0.086) & +0.75 [+0.34,+1.12] (0.0088/0.070) & 71.70 (+0.85) & 71.79 (+0.94) \\
SigLIP-B & ILIAS-I & 70.27 & 71.50 & +1.23 [+0.56,+1.91] (0.0004/0.0040) & +0.83 [+0.34,+1.34] (0.0024/0.024) & 70.19 (-0.08) & 70.96 (+0.70) \\
SigLIP-B & ILIAS-T & 63.63 & 64.77 & +1.14 [+0.46,+1.82] (0.0012/0.011) & +0.77 [+0.27,+1.27] (0.0028/0.025) & 64.44 (+0.82) & 64.58 (+0.96) \\
SigLIP-B & ROx5k & 32.76 & 33.38 & +0.63 [-0.25,+1.53] (0.236/1.000) & +0.70 [-0.21,+1.62] (0.178/1.000) & 33.16 (+0.40) & 33.42 (+0.67) \\
SigLIP-B & RPar6k & 64.94 & 64.95 & +0.02 [-0.65,+0.78] (0.969/1.000) & +0.04 [-0.64,+0.81] (0.930/1.000) & 64.46 (-0.48) & 64.47 (-0.47) \\
\bottomrule
\end{tabular}
\end{table}

\subsection{Marginal and Static Readouts at Common Anchors}\label{app:centers}
For the same four greedy anchors, compare marginal weights $w_i[A_{ij}-c_i]_+$ with static local weights $w_i A_{ij}$. In Table~\ref{tab:app_spatial_km}, SF-L uses the former and the SF component of SF/KM-StL the latter. The following first-pass mAP differences are the archived paired contrasts. They are distinct from removing low-affinity hard assignments in Table~\ref{tab:cut}.
\par\smallskip
\widebody{lrrrr}{Task & Side 0.35, difference [95\% CI] & Raw $p$ & Side 0.45, difference [95\% CI] & Raw $p$}{%
SigLIP I & $ +0.111\,[-0.222, 0.438]$ & 0.5040 & $ +0.069\,[-0.215, 0.348]$ & 0.6415 \\
SigLIP T & $ +0.046\,[-0.344, 0.431]$ & 0.8153 & $ +0.036\,[-0.337, 0.402]$ & 0.8435 \\
OpenCLIP I & $ +0.061\,[-0.266, 0.413]$ & 0.7495 & $ +0.213\,[-0.070, 0.502]$ & 0.1360 \\
OpenCLIP T & $ +0.192\,[-0.230, 0.619]$ & 0.3844 & $ +0.344\,[-0.077, 0.760]$ & 0.1096 \\
DINOv2 I & $ +0.132\,[-0.236, 0.498]$ & 0.4926 & $ -0.081\,[-0.403, 0.238]$ & 0.6163 \\
}
\smallskip
These exploratory summaries are separate from the family counts in Table~\ref{tab:app_holm}. Each uses 10,000 query-level paired bootstrap resamples of 1,232 image or 1,000 text queries. The image intervals may be too narrow because some queries share an instance. The intervals are pointwise. They neither establish equivalence nor measure the difference after revisiting.
\clearpage

\begin{table}[ht]
\centering
\caption{\textbf{Top: Complete native high-resolution 1v benchmark (4 encoders $\times \le 4$ benchmarks = 22 scalar endpoints; Med and Hard counted separately, correlated across 448/518px).} Exact two-decimal \texttt{DINOv2-L@518/448px} values ($77.32/61.02$ vs.\ $77.31/61.03$) show similar rounded scores; \texttt{SigLIP2-SO/16@384px} uses patch-16 ($518.9$\,GF vs.\ patch-14 at 224px). Offline 5v 224px \texttt{SubFovea} ($5\times 164.64 = \mathbf{823.2}$\,GF; online \texttt{ZR} adds query-time compute) already beats $1{,}017.1$\,GF \texttt{DINOv2-L@518px} 1v by $+10.02$\,pp without online decode. On 1-pass 518px 14v patch-grid ($43.71$), the global CLS view wins MaxSim on \textbf{98.5\%} of Top-50 pairs (91.3\% of positives), and pure patch-query-to-13v matching scores only $29.51$. All 22 endpoints pass step-down Holm (21 wins, 1 loss, max $p_{\text{Holm}}{=}0.043$).
\textbf{Bottom: Text context-length audit.} Official 224px \texttt{SigLIP-SO/14} has \texttt{ctx=16} (truncating $100.0\%$ of ILIAS-T queries); truncating the 384px checkpoint at inference from \texttt{ctx=64} to \texttt{ctx=16} (out-of-distribution input) drops ILIAS-T by $-16.28$\,pp ($57.17 \to 40.89$, flipping 224px \texttt{DF-Z3} $51.04$ to $+10.15$\,pp).}
\label{tab:app_native_highres}
\scriptsize

\setlength{\tabcolsep}{2.1pt}
\begin{tabular}{lrlccccccc}
\toprule
Native High-Res Model & GF/img & Bench & Nat 1v & Nat+$\alpha$-QE & 224 SF-5v & 224 DF-Z3 & DF$-$Nat1v & Holm $p$ ($p_{\text{sf}}$) & +50K Nat1v \\
\midrule
DINOv2-L/14 @ 518px & 1017.1 & ILIAS-I & 43.71 & 43.83 & 53.73 & \textbf{56.92} & +13.21 [+11.9,+14.5] & 0.0044 & 34.64 \\
DINOv2-L/14 @ 518px & 1017.1 & ROx5k (M/H) & 77.32/61.02 & 79.5/61.1 & 84.1/66.9 & \textbf{84.4/67.0} & +7.0/+6.0 & 0.023/0.023 & 76.2/58.8 \\
DINOv2-L/14 @ 518px & 1017.1 & RPar6k (M/H) & 92.63/84.11 & 92.6/84.3 & 94.7/87.8 & \textbf{94.7/87.9} & +2.1/+3.8 & 0.020/0.020 & --- \\
DINOv2-L/14 @ 448px & 726.8 & ILIAS-I & 43.21 & 43.48 & 53.73 & \textbf{56.92} & +13.71 [+12.5,+15.0] & 0.0044 & --- \\
DINOv2-L/14 @ 448px & 726.8 & ROx5k (M/H) & 77.31/61.03 & 79.5/61.3 & 84.1/66.9 & \textbf{84.4/67.0} & +7.0/+6.0 & 0.023/0.023 & --- \\
DINOv2-L/14 @ 448px & 726.8 & RPar6k (M/H) & 92.55/83.86 & 92.6/84.1 & 94.7/87.8 & \textbf{94.7/87.9} & +2.2/+4.0 & 0.016/0.016 & --- \\
SigLIP-SO/14 @ 384px & 670.3 & ILIAS-I & 59.98 & 61.23 & 76.65 & \textbf{80.21} & +20.23 [+18.7,+21.8] & 0.0044 & 55.58 \\
SigLIP-SO/14 @ 384px & 670.3 & ILIAS-T & 57.17 & 57.55 & 47.88 & \textbf{51.04} & -6.14 [-8.3,-4.0] & 0.0044 & 53.39 \\
SigLIP-SO/14 @ 384px & 670.3 & ROx5k (M/H) & 43.97/18.20 & 43.1/19.6 & 57.1/29.0 & \textbf{59.9/30.9} & +15.9/+12.7 & 0.016/0.021 & 43.8/18.0 \\
SigLIP-SO/14 @ 384px & 670.3 & RPar6k (M/H) & 78.48/60.95 & 80.4/62.8 & 83.6/66.6 & \textbf{83.7/66.7} & +5.2/+5.7 & 0.016/0.016 & --- \\
SigLIP2-SO/16 @ 384px & 518.9 & ILIAS-I & 64.34 & 64.95 & 77.70 & \textbf{80.86} & +16.52 [+15.3,+17.8] & 0.0044 & --- \\
SigLIP2-SO/16 @ 384px & 518.9 & ILIAS-T & 65.36 & 65.72 & 76.81 & \textbf{80.33} & +14.97 [+13.7,+16.3] & 0.0044 & --- \\
SigLIP2-SO/16 @ 384px & 518.9 & ROx5k (M/H) & 42.62/16.34 & 42.1/19.0 & 50.6/24.1 & \textbf{51.3/25.8} & +8.7/+9.5 & 0.043/0.043 & --- \\
SigLIP2-SO/16 @ 384px & 518.9 & RPar6k (M/H) & 73.84/52.87 & 75.7/55.1 & 81.9/61.0 & \textbf{82.0/61.1} & +8.1/+8.2 & 0.016/0.020 & --- \\
\bottomrule
\end{tabular}

\vspace{5pt}
\setlength{\tabcolsep}{5.0pt}
\begin{tabular}{lrrrr}
\toprule
SigLIP Checkpoint & Image Res (px) & Text Context Len & Median ILIAS-T Tokens & Queries Truncated \\
\midrule
SigLIP-B/16 (224px) & 224 & 64 & 62 & 45.1\% \\
SigLIP-SO/14 (224px) & 224 & 16 & 62 & 100.0\% \\
SigLIP-SO/14 (384px) & 384 & 64 & 62 & 45.1\% \\
SigLIP2-SO/14 (224px) & 224 & 64 & 54 & 28.3\% \\
SigLIP2-SO/16 (384px) & 384 & 64 & 54 & 28.3\% \\
\bottomrule
\end{tabular}
\end{table}

\subsection{Peak Selection and Fixed-Side Comparisons}\label{app:peakdetails}
The Peak control in Tables~\ref{tab:grid}, \ref{tab:follow_positions} and~\ref{tab:newpanel} starts from the min--max normalized attention and rarity fields. Form the same $w_i$ as in Section~\ref{sec:method}. Apply one $3\times3$ mean with replicated borders. Choose the highest eligible cell four times. Break ties by the first row-major index and suppress every cell within Chebyshev distance two of each selected cell. Normalize cell centers by grid width. Clamp each coordinate to $[0.175,0.825]$ for side 0.35 after selection. This last operation can reduce separation at the image edge. During a revisit, peaks $(0,0)$ and $(0,3)$ on a zero-based $16\times16$ grid meet the separation rule, yet both large crops shift to $[0,0.45]^2$. The frequency of such duplicates is unknown.

\paragraph{Complete fixed-side Peak tests.}
Each pair of columns gives the original two-sided probability and its Holm correction in the fifteen-test family of Table~\ref{tab:follow_positions}. The comparison is marginal centers minus Peak on Core. The five image and text settings use their own shortlists. Four of five contrasts pass for first-pass mAP, four for recall and three for final mAP.

\widebody{lrrrrrr}{Task & First raw & Holm & Recall raw & Holm & Final raw & Holm}{%
SigLIP I & 0.0002 & 0.0030 & 0.0042 & 0.0252 & 0.0030 & 0.0240 \\
SigLIP T & 0.0044 & 0.0252 & 0.0004 & 0.0040 & 0.0724 & 0.1448 \\
OpenCLIP I & 0.0032 & 0.0240 & 0.0002 & 0.0030 & 0.0002 & 0.0030 \\
OpenCLIP T & 0.1402 & 0.1448 & 0.0378 & 0.1134 & 0.0254 & 0.1016 \\
DINOv2 I & 0.0014 & 0.0126 & 0.0002 & 0.0030 & 0.0002 & 0.0030 \\
}

\paragraph{Two distinct fixed-size banks.}
The 0.35 banks in Tables~\ref{tab:follow_side} and~\ref{tab:follow_centers} share query order, 23,575 training views, 12 updates and seed 1729. Their code and centroid hashes differ. On SigLIP image queries they finish at 71.98 and 71.58. The uncompressed first passes already differ on all five tasks. Appendix~\ref{app:history} traces each bank and a possible source of pixel differences.
\clearpage

\begin{table}[ht]
\centering
\caption{\textbf{Top: Complete zero-decode rerankers vs.\ \texttt{DF-Z3}} on ILIAS and official \texttt{ROx/RPar} Med/Hard (exact $p_{\text{sf}}$ on landmarks; rightmost column reports exact \texttt{DBA+QE $-$ Pure SF} $p_{\text{sf}}$ directly matching the $+7.43$/$+8.34$\,pp VLM \texttt{RPar6k-Hard} gains).
\textbf{Middle: Vector payload comparison at fixed bytes per view} (incl.\ \texttt{Pure SF} PQ128/PQ64, \texttt{Fix35/PQ+ZR}, and Holm-adjusted tests for \texttt{DF/PQ128} vs.\ uncompressed \texttt{L2-FP16} [3/5 Holm wins; \texttt{Fix35/PQ+ZR} 4/4 VLM ILIAS Holm $p{=}0.0010$] and equal-online \texttt{L2/PQ128+ZR} [2/5 positive, 0W/1L/4ns Holm]). ILIAS PQ128 endpoints below use the paired diagnostic run. Table~\ref{tab:online_controls_50k} uses the earlier offline comparison. See Appendix~\ref{app:sources} for the run-specific contrasts.
\textbf{Bottom: Ordered PQ-128B residual decomposition on 5/5 ILIAS.} Top-50 positive recall drops only $1.2$--$2.1$\,pp ($76.2$--$86.1\%$ Top-50 overlap); only $14$--$32\%$ ($0.29$--$0.66$\,pp) of the $1.57$--$2.77$\,pp residual comes from membership and tail changes, while \textbf{$68$--$86\%$ ($1.09$--$2.12$\,pp)} stems from quantized $s_1$ score drift inside \texttt{RawMax}.}
\label{tab:app_sota_rerank}
\renewcommand{\arraystretch}{0.94}
\scriptsize

\setlength{\tabcolsep}{1.7pt}
\begin{tabular}{llrrrrrrrcc}
\toprule
Backbone & Split & SF & +DBA & +$\alpha$-QE & +DBA+QE & +$k$-Rec. & +SuperGl. & DF-Z3 & DF$-$DBA+QE ($p$) & DBA+QE$-$SF ($p_{\text{sf}}$) \\
\midrule
DINOv2-L & ILIAS-I & 53.73 & 53.12 & 53.38 & 51.52 & 48.32 & 46.79 & \textbf{56.92} & +5.39 (0.0002) & --- \\
DINOv2-L & ROx5k-Med & 84.12 & 84.01 & 85.40 & 83.71 & 84.95 & 78.16 & 84.35 & +0.65 (0.916) & -0.41 (0.939) \\
DINOv2-L & ROx5k-Hard & 66.90 & 67.01 & 68.12 & 63.09 & 69.25 & 54.26 & 67.00 & +3.91 (0.908) & -3.81 (0.918) \\
DINOv2-L & RPar6k-Med & 94.68 & 94.51 & 94.83 & 94.53 & 94.63 & 94.31 & 94.73 & +0.20 (0.461) & -0.15 (0.535) \\
DINOv2-L & RPar6k-Hard & 87.81 & 87.69 & 88.02 & 87.73 & 87.71 & 86.54 & 87.90 & +0.17 (0.854) & -0.08 (0.933) \\
OpenCLIP-L & ILIAS-I & 76.98 & 73.40 & 77.49 & 70.94 & 73.01 & 76.91 & \textbf{80.39} & +9.46 (0.0002) & --- \\
OpenCLIP-L & ILIAS-T & 72.00 & 71.87 & 73.12 & 72.89 & 71.45 & 71.38 & \textbf{74.98} & +2.09 (0.0002) & --- \\
OpenCLIP-L & ROx5k-Med & 55.16 & 58.32 & 54.76 & 58.55 & 55.36 & 54.77 & 56.73 & -1.83 (0.178) & +3.39 (0.051) \\
OpenCLIP-L & ROx5k-Hard & 26.77 & 31.62 & 28.27 & 31.61 & 29.68 & 25.94 & 28.14 & -3.47 (0.145) & +4.84 (0.109) \\
OpenCLIP-L & RPar6k-Med & 80.87 & 83.86 & 81.27 & 84.08 & 81.03 & 80.89 & 80.84 & -3.25 (0.0078) & +3.21 (0.0059) \\
OpenCLIP-L & RPar6k-Hard & 60.83 & 67.96 & 61.25 & 68.26 & 61.17 & 60.90 & 60.75 & -7.51 (0.0010) & +7.43 (0.0010) \\
SigLIP-B & ILIAS-I & 70.27 & 66.10 & 69.11 & 61.50 & 67.11 & 69.85 & \textbf{73.87} & +12.37 (0.0002) & --- \\
SigLIP-B & ILIAS-T & 63.63 & 62.63 & 63.75 & 62.73 & 62.36 & 63.30 & \textbf{68.23} & +5.50 (0.0002) & --- \\
SigLIP-B & ROx5k-Med & 47.00 & 47.08 & 47.97 & 45.31 & 49.69 & 47.41 & 48.80 & +3.49 (0.216) & -1.69 (0.508) \\
SigLIP-B & ROx5k-Hard & 18.51 & 19.02 & 23.35 & 15.88 & 22.55 & 18.71 & 19.74 & +3.86 (0.378) & -2.64 (0.944) \\
SigLIP-B & RPar6k-Med & 76.34 & 78.65 & 77.86 & 80.04 & 76.91 & 76.33 & 76.45 & -3.58 (0.0020) & +3.70 (0.0020) \\
SigLIP-B & RPar6k-Hard & 53.54 & 59.70 & 55.91 & 61.88 & 54.57 & 53.58 & 53.62 & -8.25 (0.0010) & +8.34 (0.0010) \\
\bottomrule
\end{tabular}

\vspace{3.5pt}
\setlength{\tabcolsep}{1.6pt}
\begin{tabular}{llcccccccc}
\toprule
Backbone & Bench & L2 FP16 & L2 PQ128/64 & SF PQ128/64 & L2 PQ+ZR & DF PQ128 & Fix35/PQ+ZR & DF/PQ$-$L2FP16 (H) & DF/PQ$-$L2PQ+ZR (H) \\
\midrule
DINOv2-L & ILIAS-I & 54.90 & 53.28/47.83 & 52.35/47.63 & 55.44 & \textbf{54.82} & 54.10 & -0.08 (0.848) & -0.62 (0.014) \\
DINOv2-L & ROx5k & 75.94 & 71.72/71.97 & 71.75/63.72 & 73.52 & \textbf{72.45} & --- & --- & --- \\
DINOv2-L & RPar6k & 91.73 & 91.76/91.97 & 91.40/90.97 & 91.82 & \textbf{91.40} & --- & --- & --- \\
OpenCLIP-L & ILIAS-I & 74.51 & 70.98/62.05 & 73.47/66.00 & 78.27 & \textbf{78.54} & 78.36 & +4.03 (0.0010) & +0.28 (0.453) \\
OpenCLIP-L & ILIAS-T & 68.36 & 60.13/44.40 & 65.99/55.76 & 72.39 & \textbf{73.40} & 73.50 & +5.05 (0.0010) & +1.01 (0.076) \\
OpenCLIP-L & ROx5k & 44.06 & 36.01/28.48 & 34.49/26.66 & 39.27 & \textbf{37.99} & --- & --- & --- \\
OpenCLIP-L & RPar6k & 74.45 & 71.38/71.35 & 68.04/67.75 & 71.27 & \textbf{67.95} & --- & --- & --- \\
SigLIP-B & ILIAS-I & 70.19 & 65.97/56.38 & 67.00/60.42 & 71.73 & \textbf{71.10} & 71.98 & +0.91 (0.197) & -0.63 (0.349) \\
SigLIP-B & ILIAS-T & 63.73 & 57.36/46.52 & 59.61/50.72 & 66.78 & \textbf{66.08} & 66.80 & +2.35 (0.0010) & -0.71 (0.349) \\
SigLIP-B & ROx5k & 37.10 & 30.41/21.68 & 28.96/23.26 & 31.24 & \textbf{30.37} & --- & --- & --- \\
SigLIP-B & RPar6k & 67.45 & 64.92/64.32 & 62.62/63.22 & 65.10 & \textbf{62.83} & --- & --- & --- \\
\bottomrule
\end{tabular}

\vspace{3.5pt}
\setlength{\tabcolsep}{2.4pt}
\begin{tabular}{llcccccc}
\toprule
Backbone & Bench & Rec@50 FP16$\to$PQ128 ($\Delta$) & Top-50 Ovlp & S1 PQ Drop & DF Res (pp) & List + tail (\%) & $s_1$ Drift in RawMax (\%) \\
\midrule
DINOv2-L & ILIAS-I & 76.5\% $\to$ 75.3\% (-1.2) & 86.1\% & 1.38 & 2.10 & 0.29 (14\%) & 1.81 (86\%) \\
OpenCLIP-L & ILIAS-I & 90.0\% $\to$ 88.6\% (-1.5) & 81.1\% & 3.51 & 1.85 & 0.59 (32\%) & 1.26 (68\%) \\
OpenCLIP-L & ILIAS-T & 88.9\% $\to$ 86.8\% (-2.1) & 76.2\% & 6.01 & 1.57 & 0.48 (31\%) & 1.09 (69\%) \\
SigLIP-B & ILIAS-I & 84.7\% $\to$ 82.8\% (-1.9) & 81.3\% & 3.27 & 2.77 & 0.65 (23\%) & 2.12 (77\%) \\
SigLIP-B & ILIAS-T & 82.8\% $\to$ 80.9\% (-1.8) & 76.5\% & 4.02 & 2.16 & 0.66 (30\%) & 1.50 (70\%) \\
\bottomrule
\end{tabular}
\end{table}

\subsection{Two Ways to Revisit the Same Candidates}\label{app:checkguidance}
The resolution control gives a full-frame $448\times448$ view to each of the same 50 SF candidates and fuses the score with the first-pass score by taking the maximum. The other arm uses the masked readout and three new $224\times224$ views of ZR. The five ILIAS differences below belong to the eight tests including Oxford in Table~\ref{tab:app_holm}. Each interval uses 1,000 instance clusters. The count of operations in Table~\ref{tab:app_systems} excludes image I/O and does not predict wall time.

\widebody{lrrrr}{Task & ZR $-$ HR448 & Lower 95\% & Upper 95\% & Holm $p$}{%
SigLIP I & 3.8108 & 3.1834 & 4.4429 & 0.0016 \\
SigLIP T & 4.5408 & 3.7265 & 5.3529 & 0.0016 \\
OpenCLIP I & 3.4007 & 2.8630 & 3.9437 & 0.0016 \\
OpenCLIP T & 2.7950 & 2.1709 & 3.4372 & 0.0016 \\
DINOv2 I & 2.3135 & 1.7493 & 2.9044 & 0.0016 \\
}
\paragraph{What this controls.}
The comparison holds admission fixed and gives the full-frame baseline slightly more arithmetic per candidate. The alternatives differ in scale, number of scores and the regions seen by the encoder. Table~\ref{tab:guidance} isolates the choice of localization map more directly by giving equal numbers of new crops to all three visit rules. That table uses a separate run, so all differences there come from within that run.
\clearpage

\begin{table}[ht]
\centering
\caption{\textbf{Top: Top-50 hard-negative selectivity and pairwise rank-flip diagnostics} comparing \texttt{DF-Z3}, \texttt{Extra3}, and \texttt{HR-448} on identical Top-50 shortlists (\texttt{DINOv2-L HR-448}: $+0.0062$, $p{=}0.0002$; \texttt{SigLIP-B HR-448}: net adverse with $40.7\%$ favorable / $59.3\%$ adverse share; \texttt{DF-Z3} improves $36.9$--$43.4\%$ of ILIAS queries while degrading $19.2$--$29.5\%$).
\textbf{Bottom: Complete 6-config GPR1200 gate audit} reporting raw/Holm $p$ on \texttt{Rt$-$Rnd} (4/6 raw $p\le 0.044$; 1/6 Holm), \texttt{Rt$-$QE} ($-0.09$ to $-0.53$\,pp), \texttt{ActAUROC}, and \texttt{iNaturalist} domain-mean \texttt{ZR$-$QE} gap alongside exact Adp queries routed to $\alpha$-QE ($175$/$190$/$191$ of $200$ queries, i.e.\ $87.5$--$95.5\%$). Domain AUROC of $\bar{c}_5$: \texttt{RPar6k} ($70$) vs.\ \texttt{ILIAS-I} ($1{,}232$) $= 0.999$/$0.999$/$0.991$; \texttt{GPR1200} ($1{,}200$) vs.\ \texttt{ILIAS-I} $= 0.890$/$0.925$/$0.925$.}
\label{tab:app_causal_flips}
\scriptsize

\setlength{\tabcolsep}{2.4pt}
\begin{tabular}{lllrrrrr}
\toprule
Backbone & Bench & Method & $\Delta\text{Pos}$ & $\Delta\text{HardNeg}$ & SelGap (raw $p$) & Fav:Adv (Fav\%) & AP Win/Loss\% \\
\midrule
DINOv2-L & ILIAS-I & DF-Z3 & +0.0319 & +0.0123 & +0.0196 (0.0002) & 7770:2869 (73.0\%) & 43.3/29.5 \\
DINOv2-L & ILIAS-I & Extra3 & +0.0098 & +0.0052 & +0.0046 (0.0002) & 3083:1802 (63.1\%) & 20.7/40.3 \\
DINOv2-L & ILIAS-I & HR-448 & +0.0080 & +0.0018 & +0.0062 (0.0002) & 1854:559 (76.8\%) & 20.2/17.9 \\
DINOv2-L & ROx5k & DF-Z3 & +0.0149 & +0.0061 & +0.0088 (0.067) & 253:107 (70.3\%) & 30.0/12.9 \\
DINOv2-L & ROx5k & Extra3 & +0.0032 & +0.0026 & +0.0006 (0.579) & 57:75 (43.2\%) & 11.4/17.1 \\
DINOv2-L & ROx5k & HR-448 & +0.0030 & +0.0010 & +0.0020 (0.0006) & 45:23 (66.2\%) & 7.1/12.9 \\
OpenCLIP-L & ILIAS-I & DF-Z3 & +0.0246 & +0.0065 & +0.0181 (0.0002) & 5773:1643 (77.8\%) & 38.6/19.2 \\
OpenCLIP-L & ILIAS-I & Extra3 & +0.0047 & +0.0012 & +0.0035 (0.0002) & 1778:455 (79.6\%) & 11.5/18.3 \\
OpenCLIP-L & ILIAS-I & HR-448 & +0.0004 & +0.0003 & +0.0001 (0.138) & 298:128 (70.0\%) & 2.6/6.6 \\
OpenCLIP-L & ILIAS-T & DF-Z3 & +0.0128 & +0.0045 & +0.0083 (0.0002) & 4919:1693 (74.4\%) & 39.3/21.8 \\
OpenCLIP-L & ILIAS-T & Extra3 & +0.0038 & +0.0015 & +0.0023 (0.0002) & 1585:918 (63.3\%) & 16.2/29.2 \\
OpenCLIP-L & ILIAS-T & HR-448 & +0.0008 & +0.0005 & +0.0003 (0.0002) & 592:254 (70.0\%) & 7.6/13.1 \\
OpenCLIP-L & ROx5k & DF-Z3 & +0.0107 & +0.0037 & +0.0070 (0.0048) & 1340:406 (76.7\%) & 58.6/15.7 \\
OpenCLIP-L & ROx5k & Extra3 & +0.0041 & +0.0013 & +0.0029 (0.287) & 412:212 (66.0\%) & 20.0/12.9 \\
OpenCLIP-L & ROx5k & HR-448 & +0.0004 & +0.0005 & -0.0001 (0.677) & 76:50 (60.3\%) & 18.6/21.4 \\
SigLIP-B & ILIAS-I & DF-Z3 & +0.0176 & +0.0032 & +0.0144 (0.0002) & 6120:1183 (83.8\%) & 36.9/20.1 \\
SigLIP-B & ILIAS-I & Extra3 & +0.0040 & +0.0010 & +0.0031 (0.0002) & 1989:622 (76.2\%) & 13.0/22.6 \\
SigLIP-B & ILIAS-I & HR-448 & +0.0011 & +0.0013 & -0.0002 (0.162) & 653:950 (40.7\%) & 6.2/26.9 \\
SigLIP-B & ILIAS-T & DF-Z3 & +0.0125 & +0.0037 & +0.0088 (0.0002) & 6528:2187 (74.9\%) & 43.4/23.5 \\
SigLIP-B & ILIAS-T & Extra3 & +0.0027 & +0.0008 & +0.0019 (0.0002) & 1780:757 (70.2\%) & 15.3/28.1 \\
SigLIP-B & ILIAS-T & HR-448 & +0.0010 & +0.0007 & +0.0003 (0.0026) & 937:743 (55.8\%) & 9.2/25.3 \\
SigLIP-B & ROx5k & DF-Z3 & +0.0113 & +0.0027 & +0.0086 (0.0002) & 1777:504 (77.9\%) & 62.9/14.3 \\
SigLIP-B & ROx5k & Extra3 & +0.0009 & +0.0008 & +0.0002 (0.589) & 250:171 (59.4\%) & 27.1/24.3 \\
SigLIP-B & ROx5k & HR-448 & +0.0017 & +0.0006 & +0.0011 (0.014) & 295:127 (69.9\%) & 31.4/15.7 \\
DINOv2-L & RPar6k & DF-Z3 & +0.0132 & +0.0006 & +0.0127 (0.0002) & 150:6 (96.2\%) & 14.3/0.0 \\
OpenCLIP-L & RPar6k & DF-Z3 & +0.0067 & +0.0027 & +0.0040 (0.151) & 173:222 (43.8\%) & 14.3/7.1 \\
SigLIP-B & RPar6k & DF-Z3 & +0.0063 & +0.0024 & +0.0040 (0.0002) & 485:175 (73.5\%) & 24.3/10.0 \\
\bottomrule
\end{tabular}

\vspace{5pt}
\setlength{\tabcolsep}{1.5pt}
\begin{tabular}{llrrrrrrcrrc}
\toprule
Backbone & Config & \%$\to$QE & ZR & $\alpha$-QE & Rnd & Gate & Ora & Rt$-$Rnd (raw/Holm) & Rt$-$QE & ActAU & iNat $\Delta$ (to QE) \\
\midrule
DINOv2-L & GPR-F45 & 71.1\% & 61.69 & 61.89 & 61.83 & 61.47 & 63.41 & -0.36 (0.0004/0.0024) & -0.42 & 0.434 & +1.44 (---) \\
DINOv2-L & GPR-Adp & 71.2\% & 61.51 & 61.39 & 61.43 & 61.30 & 63.06 & -0.12 (0.187/0.366) & -0.09 & 0.447 & +1.35 (175/200) \\
OpenCLIP-L & GPR-F45 & 76.0\% & 70.40 & 71.54 & 71.27 & 71.01 & 73.01 & -0.26 (0.011/0.053) & -0.53 & 0.539 & +0.97 (---) \\
OpenCLIP-L & GPR-Adp & 77.5\% & 70.35 & 70.98 & 70.84 & 70.61 & 72.87 & -0.23 (0.044/0.131) & -0.37 & 0.519 & +1.99 (190/200) \\
SigLIP-B & GPR-F45 & 81.1\% & 66.46 & 67.53 & 67.33 & 67.09 & 69.24 & -0.24 (0.018/0.071) & -0.44 & 0.529 & +1.25 (---) \\
SigLIP-B & GPR-Adp & 82.1\% & 66.07 & 66.72 & 66.61 & 66.45 & 68.85 & -0.16 (0.183/0.366) & -0.27 & 0.524 & +2.36 (191/200) \\
\bottomrule
\end{tabular}
\end{table}

\par

\begin{table}[ht]
\centering
\caption{\textbf{Complete $+50\text{K}$ CC3M $K$-sweep across all 3 core families (8 tracks).}
All 5/5 ILIAS tracks increase strictly monotonically across the 8 sampled view counts ($1\text{v}\to 14\text{v}$); \texttt{DF-Z3} (5v) achieves $97.2$--$101.8\%$ of 14v \texttt{SF-K13} absolute mAP on ILIAS ($92.1$--$101.8\%$ across all 8 tracks) and outperforms \texttt{L2 (14v)} by $+3.00$ to $+8.73$\,pp on ILIAS, while \texttt{L2 (14v)} leads \texttt{DF-Z3} on 3/3 ROx5k $+50\text{K}$ tracks ($-0.25$ to $-3.03$\,pp).}
\label{tab:app_ksweep50k}
\footnotesize

\setlength{\tabcolsep}{2.4pt}
\begin{tabular}{llrrrrrrrrrrr}
\toprule
Backbone & Bench & L0 & K1 & K2 & K3 & K4(5v) & K6 & K9 & K13(14v) & L2(14v) & DF-Z3 & DF/K13 \\
\midrule
DINOv2-L & ILIAS-I & 28.46 & 37.95 & 42.31 & 43.94 & 44.66 & 46.01 & 47.33 & 48.79 & 45.19 & \textbf{48.19} & 98.8\% \\
OpenCLIP-L & ILIAS-I & 44.55 & 65.10 & 70.52 & 73.28 & 74.86 & 76.60 & 78.00 & 78.88 & 72.14 & \textbf{78.60} & 99.7\% \\
OpenCLIP-L & ILIAS-T & 39.48 & 58.55 & 62.76 & 64.61 & 65.47 & 66.41 & 67.26 & 67.52 & 59.98 & \textbf{68.70} & 101.8\% \\
SigLIP-B & ILIAS-I & 38.74 & 54.21 & 60.59 & 63.74 & 66.10 & 67.91 & 70.21 & 71.60 & 64.49 & \textbf{69.58} & 97.2\% \\
SigLIP-B & ILIAS-T & 35.21 & 47.85 & 53.45 & 55.88 & 57.21 & 58.81 & 60.35 & 61.46 & 55.01 & \textbf{61.71} & 100.4\% \\
DINOv2-L & ROx5k & 61.68 & 63.75 & 70.47 & 71.95 & 73.36 & 74.14 & 73.79 & 74.96 & 73.78 & \textbf{73.53} & 98.1\% \\
OpenCLIP-L & ROx5k & 30.24 & 35.13 & 38.03 & 39.62 & 40.87 & 41.88 & 42.42 & 43.13 & 43.98 & \textbf{42.42} & 98.4\% \\
SigLIP-B & ROx5k & 20.80 & 28.00 & 30.17 & 32.75 & 31.97 & 33.25 & 34.10 & 35.96 & 36.13 & \textbf{33.10} & 92.1\% \\
\bottomrule
\end{tabular}
\end{table}

\FloatBarrier
\subsection{Resolution and Text-Length Controls}
\label{app:shortnative}
{\small Selected native-resolution comparisons show raw probabilities and separate Medium and Hard scores (adjustments in Table~\ref{tab:app_native_highres}). The last two rows vary text length and source resolution separately.\par}

\ifdefined\dfshowall
\begingroup\centering
\footnotesize

\setlength{\tabcolsep}{3.4pt}
\begin{tabular}{llrrrrrrrrr}
\toprule
Backbone & Bench & L0 (1v) & L1 (5v) & OQ-5 (5v) & Sl-10 (10v) & L2 (14v) & SF (5v) & DF-Z3 (5v) & $\Delta_{\text{L2}}$ & S2 ms \\
\midrule
SigLIP-B & ILIAS-I & 44.64 & 57.94 & 62.83 & 70.94 & 70.19 & 70.27 & \textbf{73.87} & +3.68$^\dagger$ & 143 \\
SigLIP-SO & ILIAS-I & 51.37 & 64.44 & 69.23 & 76.87 & 76.70 & 76.65 & \textbf{80.21} & +3.51$^\dagger$ & 499 \\
SigLIP2-SO & ILIAS-I & 56.65 & 68.79 & 71.50 & 75.79 & 77.45 & 77.70 & \textbf{80.86} & +3.41$^\dagger$ & 498 \\
OpenCLIP-L & ILIAS-I & 48.17 & 63.15 & 66.92 & 73.67 & 74.51 & 76.98 & \textbf{80.39} & +5.88$^\dagger$ & 438 \\
DINOv2-L & ILIAS-I & 36.96 & 47.76 & 46.62 & 50.65 & 54.90 & 53.73 & \textbf{56.92} & +2.02$^\dagger$ & 398 \\
DINOv2-G & ILIAS-I & 39.23 & 49.72 & 48.83 & 52.90 & 56.58 & 56.15 & \textbf{58.47} & +1.89$^\dagger$ & 1196 \\
\midrule
SigLIP-B & ILIAS-T & 40.05 & 52.94 & 57.25 & 64.66 & 63.73 & 63.63 & \textbf{68.23} & +4.50$^\dagger$ & 132 \\
SigLIP-SO & ILIAS-T & 34.22 & 42.32 & 45.53 & 49.03 & 47.96 & 47.88 & \textbf{51.04} & +3.08$^\dagger$ & 493 \\
SigLIP2-SO & ILIAS-T & 57.63 & 69.71 & 71.88 & 75.96 & 76.76 & 76.81 & \textbf{80.33} & +3.57$^\dagger$ & 493 \\
OpenCLIP-L & ILIAS-T & 44.50 & 58.27 & 63.23 & 69.18 & 68.36 & 72.00 & \textbf{74.98} & +6.62$^\dagger$ & 424 \\
\midrule
SigLIP-B & ROx5k & 21.38 & 28.14 & 32.60 & 34.25 & \textbf{37.10} & 32.76 & 34.27 & -2.83 & 207 \\
SigLIP-SO & ROx5k & 29.98 & 41.40 & 40.46 & \textbf{46.37} & 46.34 & 43.06 & 45.40 & -0.95 & 550 \\
SigLIP2-SO & ROx5k & 26.57 & 32.28 & 33.82 & \textbf{41.02} & 39.73 & 37.37 & 38.57 & -1.16 & 555 \\
OpenCLIP-L & ROx5k & 30.37 & 37.36 & 37.14 & 43.93 & \textbf{44.06} & 40.97 & 42.43 & -1.62 & 498 \\
DINOv2-L & ROx5k & 64.25 & 71.58 & 69.78 & 72.99 & \textbf{75.94} & 75.51 & 75.68 & -0.26 & 466 \\
DINOv2-G & ROx5k & 67.70 & 71.70 & 69.01 & 72.01 & 75.87 & 75.90 & \textbf{76.12} & +0.25 & 1241 \\
\midrule
SigLIP-B & RPar6k & 56.52 & 63.87 & 64.75 & 66.91 & \textbf{67.45} & 64.94 & 65.04 & -2.41 & 214 \\
SigLIP-SO & RPar6k & 65.25 & 72.05 & 73.14 & 75.77 & \textbf{77.05} & 75.07 & 75.19 & -1.86 & 557 \\
SigLIP2-SO & RPar6k & 62.20 & 69.50 & 69.56 & 72.10 & \textbf{73.34} & 71.46 & 71.52 & -1.82 & 556 \\
OpenCLIP-L & RPar6k & 63.30 & 70.24 & 70.62 & 73.54 & \textbf{74.45} & 70.85 & 70.79 & -3.66$^\dagger$ & 501 \\
DINOv2-L & RPar6k & 87.36 & 90.27 & 89.66 & 90.61 & \textbf{91.73} & 91.25 & 91.32 & -0.42 & 473 \\
DINOv2-G & RPar6k & 88.86 & 90.72 & 90.43 & 91.20 & \textbf{91.91} & 91.86 & 91.87 & -0.04 & 1241 \\
\bottomrule
\end{tabular}

\par\endgroup
\else
\begingroup\centering
\par\vspace{3.5pt}\scriptsize\renewcommand{\arraystretch}{.94}
\setlength{\tabcolsep}{3.2pt}
\begin{tabular}{llccccc}
\toprule
\shortstack{High-Res / 224px-Source Control\\(GFLOPs/img)} & Bench & Native 1v & Nat 1v+QE / 14v & 224px SF (5v) & 224px DF-Z3 (5v) & DF$-$Ctrl ($p$ / $p_{\text{sf}}$) \\
\midrule
DINOv2-L @ 518px (1017\,GF) & ILIAS-I & 43.71 & 43.83 & 53.73 & \textbf{56.92} & +13.21 (0.0002) \\
 & ROx5k & 77.3 / 61.0 & 79.5 / 61.1 & 84.1 / 66.9 & \textbf{84.4 / 67.0} & +7.0 / +6.0 (0.0039) \\
SigLIP-SO/14 @ 384px (670\,GF) & ILIAS-I & 59.98 & 61.23 & 76.65 & \textbf{80.21} & +20.23 (0.0002) \\
 & ILIAS-T & 57.17 & 57.55 & 47.88 & \textbf{51.04} & -6.14 (0.0002) \\
SigLIP2-SO/16 @ 384px (519\,GF) & ILIAS-I & 64.34 & 64.95 & 77.70 & \textbf{80.86} & +16.52 (0.0002) \\
 & ILIAS-T & 65.36 & 65.72 & 76.81 & \textbf{80.33} & +14.97 (0.0002) \\
 & RPar6k & 73.8 / 52.9 & 75.7 / 55.1 & 81.9 / 61.0 & \textbf{82.0 / 61.1} & +8.1 / +8.2 (0.0010/0.0020) \\
\midrule
Same-Ckpt ctx=16 (SigLIP-SO/14) & ILIAS-T & 40.89 & --- & 47.88 & \textbf{51.04} & +10.15 (OOD trunc.) \\
224px-Source Only (0 hi-res px) & DINO / SigB & 43.71 (518) / --- & 43.71 (14v) & 49.80 / 63.07 & \textbf{52.29 / 67.95} & 77\% / 80\% retained \\
\bottomrule
\end{tabular}
\par\endgroup
\fi

\par\noindent\begin{minipage}{\linewidth}
\centering\includegraphics[width=.88\linewidth]{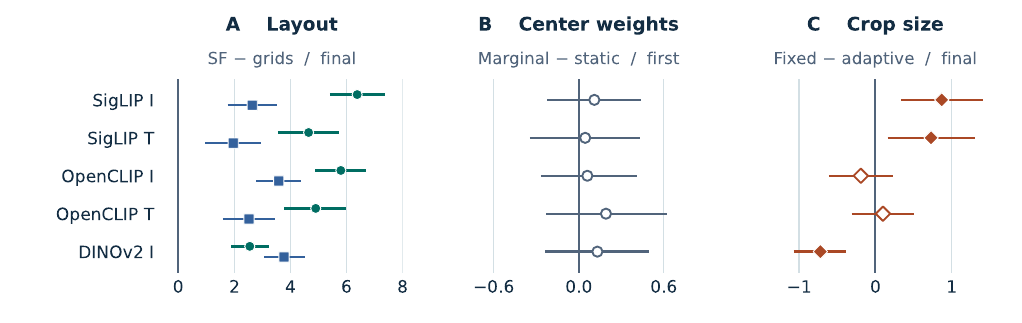}
\captionof{figure}{Three separate ILIAS comparisons with pointwise 95\% intervals. A, SF versus L1 (circles) and Wide (squares) after ZR. B, marginal versus static local centers before ZR with fixed anchors at side 0.35. C, fixed side 0.35 versus adaptive after ZR. A and B use FP16, C uses PQ. Filled markers pass Holm correction in A and C. B is exploratory. Axes differ.}\label{fig:controlled}\end{minipage}\par
\clearpage

\begin{table}[ht]
\centering
\caption{\textbf{Top: Stage-1 Positive Recall@50 and Fixed-Shortlist Oracle AP} across all 22 pairs (\texttt{RPar6k} theoretical mean Recall@50 upper bound $\frac{1}{70}\sum_q \min(1,50/P_q){=}27.78\%$, observed max $18.5\%$).
\textbf{Middle: Equal-online-compute Stage-1 $\times$ Stage-2 factorial with paired tests} (all \texttt{L1+ZR}, \texttt{OQ5+ZR}, \texttt{DF-Z3}, and \texttt{L2+ZR} columns drawn from the same paired run). At matched 5v storage, \texttt{DF-Z3} leads \texttt{L1+ZR} and \texttt{OQ-5+ZR} on 11/11 point estimates and significantly on \textbf{6/11} each under 11-test Holm ($^\dagger$: all 5/5 ILIAS, Holm $p{=}0.0022$, plus 1/2 DINOv2 landmarks; VLM landmarks n.s.); at $2.8\times$ vector size, \texttt{L2+ZR} leads 10/11.
\textbf{Bottom: Landmark query bounding-box localization Recall@$\text{IoU}\ge 0.5$ (\%)} across 12 landmark tracks (ILIAS box IoU not evaluated).}
\label{tab:app_recall_oracle}
\scriptsize

\setlength{\tabcolsep}{2.8pt}
\begin{tabular}{llccccc}
\toprule
Backbone & Bench & L1 Rec@50 (Ora) & OQ-5 Rec@50 (Ora) & SF-Adp Rec@50 (Ora) & L2-14v Rec@50 (Ora) & DF-Z3 Actual \\
\midrule
SigLIP-B & ILIAS-I & 77.9\% (78.5) & 81.5\% (82.0) & 84.7\% (85.0) & 87.3\% (87.7) & 73.87 \\
SigLIP-B & ILIAS-T & 76.0\% (76.5) & 79.9\% (80.4) & 82.8\% (83.1) & 84.7\% (85.1) & 68.23 \\
SigLIP-B & ROx5k & 33.0\% (43.0) & 33.8\% (43.7) & 36.1\% (46.9) & 39.0\% (50.2) & 34.27 \\
SigLIP-B & RPar6k & 15.2\% (64.4) & 15.3\% (65.3) & 15.7\% (65.7) & 16.1\% (68.0) & 65.04 \\
SigLIP-SO & ILIAS-I & 82.9\% (83.4) & 86.6\% (87.0) & 88.6\% (88.9) & 91.3\% (91.6) & 80.21 \\
SigLIP-SO & ILIAS-T & 72.0\% (72.6) & 75.3\% (75.9) & 76.8\% (77.3) & 76.9\% (77.5) & 51.04 \\
SigLIP-SO & ROx5k & 44.8\% (56.7) & 45.1\% (57.1) & 41.5\% (54.4) & 47.1\% (60.6) & 45.40 \\
SigLIP-SO & RPar6k & 15.6\% (72.6) & 15.6\% (73.7) & 15.9\% (75.7) & 16.4\% (77.5) & 75.19 \\
SigLIP2-SO & ILIAS-I & 87.9\% (88.3) & 89.2\% (89.5) & 92.1\% (92.4) & 92.8\% (93.1) & 80.86 \\
SigLIP2-SO & ILIAS-T & 89.1\% (89.4) & 90.3\% (90.6) & 92.2\% (92.4) & 93.4\% (93.6) & 80.33 \\
SigLIP2-SO & ROx5k & 35.9\% (47.1) & 35.6\% (46.3) & 33.6\% (45.4) & 38.4\% (50.7) & 38.57 \\
SigLIP2-SO & RPar6k & 15.6\% (70.1) & 15.6\% (70.1) & 16.1\% (72.2) & 16.0\% (73.9) & 71.52 \\
OpenCLIP-L & ILIAS-I & 82.7\% (83.2) & 85.3\% (85.7) & 90.0\% (90.3) & 90.2\% (90.6) & 80.39 \\
OpenCLIP-L & ILIAS-T & 81.6\% (82.2) & 85.6\% (86.0) & 88.9\% (89.2) & 89.3\% (89.6) & 74.98 \\
OpenCLIP-L & ROx5k & 38.4\% (50.2) & 37.5\% (49.5) & 37.5\% (49.8) & 45.0\% (57.7) & 42.43 \\
OpenCLIP-L & RPar6k & 15.9\% (70.9) & 15.5\% (71.1) & 15.6\% (71.3) & 16.5\% (74.9) & 70.79 \\
DINOv2-L & ILIAS-I & 71.8\% (72.5) & 69.5\% (70.2) & 76.5\% (77.1) & 77.7\% (78.3) & 56.92 \\
DINOv2-L & ROx5k & 56.5\% (75.7) & 55.8\% (75.2) & 58.1\% (78.9) & 58.1\% (79.8) & 75.68 \\
DINOv2-L & RPar6k & 18.3\% (90.6) & 18.2\% (90.0) & 18.4\% (91.6) & 18.1\% (92.0) & 91.32 \\
DINOv2-G & ILIAS-I & 73.5\% (74.2) & 71.2\% (71.9) & 78.5\% (79.1) & 78.9\% (79.5) & 58.47 \\
DINOv2-G & ROx5k & 59.4\% (78.4) & 58.0\% (77.5) & 59.9\% (80.5) & 59.9\% (81.1) & 76.12 \\
DINOv2-G & RPar6k & 18.4\% (91.1) & 18.5\% (90.8) & 18.5\% (92.1) & 18.3\% (92.2) & 91.87 \\
\bottomrule
\end{tabular}

\vspace{4pt}
\setlength{\tabcolsep}{2.2pt}
\begin{tabular}{llrrrrrcc}
\toprule
Backbone & Bench & L1+ZR & OQ5+ZR & F45+ZR & DF-Z3 & L2+ZR & DF$-$L1+ZR (Holm) & DF$-$OQ5+ZR (Holm) \\
\midrule
DINOv2-L & ILIAS-I & 54.37 & 53.15 & 54.06 & \textbf{56.92} & 58.05 & +2.55 (0.0022)$^\dagger$ & +3.77 (0.0022)$^\dagger$ \\
DINOv2-L & ROx5k & 72.76 & 72.73 & 73.58 & \textbf{75.68} & 76.40 & +2.91 (0.047)$^\dagger$ & +2.95 (0.098) \\
DINOv2-L & RPar6k & 90.37 & 89.79 & 90.37 & \textbf{91.32} & 91.79 & +0.94 (0.093) & +1.53 (0.012)$^\dagger$ \\
OpenCLIP-L & ILIAS-I & 74.60 & 76.81 & 79.62 & \textbf{80.39} & 80.41 & +5.80 (0.0022)$^\dagger$ & +3.59 (0.0022)$^\dagger$ \\
OpenCLIP-L & ILIAS-T & 70.07 & 72.45 & 74.58 & \textbf{74.98} & 74.44 & +4.90 (0.0022)$^\dagger$ & +2.52 (0.0022)$^\dagger$ \\
OpenCLIP-L & ROx5k & 42.42 & 41.93 & 43.82 & \textbf{42.43} & 45.07 & +0.02 (1.000) & +0.51 (1.000) \\
OpenCLIP-L & RPar6k & 70.27 & 70.57 & 72.11 & \textbf{70.79} & 74.45 & +0.52 (1.000) & +0.23 (1.000) \\
SigLIP-B & ILIAS-I & 67.49 & 71.23 & 74.01 & \textbf{73.87} & 75.23 & +6.38 (0.0022)$^\dagger$ & +2.64 (0.0022)$^\dagger$ \\
SigLIP-B & ILIAS-T & 63.58 & 66.27 & 68.83 & \textbf{68.23} & 69.54 & +4.65 (0.0022)$^\dagger$ & +1.96 (0.0022)$^\dagger$ \\
SigLIP-B & ROx5k & 30.85 & 31.60 & 34.29 & \textbf{34.27} & 35.89 & +3.42 (0.316) & +2.67 (0.324) \\
SigLIP-B & RPar6k & 63.98 & 64.84 & 65.02 & \textbf{65.04} & 67.52 & +1.06 (0.940) & +0.19 (1.000) \\
\bottomrule
\end{tabular}

\vspace{4pt}
\setlength{\tabcolsep}{3.4pt}
\begin{tabular}{llrrrrrrr}
\toprule
Backbone & Bench & L1 (4) & OQ-5 (4) & SF-Adp (4) & SF-F45 (4) & Sl-10 (9) & L2 (13) & Zoom-3 (self-q) \\
\midrule
SigLIP-B & ROx5k & 4.3 & 14.3 & 10.0 & 14.3 & 24.3 & 8.6 & 14.3 \\
SigLIP-B & RPar6k & 5.7 & 11.4 & 18.6 & 28.6 & 45.7 & 14.3 & 10.0 \\
SigLIP-SO & ROx5k & 4.3 & 14.3 & 8.6 & 14.3 & 24.3 & 8.6 & 15.7 \\
SigLIP-SO & RPar6k & 5.7 & 11.4 & 12.9 & 24.3 & 45.7 & 14.3 & 10.0 \\
SigLIP2-SO & ROx5k & 4.3 & 14.3 & 5.7 & 7.1 & 24.3 & 8.6 & 7.1 \\
SigLIP2-SO & RPar6k & 5.7 & 11.4 & 12.9 & 21.4 & 45.7 & 14.3 & 7.1 \\
OpenCLIP-L & ROx5k & 4.3 & 14.3 & 14.3 & 14.3 & 24.3 & 8.6 & 22.9 \\
OpenCLIP-L & RPar6k & 5.7 & 11.4 & 15.7 & 37.1 & 45.7 & 14.3 & 35.7 \\
DINOv2-L & ROx5k & 4.3 & 14.3 & 12.9 & 20.0 & 24.3 & 8.6 & 20.0 \\
DINOv2-L & RPar6k & 5.7 & 11.4 & 14.3 & 38.6 & 45.7 & 14.3 & 25.7 \\
DINOv2-G & ROx5k & 4.3 & 14.3 & 15.7 & 21.4 & 24.3 & 8.6 & 20.0 \\
DINOv2-G & RPar6k & 5.7 & 11.4 & 15.7 & 34.3 & 45.7 & 14.3 & 32.9 \\
\bottomrule
\end{tabular}
\end{table}

\FloatBarrier

\clearpage

\begin{table}[!ht]
\centering
\caption{\textbf{Complete reconciled RTX 4090 systems accounting (local NVMe RAID-0 SSD, $N{=}54{,}715$, $B{=}1$, 8 CPU workers, CUDA-synced; all sizes strictly in binary KiB, $1\text{KiB}{=}1{,}024$\,B).}
\textbf{Top}: All 6 backbones: FP16 payload (KiB/img for 5v / 14v; INT8 halves both; PQ-128B is $0.625$ / $1.75$\,KiB), indexing ms/img (\texttt{L2/SF} speedup $2.68$--$2.81\times$), $1\times 224$ GFLOPs, \texttt{HR-448/DF-Z3} ratio ($1.10$--$1.12\times$ core 3; $1.07$--$1.12\times$ all 6; DF saves $6.1$--$10.4\%$), Stage-1 search ($0.44$--$0.91$\,ms), query encode ($1.94$--$15.89$\,ms), $\bar{c}_5$ ($0.340$--$0.514$\,ms), and \emph{full-query} ($1{,}232$/$70$ queries) in-RAM S2 mean ms/q (distinct sample from Middle). Masked readout min cosine parity $\ge 0.999982$.
\textbf{Upper-Middle: Closed-loop E2E timing} over a fixed 30-query real ILIAS sample (unrounded outer-timer residual $+0.003$\,ms; \texttt{Prep1+Crop150} $\approx 41$--$47$\,ms; \texttt{DF-Z3} is $18.6$--$41.3\times$ slower than offline \texttt{L2}).
\textbf{Lower-Middle: Incremental zero-decode timings on the named smaller galleries} ($B{=}1$, ms/q): \texttt{DBA} ($0$\,ms online), $\alpha$-QE / \texttt{DBA+$\alpha$-QE} ($0.36$--$0.51$\,ms/q), and \texttt{SuperGlobal} ($0.58$--$0.84$\,ms/q) all run under $1$\,ms/q, whereas \texttt{$k$-reciprocal} takes $23.0$--$40.5$\,ms/q.
\textbf{Bottom}: Stored JPEG sizes ($53.6$--$395.7$\,KiB, $1.9$--$18.8\times$ the $21$--$28$\,KiB core-3 14v FP16 vectors) and pixel dimensions.}
\label{tab:app_systems}
\scriptsize

\setlength{\tabcolsep}{2.0pt}
\begin{tabular}{lrrcccrrrr}
\toprule
Backbone & $d$ & 5v/14v KiB & Idx ms/img ($\times$) & 224 GF & HR/DF (save) & S1 ms & qEnc i/t & $\bar{c}_5$ ms & Full-Q S2 IL/RP \\
\midrule
SigLIP-B & 768 & 7.5/21.0 & 3.8/10.3 (2.69$\times$) & 35.4 & 1.10$\times$ (-9.3\%) & 0.44 & 2.23/1.94 & 0.514 & 143/214 \\
SigLIP-SO & 1152 & 11.2/31.5 & 12.4/33.7 (2.73$\times$) & 220.4 & 1.10$\times$ (-9.4\%) & 0.67 & 6.49/4.14 & 0.378 & 499/557 \\
SigLIP2-SO & 1152 & 11.2/31.5 & 12.2/33.1 (2.71$\times$) & 220.4 & 1.10$\times$ (-9.4\%) & 0.67 & 6.50/4.70 & 0.389 & 498/556 \\
OpenCLIP-L & 768 & 7.5/21.0 & 11.2/29.9 (2.68$\times$) & 162.0 & 1.12$\times$ (-10.4\%) & 0.44 & 5.09/2.07 & 0.340 & 438/501 \\
DINOv2-L & 1024 & 10.0/28.0 & 10.1/27.9 (2.76$\times$) & 164.6 & 1.10$\times$ (-9.4\%) & 0.59 & 5.21/--- & 0.368 & 398/473 \\
DINOv2-G & 1536 & 15.0/42.0 & 29.5/82.9 (2.81$\times$) & 608.3 & 1.07$\times$ (-6.1\%) & 0.91 & 15.89/--- & 0.423 & 1196/1241 \\
\bottomrule
\end{tabular}

\vspace{4pt}
\setlength{\tabcolsep}{1.8pt}
\begin{tabular}{llrrrrrrrrrc}
\toprule
Backbone & I/O Mode & qEnc & S1 & Dec50 & Prep1 & Loc50 & Crop150 & S2b & E2E (p95) & Res & QPS DF/L2 ($\times$) \\
\midrule
DINOv2-L & NVMe SSD 1st & 6.4 & 0.7 & 9.4 & 13.2 & 90.7 & 27.2 & 260.8 & \textbf{408.3} (414.4) & +0.003 & 2.45 / 86 (34.9$\times$) \\
DINOv2-L & In-RAM Bytes & 6.4 & 0.7 & 8.6 & 13.9 & 90.7 & 28.6 & 260.9 & \textbf{409.8} (416.5) & +0.003 & 2.44 / 86 (35.1$\times$) \\
OpenCLIP-L & NVMe SSD 1st & 6.5 & 0.5 & 9.4 & 14.0 & 90.5 & 33.4 & 279.0 & \textbf{433.4} (436.9) & +0.003 & 2.31 / 95 (41.3$\times$) \\
OpenCLIP-L & In-RAM Bytes & 6.5 & 0.5 & 8.4 & 13.7 & 90.4 & 31.7 & 278.8 & \textbf{430.1} (435.3) & +0.003 & 2.33 / 95 (40.9$\times$) \\
SigLIP-B & NVMe SSD 1st & 3.3 & 0.9 & 9.3 & 14.1 & 21.0 & 30.7 & 60.4 & \textbf{139.7} (146.6) & +0.003 & 7.16 / 133 (18.6$\times$) \\
SigLIP-B & In-RAM Bytes & 3.3 & 0.5 & 8.3 & 14.1 & 20.7 & 31.5 & 60.3 & \textbf{138.8} (145.0) & +0.003 & 7.21 / 136 (18.9$\times$) \\
\bottomrule
\end{tabular}

\vspace{4pt}
\setlength{\tabcolsep}{3.2pt}
\begin{tabular}{llccccc}
\toprule
Backbone & Benchmark & DBA (off total / online ms) & $\alpha$-QE (ms/q) & DBA+$\alpha$-QE (ms/q) & SuperGlobal (ms/q) & $k$-Reciprocal (ms/q) \\
\midrule
DINOv2-L & ILIAS-I ($N{=}4,715$) & 4.5 / 0.00 & 0.41 & 0.41 & 0.84 & 25.00 \\
DINOv2-L & RPar6k ($N{=}6,322$) & 6.9 / 0.00 & 0.50 & 0.48 & 0.78 & 40.15 \\
OpenCLIP-L & ILIAS-I ($N{=}4,715$) & 3.4 / 0.00 & 0.36 & 0.36 & 0.58 & 23.02 \\
OpenCLIP-L & RPar6k ($N{=}6,322$) & 7.2 / 0.00 & 0.50 & 0.51 & 0.66 & 40.11 \\
SigLIP-B & ILIAS-I ($N{=}4,715$) & 11.0 / 0.00 & 0.42 & 0.42 & 0.74 & 23.27 \\
SigLIP-B & RPar6k ($N{=}6,322$) & 5.3 / 0.00 & 0.51 & 0.51 & 0.66 & 40.46 \\
\bottomrule
\end{tabular}

\vspace{4pt}
\setlength{\tabcolsep}{4.0pt}
\begin{tabular}{lrccc}
\toprule
Dataset & Gallery $N$ & JPEG KiB med (mean) & Min-Side px (p10 / med / p90) & Med W$\times$H (px) \\
\midrule
ILIAS & 4,715 & 53.6 (57.3) & 322 / \textbf{375} / 473 & 500$\times$440 \\
ROx5k & 4,993 & 383.7 (374.4) & 683 / \textbf{768} / 768 & 1024$\times$768 \\
RPar6k & 6,322 & 395.7 (397.7) & 681 / \textbf{768} / 768 & 1024$\times$768 \\
GPR1200 & 12,000 & 70.1 (103.7) & 263 / \textbf{529} / 750 & 600$\times$533 \\
\bottomrule
\end{tabular}
\end{table}

\par

\begin{table}[!ht]
\centering
\caption{\textbf{1D Hyperparameter sensitivity around default settings ($\alpha{=}0.25^*, \sigma_s{=}0.15, c{=}2.8$) and Stage-1 \texttt{SF-Adapt} INT8 drift} (point estimates; defaults were fixed without a separate dev split, and $\alpha{=}0$ / $c{=}3.4$ show non-trivial gains on SigLIP-B, confirming sensitivity rather than global optimality; INT8 drift $\le 0.04$\,pp on 10/11 tracks, $-0.16$\,pp on OpenCLIP-L ILIAS-T).}
\label{tab:app_sensitivity}
\footnotesize

\setlength{\tabcolsep}{2.8pt}
\begin{tabular}{llrrrrrrrrr}
\toprule
Backbone & Bench & $\alpha{=}0.0$ & $\alpha{=}0.25^*$ & $\alpha{=}0.5$ & $\alpha{=}1.0$ & $\sigma{=}0.10$ & $\sigma{=}0.25$ & $c{=}2.2$ & $c{=}3.4$ & $\Delta$INT8 \\
\midrule
DINOv2-L & ILIAS-I & 53.05 & 53.73 & 53.50 & 51.39 & 54.12 & 51.16 & 54.45 & 52.00 & +0.00 \\
DINOv2-L & ROx5k & 71.30 & 75.51 & 76.44 & 74.21 & 74.75 & 73.64 & 75.06 & 74.57 & +0.01 \\
DINOv2-L & RPar6k & 90.10 & 91.25 & 91.31 & 91.30 & --- & --- & --- & --- & -0.00 \\
OpenCLIP-L & ILIAS-I & 74.52 & 76.98 & 77.09 & 74.69 & --- & --- & --- & --- & -0.02 \\
OpenCLIP-L & ILIAS-T & 69.91 & 72.00 & 72.31 & 69.94 & --- & --- & --- & --- & -0.16 \\
OpenCLIP-L & ROx5k & 39.54 & 40.97 & 39.67 & 39.17 & --- & --- & --- & --- & -0.02 \\
OpenCLIP-L & RPar6k & 69.17 & 70.85 & 71.58 & 71.83 & --- & --- & --- & --- & -0.03 \\
SigLIP-B & ILIAS-I & 71.74 & 70.27 & 65.68 & 57.81 & 67.36 & 69.95 & 68.78 & 71.55 & -0.04 \\
SigLIP-B & ILIAS-T & 64.70 & 63.63 & 59.28 & 51.95 & 60.24 & 63.08 & 61.91 & 64.68 & -0.01 \\
SigLIP-B & ROx5k & 33.19 & 32.76 & 32.01 & 30.82 & 32.60 & 29.12 & 32.43 & 34.28 & -0.02 \\
SigLIP-B & RPar6k & 65.02 & 64.94 & 64.98 & 63.92 & --- & --- & --- & --- & -0.00 \\
\bottomrule
\end{tabular}
\end{table}

\clearpage

\begin{table}[ht]
\centering
\caption{GPR1200. Full 12K and Strat 1.2K are separate evaluations. Domain means use Strat 1.2K. The single-seed row is marked s1. Table~\ref{tab:gpr1200_external} gives the three-seed comparison and routing results.}
\label{tab:app_gpr_full}
\scriptsize

\setlength{\tabcolsep}{2.8pt}
\begin{tabular}{llrrrrrrrr}
\toprule
Backbone & Method & Full 12K & Strat 1.2K & Landm & iNatu & Sketc & INSTR & Produ & Faces \\
\midrule
DINOv2-L & L0 (1v) & 59.62 & \textbf{59.52} & 93.4 & 32.5 & 83.4 & 54.5 & 86.2 & 7.1 \\
DINOv2-L & L1 (5v) & 60.78 & \textbf{60.98} & 93.8 & 34.2 & 81.8 & 61.4 & 87.0 & 7.6 \\
DINOv2-L & L2 (14v) & 60.97 & \textbf{61.19} & 94.3 & 35.6 & 80.7 & 62.3 & 86.6 & 7.7 \\
DINOv2-L & TokKM (5v) & 60.48 & \textbf{60.56} & 93.7 & 32.6 & 82.8 & 59.2 & 87.5 & 7.5 \\
DINOv2-L & SF-Adapt & 61.01 & \textbf{61.09} & 93.9 & 36.1 & 81.3 & 61.4 & 86.5 & 7.4 \\
DINOv2-L & SF-Fix(0.45) & 61.41 & \textbf{61.51} & 93.7 & 35.9 & 82.3 & 62.5 & 87.3 & 7.4 \\
DINOv2-L & SF-Fix(0.35) & 61.15 & \textbf{61.22} & 93.9 & 35.9 & 81.7 & 61.8 & 86.7 & 7.4 \\
DINOv2-L & SF-Dual(45/30) & 61.17 & \textbf{61.24} & 93.8 & 35.9 & 81.4 & 62.1 & 86.8 & 7.4 \\
DINOv2-L & SF-Multi & 61.13 & \textbf{61.18} & 93.8 & 35.7 & 81.6 & 61.4 & 87.1 & 7.5 \\
DINOv2-L & KM++(Adapt) & 61.65 & \textbf{61.73} & 93.7 & 36.4 & 82.5 & 63.0 & 87.0 & 7.9 \\
DINOv2-L & KM++(F45, s1) & 61.50 & \textbf{61.69} & 93.6 & 36.2 & 82.5 & 63.0 & 87.2 & 7.7 \\
DINOv2-L & DF-Z3 (Adp) & --- & \textbf{61.51} & 94.2 & 36.4 & 81.4 & 63.0 & 86.5 & 7.5 \\
DINOv2-L & SF-F45+Z3 & --- & \textbf{61.69} & 94.0 & 36.3 & 82.1 & 63.3 & 86.9 & 7.6 \\
DINOv2-L & KM-F45+Z3 (s1) & --- & \textbf{61.92} & 93.9 & 36.6 & 82.4 & 63.7 & 87.0 & 7.8 \\
DINOv2-L & SF+alpha-QE & 61.24 & \textbf{61.39} & 94.6 & 35.1 & 82.3 & 62.9 & 87.4 & 6.1 \\
\midrule
OpenCLIP-L & L0 (1v) & 68.87 & \textbf{68.31} & 91.7 & 34.7 & 57.7 & 80.0 & 95.5 & 50.2 \\
OpenCLIP-L & L1 (5v) & 69.43 & \textbf{69.04} & 92.2 & 35.2 & 58.7 & 83.7 & 95.7 & 48.8 \\
OpenCLIP-L & L2 (14v) & 69.84 & \textbf{69.44} & 92.5 & 36.0 & 59.0 & 85.0 & 95.7 & 48.5 \\
OpenCLIP-L & TokKM (5v) & 69.03 & \textbf{68.43} & 92.4 & 35.4 & 53.3 & 82.3 & 95.9 & 51.3 \\
OpenCLIP-L & SF-Adapt & 70.00 & \textbf{69.61} & 92.5 & 35.9 & 59.7 & 84.3 & 95.7 & 49.6 \\
OpenCLIP-L & SF-Fix(0.45) & 70.45 & \textbf{70.13} & 92.7 & 37.1 & 60.6 & 85.7 & 95.8 & 48.8 \\
OpenCLIP-L & SF-Fix(0.35) & 70.19 & \textbf{69.83} & 92.5 & 36.6 & 59.7 & 85.0 & 95.7 & 49.4 \\
OpenCLIP-L & SF-Dual(45/30) & 70.43 & \textbf{70.03} & 92.8 & 37.1 & 60.3 & 85.2 & 95.8 & 49.0 \\
OpenCLIP-L & SF-Multi & 70.60 & \textbf{70.18} & 92.8 & 37.6 & 60.2 & 85.6 & 95.8 & 49.1 \\
OpenCLIP-L & KM++(Adapt) & 70.76 & \textbf{70.29} & 93.0 & 37.4 & 61.8 & 85.4 & 95.6 & 48.5 \\
OpenCLIP-L & KM++(F45, s1) & 70.46 & \textbf{70.06} & 92.9 & 37.5 & 61.1 & 85.1 & 95.6 & 48.1 \\
OpenCLIP-L & DF-Z3 (Adp) & --- & \textbf{70.35} & 92.8 & 37.2 & 60.7 & 86.1 & 95.8 & 49.5 \\
OpenCLIP-L & SF-F45+Z3 & --- & \textbf{70.40} & 92.8 & 37.6 & 60.9 & 86.6 & 95.8 & 48.7 \\
OpenCLIP-L & KM-F45+Z3 (s1) & --- & \textbf{70.43} & 93.1 & 37.8 & 61.5 & 86.3 & 95.8 & 48.1 \\
OpenCLIP-L & SF+alpha-QE & 71.35 & \textbf{70.98} & 93.2 & 35.2 & 62.0 & 87.5 & 96.4 & 51.6 \\
\midrule
SigLIP-B & L0 (1v) & 64.72 & \textbf{63.86} & 86.4 & 26.8 & 59.0 & 75.5 & 94.2 & 41.3 \\
SigLIP-B & L1 (5v) & 65.25 & \textbf{64.59} & 86.8 & 26.6 & 60.8 & 78.1 & 94.3 & 40.9 \\
SigLIP-B & L2 (14v) & 65.96 & \textbf{65.33} & 87.5 & 27.9 & 61.1 & 80.5 & 94.0 & 40.9 \\
SigLIP-B & TokKM (5v) & 64.99 & \textbf{64.04} & 86.6 & 26.7 & 59.8 & 75.6 & 94.3 & 41.4 \\
SigLIP-B & SF-Adapt & 66.22 & \textbf{65.55} & 87.5 & 28.3 & 60.6 & 81.3 & 94.2 & 41.3 \\
SigLIP-B & SF-Fix(0.45) & 66.89 & \textbf{66.25} & 87.7 & 29.2 & 62.1 & 82.9 & 94.3 & 41.2 \\
SigLIP-B & SF-Fix(0.35) & 66.28 & \textbf{65.61} & 87.5 & 28.5 & 60.5 & 81.7 & 94.1 & 41.2 \\
SigLIP-B & SF-Dual(45/30) & 66.80 & \textbf{66.07} & 87.7 & 29.0 & 61.3 & 82.8 & 94.4 & 41.1 \\
SigLIP-B & SF-Multi & 66.82 & \textbf{66.09} & 87.5 & 28.9 & 61.9 & 82.6 & 94.2 & 41.4 \\
SigLIP-B & KM++(Adapt) & 67.44 & \textbf{66.61} & 88.1 & 29.1 & 63.8 & 82.2 & 94.2 & 42.3 \\
SigLIP-B & KM++(F45, s1) & 67.01 & \textbf{66.28} & 87.8 & 29.1 & 62.7 & 82.3 & 94.2 & 41.6 \\
SigLIP-B & DF-Z3 (Adp) & --- & \textbf{66.07} & 87.8 & 29.2 & 60.9 & 83.1 & 94.2 & 41.2 \\
SigLIP-B & SF-F45+Z3 & --- & \textbf{66.46} & 87.9 & 29.6 & 62.2 & 83.5 & 94.3 & 41.2 \\
SigLIP-B & KM-F45+Z3 (s1) & --- & \textbf{66.65} & 88.0 & 29.6 & 62.7 & 83.7 & 94.3 & 41.5 \\
SigLIP-B & SF+alpha-QE & 67.51 & \textbf{66.72} & 88.9 & 26.8 & 62.6 & 85.2 & 95.3 & 41.5 \\
\bottomrule
\end{tabular}
\end{table}

\FloatBarrier
\clearpage
\subsection{Retrieval Accuracy Across Six Frozen Encoders}
\label{app:canonical}
{\small Only DF-Z3 adds online crops. $\Delta_{\rm L2}$ compares it with static L2. Daggers mark Holm $p<0.05$. S2 is the mean in-RAM second pass in ms/query. Oxford and Paris average Medium and Hard. Table~\ref{tab:app_recall_oracle} matches visits.\par}
\begingroup\def\dfshowall{1}
\ifdefined\dfshowall
\begingroup\centering
\footnotesize

\setlength{\tabcolsep}{3.4pt}
\begin{tabular}{llrrrrrrrrr}
\toprule
Backbone & Bench & L0 (1v) & L1 (5v) & OQ-5 (5v) & Sl-10 (10v) & L2 (14v) & SF (5v) & DF-Z3 (5v) & $\Delta_{\text{L2}}$ & S2 ms \\
\midrule
SigLIP-B & ILIAS-I & 44.64 & 57.94 & 62.83 & 70.94 & 70.19 & 70.27 & \textbf{73.87} & +3.68$^\dagger$ & 143 \\
SigLIP-SO & ILIAS-I & 51.37 & 64.44 & 69.23 & 76.87 & 76.70 & 76.65 & \textbf{80.21} & +3.51$^\dagger$ & 499 \\
SigLIP2-SO & ILIAS-I & 56.65 & 68.79 & 71.50 & 75.79 & 77.45 & 77.70 & \textbf{80.86} & +3.41$^\dagger$ & 498 \\
OpenCLIP-L & ILIAS-I & 48.17 & 63.15 & 66.92 & 73.67 & 74.51 & 76.98 & \textbf{80.39} & +5.88$^\dagger$ & 438 \\
DINOv2-L & ILIAS-I & 36.96 & 47.76 & 46.62 & 50.65 & 54.90 & 53.73 & \textbf{56.92} & +2.02$^\dagger$ & 398 \\
DINOv2-G & ILIAS-I & 39.23 & 49.72 & 48.83 & 52.90 & 56.58 & 56.15 & \textbf{58.47} & +1.89$^\dagger$ & 1196 \\
\midrule
SigLIP-B & ILIAS-T & 40.05 & 52.94 & 57.25 & 64.66 & 63.73 & 63.63 & \textbf{68.23} & +4.50$^\dagger$ & 132 \\
SigLIP-SO & ILIAS-T & 34.22 & 42.32 & 45.53 & 49.03 & 47.96 & 47.88 & \textbf{51.04} & +3.08$^\dagger$ & 493 \\
SigLIP2-SO & ILIAS-T & 57.63 & 69.71 & 71.88 & 75.96 & 76.76 & 76.81 & \textbf{80.33} & +3.57$^\dagger$ & 493 \\
OpenCLIP-L & ILIAS-T & 44.50 & 58.27 & 63.23 & 69.18 & 68.36 & 72.00 & \textbf{74.98} & +6.62$^\dagger$ & 424 \\
\midrule
SigLIP-B & ROx5k & 21.38 & 28.14 & 32.60 & 34.25 & \textbf{37.10} & 32.76 & 34.27 & -2.83 & 207 \\
SigLIP-SO & ROx5k & 29.98 & 41.40 & 40.46 & \textbf{46.37} & 46.34 & 43.06 & 45.40 & -0.95 & 550 \\
SigLIP2-SO & ROx5k & 26.57 & 32.28 & 33.82 & \textbf{41.02} & 39.73 & 37.37 & 38.57 & -1.16 & 555 \\
OpenCLIP-L & ROx5k & 30.37 & 37.36 & 37.14 & 43.93 & \textbf{44.06} & 40.97 & 42.43 & -1.62 & 498 \\
DINOv2-L & ROx5k & 64.25 & 71.58 & 69.78 & 72.99 & \textbf{75.94} & 75.51 & 75.68 & -0.26 & 466 \\
DINOv2-G & ROx5k & 67.70 & 71.70 & 69.01 & 72.01 & 75.87 & 75.90 & \textbf{76.12} & +0.25 & 1241 \\
\midrule
SigLIP-B & RPar6k & 56.52 & 63.87 & 64.75 & 66.91 & \textbf{67.45} & 64.94 & 65.04 & -2.41 & 214 \\
SigLIP-SO & RPar6k & 65.25 & 72.05 & 73.14 & 75.77 & \textbf{77.05} & 75.07 & 75.19 & -1.86 & 557 \\
SigLIP2-SO & RPar6k & 62.20 & 69.50 & 69.56 & 72.10 & \textbf{73.34} & 71.46 & 71.52 & -1.82 & 556 \\
OpenCLIP-L & RPar6k & 63.30 & 70.24 & 70.62 & 73.54 & \textbf{74.45} & 70.85 & 70.79 & -3.66$^\dagger$ & 501 \\
DINOv2-L & RPar6k & 87.36 & 90.27 & 89.66 & 90.61 & \textbf{91.73} & 91.25 & 91.32 & -0.42 & 473 \\
DINOv2-G & RPar6k & 88.86 & 90.72 & 90.43 & 91.20 & \textbf{91.91} & 91.86 & 91.87 & -0.04 & 1241 \\
\bottomrule
\end{tabular}

\par\endgroup
\else
\begingroup\centering
\par\vspace{3.5pt}\scriptsize\renewcommand{\arraystretch}{.94}
\setlength{\tabcolsep}{3.2pt}
\begin{tabular}{llccccc}
\toprule
\shortstack{High-Res / 224px-Source Control\\(GFLOPs/img)} & Bench & Native 1v & Nat 1v+QE / 14v & 224px SF (5v) & 224px DF-Z3 (5v) & DF$-$Ctrl ($p$ / $p_{\text{sf}}$) \\
\midrule
DINOv2-L @ 518px (1017\,GF) & ILIAS-I & 43.71 & 43.83 & 53.73 & \textbf{56.92} & +13.21 (0.0002) \\
 & ROx5k & 77.3 / 61.0 & 79.5 / 61.1 & 84.1 / 66.9 & \textbf{84.4 / 67.0} & +7.0 / +6.0 (0.0039) \\
SigLIP-SO/14 @ 384px (670\,GF) & ILIAS-I & 59.98 & 61.23 & 76.65 & \textbf{80.21} & +20.23 (0.0002) \\
 & ILIAS-T & 57.17 & 57.55 & 47.88 & \textbf{51.04} & -6.14 (0.0002) \\
SigLIP2-SO/16 @ 384px (519\,GF) & ILIAS-I & 64.34 & 64.95 & 77.70 & \textbf{80.86} & +16.52 (0.0002) \\
 & ILIAS-T & 65.36 & 65.72 & 76.81 & \textbf{80.33} & +14.97 (0.0002) \\
 & RPar6k & 73.8 / 52.9 & 75.7 / 55.1 & 81.9 / 61.0 & \textbf{82.0 / 61.1} & +8.1 / +8.2 (0.0010/0.0020) \\
\midrule
Same-Ckpt ctx=16 (SigLIP-SO/14) & ILIAS-T & 40.89 & --- & 47.88 & \textbf{51.04} & +10.15 (OOD trunc.) \\
224px-Source Only (0 hi-res px) & DINO / SigB & 43.71 (518) / --- & 43.71 (14v) & 49.80 / 63.07 & \textbf{52.29 / 67.95} & 77\% / 80\% retained \\
\bottomrule
\end{tabular}
\par\endgroup
\fi
\endgroup

\section{Audit of the Original Comparisons}
\label{app:sources}

\newcommand{\DFtable}[5]{\par\smallskip
\noindent\begin{minipage}{\linewidth}
\captionof{table}{#2}\label{#1}
\centering\small
\setlength{\tabcolsep}{2.6pt}
\begin{tabular*}{\linewidth}{@{\extracolsep{\fill}}#3@{}}
\toprule #4\\\midrule
#5
\bottomrule
\end{tabular*}\end{minipage}\par}

The experiments in this appendix are the runs underlying the main paper. All mAP differences use unrounded scores within the indicated comparison. I and T denote image and text queries on ILIAS Core. The four original plots use the historical labels. In particular, the payload axis of Figure~\ref{fig:overview} compares the same rate per view at different total sizes.

\DFtable{tab:sourcecheck}{Two distinct comparisons at 128 bytes per view. Left, the run used for the offline L2 comparison in Table~\ref{tab:online_controls_50k}. Right, the paired diagnostic run used for equal online work in Table~\ref{tab:app_sota_rerank}. Here DF is the five-view index with three crops per candidate. The last column is the Holm-adjusted probability for DF minus reranked L2.}{lrrrrrrr}{&\multicolumn{3}{c}{DF versus offline L2}&\multicolumn{4}{c}{DF versus reranked L2}\\\cmidrule(lr){2-4}\cmidrule(lr){5-8}Task&DF&L2&Difference&DF&L2+ZR&Difference&Holm $p$}{%
DINOv2-L I & 54.8188 & 53.2787 & +1.5400 & 54.8188 & 55.4366 & -0.6178 & 0.0140 \\
OpenCLIP-L I & 78.5438 & 70.9710 & +7.5729 & 78.5438 & 78.2684 & +0.2754 & 0.4534 \\
OpenCLIP-L T & 73.4052 & 60.1247 & +13.2805 & 73.4049 & 72.3921 & +1.0128 & 0.0760 \\
SigLIP-B I & 71.1011 & 65.9690 & +5.1321 & 71.1011 & 71.7276 & -0.6265 & 0.3492 \\
SigLIP-B T & 66.0775 & 57.3634 & +8.7141 & 66.0775 & 66.7838 & -0.7063 & 0.3492 \\
}
For OpenCLIP text, the two online endpoints in the right block give $73.4049-72.3921=1.0128$ points. The corresponding paired test gives $p=0.018998$ before and $0.075992$ after correction. One should not use the DF value from the left block to form that contrast.

\DFtable{tab:pqpath}{Ordered substitutions within SF. $A$ uses FP16 throughout. $B$ uses the PQ top 50 and PQ suffix, replacing only the first-pass score in the head by the FP16 value before applying RawMax. $C$ uses PQ throughout. The first-pass gap $g_1$ and reranked gap $g_2=A-C$ compare FP16 with PQ. Closed is $100(1-g_2/g_1)$.}{lrrrrrr}{Task&$A$&$B$&$C$&$g_1$&$g_2$&Closed (\%)}{%
DINOv2-L I & 56.9174 & 56.6242 & 54.8188 & 1.3756 & 2.0986 & -52.6 \\
OpenCLIP-L I & 80.3949 & 79.8050 & 78.5438 & 3.5108 & 1.8511 & +47.3 \\
OpenCLIP-L T & 74.9757 & 74.4941 & 73.4049 & 6.0102 & 1.5708 & +73.9 \\
SigLIP-B I & 73.8671 & 73.2211 & 71.1011 & 3.2723 & 2.7660 & +15.5 \\
SigLIP-B T & 68.2326 & 67.5772 & 66.0775 & 4.0182 & 2.1551 & +46.4 \\
}
The list and tail contribution is $A-B$. The within-head score contribution is $B-C$. Their sum is the residual $A-C$. The reported $68$--$86\%$ is the fraction $(B-C)/(A-C)$ along this path. It is not the fraction of compression loss recovered. The summed gaps across tasks fall from 18.1871 to 10.4416 points, a $42.59\%$ reduction. Only one individual reduction exceeds half.

\DFtable{tab:readoutcheck}{First-pass controls. Adapt, Fix and Grid use the adaptive method, the same method at mean side $\bar s$, and a grid at $\bar s$. The last four columns compare greedy and alternating medoids with the same static local readout and side 0.45. Oxford uses the mean of Medium and Hard.}{lrrrrrrrr}{Task&$\bar s$&Adapt&Fix&Grid&Greedy&Medoids&Delta&Holm $p$}{%
DINOv2-L I & 0.3143 & 53.73 & 52.84 & 45.47 & 48.93 & 49.06 & -0.13 & 1.0000 \\
DINOv2-L Oxford & 0.3181 & 75.51 & 75.30 & 70.19 & 70.91 & 72.72 & -1.81 & 1.0000 \\
OpenCLIP-L I & 0.3109 & 76.98 & 77.04 & 57.86 & 75.50 & 74.63 & +0.87 & 0.0024 \\
OpenCLIP-L T & 0.3109 & 72.00 & 72.02 & 51.06 & 69.81 & 69.20 & +0.62 & 0.1976 \\
OpenCLIP-L Oxford & 0.3154 & 40.97 & 39.73 & 33.87 & 44.14 & 41.34 & +2.80 & 0.0928 \\
SigLIP-B I & 0.3020 & 70.27 & 70.02 & 52.13 & 70.16 & 68.65 & +1.50 & 0.0016 \\
SigLIP-B T & 0.3020 & 63.63 & 63.28 & 46.67 & 64.87 & 63.06 & +1.81 & 0.0016 \\
SigLIP-B Oxford & 0.3098 & 32.76 & 34.14 & 24.96 & 33.14 & 32.63 & +0.51 & 1.0000 \\
}

\textbf{Sampling units.} The 51 families in Table~\ref{tab:app_holm} contain 470 tests. Of 163 ILIAS image tests, 109 use 1,000 instance clusters. The other 54 use 1,232 queries and may understate uncertainty. Reading down the left half of the ledger and then down the right, these are the image rows of families 5--6, 8--15, 29--34 and 38--39. This includes matched-storage, solver, PQ and adapted SuperGlobal results. The 76 exact tests are restricted to landmarks. The other 394 use bootstrap probabilities. Appendix~\ref{app:cluster} reports a separate sensitivity check without replacing these values. For the 518px diagnostic, counting ties for the global descriptor, the archived 98.476\% implies 60,661 of 61,600 candidate occurrences.

\clearpage
\section{Additional Checks on the Original Five-View Method}
\label{app:later}
Appendices~\ref{app:later}--\ref{app:cluster} report subsequent experiments separately from the original results. They do not replace the primary MaxSim and RawMax pipeline, change any original candidate list, or enter the 51 original test families. The natural-scene queries had been examined before these checks. Unless stated otherwise, intervals are pointwise 95\% paired bootstrap intervals. A star denotes Holm-adjusted $p<0.05$ within the indicated family. Repeated fits or permutations are averaged within query before resampling whole objects and retaining their query counts.

\subsection{Holding Proposed Centers or Crop Size Fixed}
One Core run keeps the four proposed coverage centers and changes the side rule. All methods fit a separate quantizer at 128 bytes per view. Each retrieves 50 images by inner product and revisits them with three crops. Border handling may shift the realized centers. Fixed size leads on both SigLIP tasks and adaptive sizing leads on DINOv2. Neither OpenCLIP difference is conclusive.

\DFtable{tab:follow_side}{Core. Fixed side 0.35 minus adaptive sizing after RawMax, one family of five tests. These data are from a separate run. For example, the fixed-side SigLIP image score here must not be substituted into the position comparison below.}{lrrrrrr}{&\multicolumn{2}{c}{First pass}&\multicolumn{2}{c}{After revisiting}&\multicolumn{2}{c}{Fixed $-$ adaptive}\\\cmidrule(lr){2-3}\cmidrule(lr){4-5}\cmidrule(lr){6-7}Encoder&Adaptive&Fixed&Adaptive&Fixed&Difference [interval]&Holm $p$}{%
SigLIP I & 67.00 & 68.24 & 71.10 & 71.98 & $+0.87\, [0.34,1.41]$ & 0.0048 \\
SigLIP T & 59.61 & 60.78 & 66.08 & 66.80 & $+0.73\, [0.16,1.30]$ & 0.0354 \\
OpenCLIP I & 73.47 & 73.77 & 78.54 & 78.36 & $-0.19\, [-0.61,0.23]$ & 0.7503 \\
OpenCLIP T & 65.99 & 66.48 & 73.41 & 73.50 & $+0.10\, [-0.31,0.50]$ & 0.7503 \\
DINOv2 I & 52.36 & 50.67 & 54.82 & 54.10 & $-0.72\, [-1.07,-0.39]$ & 0.0010 \\
}

At side 0.35, Own is Fix. Grid takes quadrant centers, Donor borrows four centers from another image in a random cycle and Peak selects separated maxima. Each arm uses its own ranking. The position and Peak records match exactly on all Own per-query AP values at three stages (Appendix~\ref{app:history}). Appendix~\ref{app:peakdetails} gives the peak rule and all fifteen probabilities.

\DFtable{tab:follow_centers}{Core. All four layouts use five views and 640 code bytes per image. Donor uses permutation seed 1729 in this table. Both endpoints report mAP.}{lrrrrrrrr}{&\multicolumn{4}{c}{First pass}&\multicolumn{4}{c}{After revisiting}\\\cmidrule(lr){2-5}\cmidrule(lr){6-9}Task&Own&Grid&Donor&Peak&Own&Grid&Donor&Peak}{%
SigLIP I & 67.74 & 49.48 & 51.58 & 64.88 & 71.58 & 60.45 & 62.18 & 70.03 \\
SigLIP T & 60.31 & 43.72 & 45.60 & 58.46 & 66.44 & 57.12 & 57.59 & 65.58 \\
OpenCLIP I & 73.62 & 55.01 & 58.20 & 72.12 & 78.73 & 68.97 & 70.35 & 77.06 \\
OpenCLIP T & 66.35 & 45.54 & 48.51 & 65.44 & 73.30 & 62.24 & 64.32 & 72.49 \\
DINOv2 I & 50.61 & 44.57 & 46.04 & 49.15 & 54.30 & 51.87 & 52.22 & 52.59 \\
}
\DFtable{tab:follow_positions}{Own minus each competitor in points. Grid and Donor are first-pass differences, with Donor averaged over three permutations. These ten tests are separate from the 15 Peak tests. R is positive recall at 50. The final column concerns the final Peak contrast.}{lrrrrrr}{Task&Grid&Donor&Peak first&Peak R&Peak final&Final $p$}{%
SigLIP I & $+18.27^{*}$ & $+16.19^{*}$ & $+2.86^{*}$ & $+1.80^{*}$ & $+1.55^{*}$ & 0.0240 \\
SigLIP T & $+16.59^{*}$ & $+15.22^{*}$ & $+1.85^{*}$ & $+2.35^{*}$ & $+0.85$ & 0.1448 \\
OpenCLIP I & $+18.61^{*}$ & $+15.70^{*}$ & $+1.50^{*}$ & $+2.10^{*}$ & $+1.67^{*}$ & 0.0030 \\
OpenCLIP T & $+20.81^{*}$ & $+17.39^{*}$ & $+0.91$ & $+1.12$ & $+0.82$ & 0.1016 \\
DINOv2 I & $+6.04^{*}$ & $+4.77^{*}$ & $+1.46^{*}$ & $+2.44^{*}$ & $+1.71^{*}$ & 0.0030 \\
}

\textbf{Interpretation.} At this scale, moving from a fixed quadrant layout to an image-specific layout helps. The difference from a simple saliency rule is much smaller. Only the three image-query differences from Peak after revisiting pass correction. This result concerns fixed-sized windows on Core. It cannot establish a need for adaptive sizing on a larger gallery.

\clearpage
\section{Sensitivity to Region Size and Readout}
\label{app:geometry}
For a fixed side $s$, let $G(s)$ be the first-pass mAP of Own minus Donor. The same random cycle, seed 1729, assigns each center pattern to one other gallery image at each size. Five of 4,715 assigned pairs depict the same instance. The cycle preserves the distribution of layouts in continuous normalized coordinates at that size. Candidate rankings, quantization fits and the relationship between a window and its image can change.

\DFtable{tab:follow_gap}{Core. The three columns on each side report $G(s)$ in mAP points. The middle column compares the two endpoint gaps with PQ, at 640 code bytes per image. FP uses the uncompressed views.}{lrrrrrrr}{&\multicolumn{3}{c}{PQ}&\multicolumn{1}{c}{PQ difference}&\multicolumn{3}{c}{FP}\\\cmidrule(lr){2-4}\cmidrule(lr){6-8}Task&.35&.45&.60&$G(.35)-G(.60)$ [interval]&.35&.45&.60}{%
SigLIP I & +16.16 & +11.90 & +6.49 & $+9.67\, [8.37,10.96]$ & +15.32 & +11.49 & +5.69 \\
SigLIP T & +14.72 & +11.42 & +5.76 & $+8.96\, [7.44,10.47]$ & +14.48 & +11.22 & +5.83 \\
OpenCLIP I & +15.42 & +11.24 & +5.02 & $+10.41\, [9.04,11.71]$ & +15.13 & +11.20 & +4.76 \\
OpenCLIP T & +17.84 & +12.37 & +5.36 & $+12.48\, [10.83,14.12]$ & +17.06 & +11.80 & +6.19 \\
DINOv2 I & +4.57 & +1.68 & +0.49 & $+4.08\, [2.97,5.19]$ & +4.70 & +1.46 & +0.66 \\
}
This is a post hoc comparison. Under one fit and permutation all five paired changes have adjusted $p=0.0010$ (10,000 paired object resamples, Holm over five). These tests do not account for selection. The three-permutation test above is separate.

\DFtable{tab:follow_geom}{Archived geometry. For each encoder and side, 18,860 paired window positions. Shifted is the fraction of proposed centers moved by clipping. Distances use Euclidean displacement of Own and Donor centers after pixel rounding in width- and height-normalized coordinates. Area is the mean union of four windows as a percentage of the frame.}{lrrrrrrrr}{Encoder&Side&Shifted (\%)&10th&Median&90th&Median/side&Own area&Donor area}{%
SigLIP & 0.35 & 48.2 & 0.107 & 0.430 & 0.681 & 1.227 & 43.117 & 43.119 \\
SigLIP & 0.45 & 60.1 & 0.087 & 0.398 & 0.609 & 0.884 & 61.655 & 61.654 \\
SigLIP & 0.60 & 78.3 & 0.030 & 0.337 & 0.486 & 0.561 & 79.968 & 79.969 \\
OpenCLIP & 0.35 & 32.6 & 0.130 & 0.392 & 0.663 & 1.120 & 44.609 & 44.607 \\
OpenCLIP & 0.45 & 53.6 & 0.115 & 0.371 & 0.601 & 0.824 & 63.733 & 63.732 \\
OpenCLIP & 0.60 & 75.9 & 0.079 & 0.314 & 0.476 & 0.524 & 82.442 & 82.443 \\
DINOv2 & 0.35 & 33.3 & 0.132 & 0.388 & 0.655 & 1.108 & 43.951 & 43.950 \\
DINOv2 & 0.45 & 53.8 & 0.119 & 0.365 & 0.590 & 0.810 & 61.995 & 61.996 \\
DINOv2 & 0.60 & 75.2 & 0.084 & 0.305 & 0.463 & 0.508 & 80.388 & 80.390 \\
}
\textbf{A geometric limitation.} Narrow windows can lose more information when displaced, but the realized displacement itself also shrinks for larger windows. At side 0.60, 75--79\% of proposed centers move when clipped. The mean union areas of Own and Donor differ by less than 0.003 points after rounding. This does not separate the influence of moving a window farther from that of making it narrower.

\DFtable{tab:follow_updates}{DINOv2-L on Core. At fixed anchor readout, Joint uses the feature and spatial affinity and Space removes the feature term. Dynamic updates the covered mass, whereas static uses initial gains. Radius is the exclusion radius in patch cells. IoU averages six within-image window pairs. Three fits per row.}{llrrrrr}{Kernel&Gain&Radius&IoU&First mAP&Recall@50&Final mAP}{%
Joint & dynamic & 0 & 0.05 & 50.27 & 73.08 & 54.15 \\
Joint & dynamic & 2 & 0.04 & 50.32 & 73.27 & 54.23 \\
Joint & static & 0 & 0.49 & 47.09 & 66.82 & 49.90 \\
Joint & static & 2 & 0.15 & 49.66 & 70.90 & 52.45 \\
Space & dynamic & 0 & 0.02 & 49.98 & 73.68 & 54.18 \\
Space & dynamic & 2 & 0.03 & 50.00 & 73.76 & 54.18 \\
Space & static & 0 & 0.61 & 46.76 & 68.19 & 50.92 \\
Space & static & 2 & 0.19 & 49.23 & 71.43 & 52.87 \\
}
At radius two, updating coverage improves the final score by 1.78 points for Joint and 1.31 for Space. The two dynamic scores differ by only 0.05 points. This check does not support a general claim that the semantic term is necessary.

\clearpage
\section{Matched Scoring and Candidate Admission}
\label{app:admission}
\subsection{A Separate Compressed Search on the Expanded Gallery}
On 54,715 images, give SF and the overlapping four-corner index (Wide) five 128-byte codes each. Give the sliding grid (Slide) ten 64-byte codes. Each bank uses a separate gallery fit at seed 1729. Use the same 1,000 instances for each task. The 50,000 added rows count as negatives. We abbreviate SigLIP-B, OpenCLIP-L and DINOv2-reg-L by SigLIP, OpenCLIP and DINOv2. Exact RGB checks found 49,945 distinct distractors and no exact overlap with Core. No semantic screening was performed.

This follow-up uses cosine search on the reconstructed views, denoted $U$, before taking their maximum. Each bank reranks its own first 50 with the same crop maximum $z$, using $U^+=\max(U,z)$ and retaining its own suffix. This differs from the original inner-product search. Group-end precision counts all items with at least the positive's score within the block, including all higher blocks. AP includes positives in the suffix.

\DFtable{tab:follow_expanded}{Expanded ILIAS. The first-pass differences are descriptive. The final differences form a post hoc family of ten comparisons. Intervals condition on one fitted bank per layout and encoder.}{lrrrrrrr}{&\multicolumn{3}{c}{Final mAP}&\multicolumn{2}{c}{SF $-$ Wide}&\multicolumn{2}{c}{SF $-$ Slide}\\\cmidrule(lr){2-4}\cmidrule(lr){5-6}\cmidrule(lr){7-8}Task&SF&Wide&Slide&First&Final [interval]&First&Final [interval]}{%
SigLIP I & 68.87 & 64.63 & 67.10 & +9.94 & $+4.23^{*}\,[3.13,5.36]$ & +4.65 & $+1.76^{*}\,[0.85,2.73]$ \\
SigLIP T & 58.40 & 56.90 & 54.29 & +7.55 & $+1.50^{*}\,[0.44,2.58]$ & +12.27 & $+4.11^{*}\,[3.09,5.15]$ \\
OpenCLIP I & 77.98 & 74.00 & 74.99 & +10.66 & $+3.98^{*}\,[3.12,4.88]$ & +7.41 & $+2.99^{*}\,[2.14,3.85]$ \\
OpenCLIP T & 67.33 & 64.89 & 62.34 & +7.14 & $+2.44^{*}\,[1.49,3.39]$ & +15.59 & $+5.00^{*}\,[3.91,6.10]$ \\
DINOv2 I & 46.16 & 42.86 & 43.28 & +6.38 & $+3.30^{*}\,[2.64,3.95]$ & +5.58 & $+2.89^{*}\,[2.26,3.52]$ \\
}

Every initial lead narrows. For SigLIP image, SF gains 3.67 points from revisits while Wide gains 9.38. Their difference reduces the lead from 9.94 to 4.23. The intervention benefits both systems and the weaker grid gains more. These are descriptive changes without a separate interaction test.

\DFtable{tab:follow_feedback}{No additional reads of gallery pixels for $U$, QE, DBA and their combination. $U_b^+$ instead changes the scoring rule on the original dot-product head. $U^+$ selects by cosine throughout. The final contrast belongs to the 60 comparisons of $U^+$ against the four code-only alternatives.}{llrrrrrrr}{Task&Bank&$U$&QE&DBA&Both&$U_b^+$&$U^+$&$U^+-$QE}{%
SigLIP I & SF & 65.19 & 64.56 & 59.65 & 54.86 & 68.04 & 68.87 & $+4.30^{*}\,[3.43,5.20]$ \\
 & Wide & 55.25 & 55.66 & 49.40 & 44.45 & 62.87 & 64.63 & $+8.98^{*}\,[7.81,10.16]$ \\
 & Slide & 60.54 & 60.38 & 56.62 & 52.22 & 63.55 & 67.10 & $+6.72^{*}\,[5.65,7.80]$ \\
\midrule
SigLIP T & SF & 52.17 & 52.30 & 49.33 & 49.47 & 58.30 & 58.40 & $+6.10^{*}\,[5.10,7.14]$ \\
 & Wide & 44.63 & 44.77 & 43.59 & 43.71 & 56.95 & 56.90 & $+12.12^{*}\,[10.87,13.40]$ \\
 & Slide & 39.91 & 39.94 & 39.35 & 39.37 & 53.98 & 54.29 & $+14.34^{*}\,[13.02,15.71]$ \\
\midrule
OpenCLIP I & SF & 73.50 & 74.54 & 71.06 & 70.17 & 77.40 & 77.98 & $+3.45^{*}\,[2.51,4.37]$ \\
 & Wide & 62.84 & 64.67 & 60.44 & 59.55 & 72.80 & 74.00 & $+9.33^{*}\,[8.16,10.53]$ \\
 & Slide & 66.09 & 66.98 & 64.43 & 63.80 & 71.21 & 74.99 & $+8.01^{*}\,[6.89,9.16]$ \\
\midrule
OpenCLIP T & SF & 60.11 & 61.78 & 59.34 & 60.97 & 67.19 & 67.33 & $+5.56^{*}\,[4.60,6.53]$ \\
 & Wide & 52.97 & 54.44 & 52.96 & 54.33 & 64.93 & 64.89 & $+10.45^{*}\,[9.26,11.66]$ \\
 & Slide & 44.52 & 45.70 & 43.80 & 44.99 & 60.57 & 62.34 & $+16.64^{*}\,[15.35,17.94]$ \\
\midrule
DINOv2 I & SF & 43.64 & 43.14 & 43.54 & 42.87 & 46.22 & 46.16 & $+3.03^{*}\,[2.25,3.81]$ \\
 & Wide & 37.27 & 36.42 & 37.26 & 36.36 & 42.83 & 42.86 & $+6.44^{*}\,[5.47,7.41]$ \\
 & Slide & 38.07 & 37.33 & 38.01 & 37.29 & 43.18 & 43.28 & $+5.95^{*}\,[4.98,6.93]$ \\
}
For QE, add the normalized winning reconstructions of the top five images to the unit query, weighted by cubed nonnegative cosine scores. Normalize and search again. DBA re-encodes each global view after aggregation with its five nearest global neighbors, retaining the local codes. These are compressed adaptations. They do not test every learned local matcher. On OpenCLIP image, SF gains 3.45 points over QE but wins on 389 objects, loses on 346 and ties on 265. Its adjusted sign probability is 0.1213 in a separate 60-test family.

\clearpage
\section{When Rescoring Changes the Value of Another Read}
\label{app:scoring}
These are empirical substitutions on stored scores. They involve no optimization of average precision. For the same inner-product shortlist, $D_b$ first scores each reconstructed region by one minus half its squared distance to the query and then takes the maximum. Raw denotes the original \texttt{RawMax} pipeline. Comparing $D_b$ to Raw simultaneously changes the reference and removes crops. To isolate the effect of new pixels, compare $D_b$ to $D_b^+=\max(D_b,z)$ on that same list.

\DFtable{tab:follow_panels}{Six panels. One setting combines encoder, layout and rate averaged over three fits. Own fixes side 0.35 and Both includes Wide. $Q$, $N$, $P$ and $K$ count queries, gallery images, positives and settings. The final columns show ranges and positive counts on fixed dot lists.}{lrrrlrrrccr}{Panel&$Q$&$N$&$P$&Layout&B/img&$K$&$D_b-$Raw&$D_b>U_b$&$D_b^+>D_b$&$D_b^+-D_b$}{%
UK-A & 1,000 & 3,000 & 3 & Own & 640 & 3 & $+1.35$ to $+2.13$ & 3 & 1 & $-0.07$ to $+0.03$ \\
SMVS & 941 & 941 & 1 & Own & 640 & 3 & $+3.79$ to $+6.21$ & 3 & 2 & $-0.09$ to $+0.80$ \\
UK-B & 1,550 & 4,650 & 3 & Both & 320 / 640 & 12 & $+0.19$ to $+10.23$ & 12 & 3 & $-0.39$ to $+1.56$ \\
Washington & 300 & 1,500 & 5 & Both & 320 / 640 & 12 & $+4.19$ to $+9.09$ & 12 & 7 & $-0.09$ to $+0.15$ \\
ZuBuD & 85 & 1,005 & 5 & Both & 320 / 640 & 12 & $+0.73$ to $+13.44$ & 11 & 6 & $-0.34$ to $+0.36$ \\
COIL-100 & 100 & 500 & 5 & Both & 320 / 640 & 12 & $+0.63$ to $+2.83$ & 5 & 6 & $-0.02$ to $+0.24$ \\
}
UK-A and UK-B partition the UKBench quartets. SMVS uses 941 retained pairs. Washington RGB-D uses RGB crops from disjoint capture sequences. ZuBuD retains the lowest-numbered query for each represented building. COIL-100 uses one frontal query and five gallery views per object. These are different protocols from the adaptive Core experiments.

The apparent gain from a new crop depends on the stored score it competes with. $D_b$ exceeds Raw in 54 of 54 means. Crops on top of $D_b$ help in 25, hurt in 26 and tie in three. On SMVS with SigLIP, Raw gives 58.37, $D_b$ gives 64.58 and $D_b^+$ gives 64.91. The last increment is 0.33 points.

\DFtable{tab:follow_views}{Correction before pooling. $b_{64}$ evaluates the inner products in FP64. $W$ corrects the original winner, $W_2$ the two strongest views and $D$ all views. Intervals refer to equal-weight means. The last column counts positive contrasts passing Holm in families of 120 and 96 tests.}{rlrrrrr}{Settings&Change&Mean&95\% interval&Positive&Negative&Adjusted}{%
30 & $W-b_{64}$ & +3.098 & [2.811, 3.395] & 30 & 0 & 30 \\
30 & $W_2-W$ & +0.429 & [0.380, 0.482] & 30 & 0 & 22 \\
30 & $D-W_2$ & +0.140 & [0.116, 0.166] & 28 & 2 & 14 \\
30 & $D-W$ & +0.570 & [0.504, 0.637] & 30 & 0 & 22 \\
\midrule
24 & $W-b_{64}$ & +2.714 & [2.063, 3.358] & 24 & 0 & 13 \\
24 & $W_2-W$ & +0.278 & [0.195, 0.374] & 20 & 4 & 4 \\
24 & $D-W_2$ & +0.086 & [0.039, 0.144] & 16 & 6 & 1 \\
24 & $D-W$ & +0.364 & [0.244, 0.508] & 20 & 4 & 4 \\
}
In the first 30 settings, UK-A through Washington, the winner changes in 717,519 of 4,203,450 candidate occurrences. Reselection adds 0.570 points beyond correction. Four of 24 further $D-W$ means are negative.

\DFtable{tab:follow_nested}{Adaptive SF. First five numbers show $D_b$ minus Raw at the indicated numbers of added distractors, using the full-gallery fit or a fit restricted to Core. Last four columns give expanded-gallery mAP with separate first passes.}{lrrrrrrrrr}{Task&Full 0&5k&50k&Core 0&Core 50k&Raw&$U^+$&$D^+$&QE}{%
SigLIP I & -1.62 & -1.44 & -0.82 & -2.15 & -1.96 & 65.53 & 68.87 & 68.66 & 64.56 \\
SigLIP T & -14.04 & -14.35 & -14.34 & -14.08 & -16.85 & 58.12 & 58.40 & 17.57 & 52.30 \\
OpenCLIP I & -2.74 & -2.79 & -3.17 & -2.82 & -3.87 & 76.37 & 77.98 & 77.54 & 74.54 \\
OpenCLIP T & -11.02 & -11.88 & -13.22 & -11.57 & -20.83 & 66.90 & 67.33 & 40.35 & 61.78 \\
DINOv2 I & -2.34 & -2.77 & -2.79 & -3.77 & -3.63 & 45.42 & 46.16 & 45.97 & 43.14 \\
}
The sign reverses on ILIAS and remains reversed when we remove the 50,000 added rows. This particular distractor set is unnecessary for the sign. Other differences between the panels remain.

\clearpage
\section{Held-Out Objects and Code-Length Sensitivity}
\label{app:outside}
\subsection{Cross-View Retrieval on a Controlled Turntable}
We defined a test on the Amsterdam Library of Object Images (ALOI, Geusebroek, Burghouts and Smeulders, \emph{IJCV} 61, 103--112, 2005). We fixed the split and tests in a local plan before evaluating these objects, after inspecting other panels. Of 1,000 objects, exclude 144 from two previous lists. Use 24 of the excluded objects for implementation checks only. At the five chosen angles, all 5,000 source frames decoded without exact RGB duplicates. Each of the 856 retained objects supplies one query at zero degrees and four relevant images at $70^\circ$, $145^\circ$, $215^\circ$ and $290^\circ$. The shared gallery has 3,424 frames. The following are the excluded IDs.

\begingroup\fontsize{8.5}{10}\selectfont\ttfamily

\noindent 4, 15, 17, 19, 22, 25, 52, 53, 58, 67, 69, 91, 98, 99, 117, 122\par
\noindent 126, 138, 143, 148, 160, 162, 164, 165, 170, 174, 176, 184, 186, 195, 199, 212\par
\noindent 232, 242, 243, 257, 275, 280, 283, 285, 287, 299, 308, 310, 311, 321, 326, 332\par
\noindent 334, 348, 361, 380, 391, 395, 398, 401, 405, 439, 445, 454, 458, 459, 464, 469\par
\noindent 471, 472, 481, 483, 491, 494, 499, 500, 512, 513, 520, 521, 527, 533, 547, 550\par
\noindent 552, 559, 564, 567, 575, 576, 579, 597, 602, 616, 623, 624, 630, 641, 648, 651\par
\noindent 658, 681, 687, 688, 723, 749, 754, 757, 759, 763, 764, 765, 771, 772, 783, 791\par
\noindent 792, 803, 826, 827, 828, 830, 831, 836, 837, 841, 852, 859, 862, 867, 870, 871\par
\noindent 881, 890, 906, 910, 911, 917, 933, 942, 945, 947, 950, 967, 978, 983, 986, 995\par

\endgroup

\DFtable{tab:follow_outside}{ALOI. Each bank uses 640 code bytes and the same cosine retrieval and three-crop reranker. Donor exchanges centers between objects at the same angle, preserving the receiving image's four side fractions. Table entries average three fits. Stars refer to the four SF versus grid differences.}{lrrrrrr}{Encoder&SF&Wide&Slide&Donor&SF $-$ Wide&SF $-$ Slide}{%
SigLIP & 91.07 & 91.90 & 90.88 & 90.96 & $-0.84^{*}\,[-1.11,-0.57]$ & $+0.18\,[-0.17,0.54]$ \\
DINOv2 & 90.22 & 90.28 & 88.02 & 90.15 & $-0.06\,[-0.27,0.14]$ & $+2.19^{*}\,[1.73,2.66]$ \\
}
SF loses to Wide with SigLIP and leads Slide with DINOv2. The other two contrasts are unresolved. The center replacement uses one donor cycle. The final differences against Donor are 0.10 and 0.07 points. No center contrast survives correction. These observations limit transfer to centered objects. They do not show that the layouts are equivalent.

\DFtable{tab:follow_rate}{First-pass image retrieval on the original descriptors. FP is an uncompressed dot product. Numbers above the remaining columns are bytes per view. Each entry averages three fits for PQ. The two five-view indices use half the per-image storage of Slide at a given rate.}{lrrrrrrrrr}{&\multicolumn{3}{c}{SF}&\multicolumn{3}{c}{Slide}&\multicolumn{3}{c}{Wide}\\\cmidrule(lr){2-4}\cmidrule(lr){5-7}\cmidrule(lr){8-10}Panel / encoder&FP&64&128&FP&64&128&FP&64&128}{%
ALOI / SigLIP & 91.50 & 90.19 & 91.22 & 92.16 & 90.98 & 91.84 & 92.13 & 91.11 & 91.97 \\
ALOI / DINOv2 & 90.93 & 86.29 & 89.71 & 91.11 & 86.88 & 89.93 & 91.02 & 87.08 & 89.92 \\
Core / SigLIP & 70.20 & 66.54 & 69.28 & 70.95 & 66.32 & 69.67 & 62.78 & 57.88 & 61.28 \\
Core / DINOv2 & 53.65 & 47.49 & 52.02 & 50.67 & 44.50 & 48.87 & 46.61 & 40.87 & 44.87 \\
}

\DFtable{tab:follow_paths}{Post hoc rate sensitivity. Equal storage compares SF128 with Slide64. Equal 64 and Equal 128 use a common number of bytes per view. Upgrade is Slide128 minus Slide64. Rate and Layout sum to the equal-storage gap before rounding.}{lrrrrrr}{Task&Equal storage&Equal 64&Equal 128&Upgrade&Rate&Layout}{%
ALOI / SigLIP & +0.240 & -0.791 & -0.620 & +0.860 & +0.945 & -0.706 \\
ALOI / DINOv2 & +2.822 & -0.595 & -0.223 & +3.045 & +3.231 & -0.409 \\
Core / SigLIP & +2.954 & +0.219 & -0.391 & +3.345 & +3.040 & -0.086 \\
Core / DINOv2 & +7.518 & +2.985 & +3.149 & +4.368 & +4.450 & +3.067 \\
}
The layout term averages both common-rate differences. The rate term averages the gains from doubling both rates separately. At 128 bytes per view the DINOv2 lead persists on Core and changes sign on ALOI, where the interval spans zero. These 72 fits reuse encodings and do not measure fit variation on expanded ILIAS.

\clearpage
\section{Object-Level Comparisons and Query Guidance}
\label{app:checks}
\DFtable{tab:follow_entities}{All planned ALOI contrasts. L compares layouts, C tests revisits against direct cosine and QE, P compares SF against the transferred centers, and R compares distance to Raw on the dot list. Holm adjustments are separate for the four families. Wins and losses count physical objects after averaging fit differences.}{llllrrrrr}{Encoder&Set&Left&Right&Difference [95\% interval]&Wins&Ties&Losses&Holm $p$}{%
SigLIP & L & SF $U^+$ & Wide $U^+$ & $-0.84^{*}\,[-1.11,-0.57]$ & 124 & 544 & 188 & 0.0008 \\
 & L & SF $U^+$ & Slide $U^+$ & $+0.18\,[-0.17,0.54]$ & 201 & 500 & 155 & 0.6371 \\
 & C & SF $U^+$ & SF $U$ & $-0.15\,[-0.27,-0.03]$ & 26 & 747 & 83 & 0.0930 \\
 & C & SF $U^+$ & SF QE & $+0.36\,[-0.02,0.77]$ & 158 & 536 & 162 & 0.2034 \\
 & C & Wide $U^+$ & Wide $U$ & $-0.07\,[-0.18,0.03]$ & 15 & 792 & 49 & 0.3700 \\
 & C & Wide $U^+$ & Wide QE & $+0.50^{*}\,[0.15,0.86]$ & 152 & 555 & 149 & 0.0294 \\
 & C & Slide $U^+$ & Slide $U$ & $-0.09\,[-0.24,0.04]$ & 17 & 790 & 49 & 0.3700 \\
 & C & Slide $U^+$ & Slide QE & $+1.32^{*}\,[0.91,1.74]$ & 201 & 512 & 143 & 0.0024 \\
 & P & SF FP & Donor FP & $+0.13\,[-0.07,0.35]$ & 63 & 735 & 58 & 0.7335 \\
 & P & SF $U$ & Donor $U$ & $+0.15\,[-0.06,0.37]$ & 159 & 547 & 150 & 0.7335 \\
 & P & SF $U^+$ & Donor $U^+$ & $+0.10\,[-0.09,0.29]$ & 166 & 539 & 151 & 0.7335 \\
 & R & SF $D_b$ & SF Raw & $+2.21^{*}\,[1.70,2.75]$ & 289 & 436 & 131 & 0.0004 \\
\midrule
DINOv2 & L & SF $U^+$ & Wide $U^+$ & $-0.06\,[-0.27,0.14]$ & 138 & 562 & 156 & 0.6371 \\
 & L & SF $U^+$ & Slide $U^+$ & $+2.19^{*}\,[1.73,2.66]$ & 241 & 516 & 99 & 0.0008 \\
 & C & SF $U^+$ & SF $U$ & $+0.51\,[0.13,0.92]$ & 142 & 594 & 120 & 0.0528 \\
 & C & SF $U^+$ & SF QE & $+1.96^{*}\,[1.40,2.54]$ & 222 & 509 & 125 & 0.0024 \\
 & C & Wide $U^+$ & Wide $U$ & $+0.37\,[0.05,0.70]$ & 105 & 656 & 95 & 0.0930 \\
 & C & Wide $U^+$ & Wide QE & $+1.83^{*}\,[1.31,2.39]$ & 205 & 535 & 116 & 0.0024 \\
 & C & Slide $U^+$ & Slide $U$ & $+1.14^{*}\,[0.61,1.67]$ & 187 & 566 & 103 & 0.0024 \\
 & C & Slide $U^+$ & Slide QE & $+4.14^{*}\,[3.36,4.93]$ & 295 & 462 & 99 & 0.0024 \\
 & P & SF FP & Donor FP & $+0.21\,[0.01,0.41]$ & 72 & 721 & 63 & 0.2028 \\
 & P & SF $U$ & Donor $U$ & $+0.28\,[-0.001,0.58]$ & 179 & 521 & 156 & 0.2630 \\
 & P & SF $U^+$ & Donor $U^+$ & $+0.07\,[-0.11,0.24]$ & 135 & 579 & 142 & 0.7335 \\
 & R & SF $D_b$ & SF Raw & $+1.41^{*}\,[0.65,2.17]$ & 211 & 474 & 171 & 0.0004 \\
}

\textbf{Fit and uncertainty.} On ALOI we use the original frozen 224px encoders, 12 PQ updates and up to 32,768 fitting vectors with seeds 1729--1731. The layout, crop, position and scoring families contain 4, 12, 6 and 2 comparisons respectively. The intervals use 10,000 paired resamples of physical IDs. The triplicate fits are averaged within a query. These objects were held out from the earlier object lists used in this study. We make no claim about encoder pretraining exposure.

\DFtable{tab:follow_guidance}{A separate Core guidance experiment on the uncompressed adaptive index. Hold the final scoring query and the shortlist fixed. Replace the localization query by a same-modality query for a different instance absent from that shortlist, or use saliency. Each column uses its own five-task correction.}{lrrr}{Task&True $-$ wrong&True $-$ saliency&True $-$ no revisit}{%
SigLIP I & $+3.16^{*}\,[2.60,3.73]$ & $+1.89^{*}\,[1.36,2.43]$ & $+3.58^{*}\,[2.97,4.20]$ \\
SigLIP T & $+3.80^{*}\,[3.07,4.53]$ & $+2.40^{*}\,[1.69,3.13]$ & $+4.62^{*}\,[3.83,5.42]$ \\
OpenCLIP I & $+2.91^{*}\,[2.41,3.43]$ & $+1.46^{*}\,[0.96,1.96]$ & $+3.42^{*}\,[2.87,3.96]$ \\
OpenCLIP T & $+2.02^{*}\,[1.53,2.54]$ & $+0.75^{*}\,[0.22,1.32]$ & $+2.98^{*}\,[2.34,3.64]$ \\
DINOv2 I & $+1.88^{*}\,[1.43,2.33]$ & $+1.19^{*}\,[0.69,1.70]$ & $+3.19^{*}\,[2.60,3.79]$ \\
}
Draw one eligible query row uniformly per list for each of seeds 1729--1731. Average the three wrong-query APs within the original query. Resample the 1,000 instances with all their queries for 10,000 paired replicates, weighting each query equally. Sal uses the offline weights with the same smoothing and peak separation as Q. These interventions differ from the center derangement in Figure~\ref{fig:causal_50k}. None of these comparisons replaces the localization rule on the cosine shortlists of the expanded gallery.

\clearpage
\section{Later Single-Request Timing Measurements}
\label{app:clock}
These SigLIP-B/16 image-query timings on 54,715 images differ from Table~\ref{tab:app_systems}. We time one request at a time on an RTX 4090 with eight CPU workers, from the query JPEG to the top 50 on the CPU. Lookup uses byte codes and FP16 centroids with FP64 sums. Full AP is computed afterwards. File caching is enabled. We retain no decoded pictures between requests.

\DFtable{tab:follow_small}{Initial 108 paired objects, 1,944 requests. U is cosine search. Its suffix number is the count of images revisited from its top 50. QE performs a second search using five winning reconstructions. The last five columns give milliseconds. Search, decode and finish report stage medians.}{llrrrrrrr}{Index&Mode&mAP&Recall@50&Median&95th&Search&Decode&Finish}{%
SF & U & 65.62 & 79.57 & 6.69 & 7.66 & 6.65 & 0.00 & 0.04 \\
 & QE & 64.73 & 80.11 & 8.92 & 12.46 & 8.89 & 0.00 & 0.03 \\
 & U5 & 66.52 & 79.57 & 28.12 & 43.34 & 6.64 & 2.33 & 18.61 \\
 & U10 & 67.62 & 79.57 & 39.92 & 57.54 & 6.59 & 3.49 & 29.45 \\
 & U20 & 68.41 & 79.57 & 64.32 & 97.20 & 6.63 & 5.81 & 51.40 \\
 & U50 & 69.77 & 79.57 & 153.68 & 211.87 & 6.72 & 17.49 & 129.68 \\
\midrule
Wide & U & 52.76 & 72.41 & 6.80 & 10.90 & 6.76 & 0.00 & 0.04 \\
 & QE & 52.91 & 72.43 & 8.98 & 13.60 & 8.94 & 0.00 & 0.03 \\
 & U5 & 55.35 & 72.41 & 28.47 & 46.69 & 6.69 & 2.31 & 18.90 \\
 & U10 & 57.65 & 72.41 & 40.32 & 65.45 & 6.67 & 3.46 & 29.67 \\
 & U20 & 61.51 & 72.41 & 64.17 & 98.57 & 6.63 & 5.85 & 51.46 \\
 & U50 & 64.18 & 72.41 & 153.54 & 166.86 & 6.55 & 17.96 & 128.75 \\
\midrule
Slide & U & 57.66 & 79.40 & 6.52 & 7.97 & 6.48 & 0.00 & 0.04 \\
 & QE & 59.21 & 79.98 & 8.70 & 9.72 & 8.67 & 0.00 & 0.03 \\
 & U5 & 60.58 & 79.40 & 27.86 & 34.35 & 6.45 & 2.28 & 18.72 \\
 & U10 & 62.51 & 79.40 & 39.52 & 47.23 & 6.45 & 3.51 & 29.33 \\
 & U20 & 64.53 & 79.40 & 63.40 & 74.62 & 6.49 & 5.72 & 51.17 \\
 & U50 & 67.27 & 79.40 & 152.60 & 165.06 & 6.49 & 16.83 & 129.32 \\
}

\DFtable{tab:follow_live}{A further 882 objects, 5,292 requests, after a separate warmup. Search includes encoding the query. Finish includes any localization and crop encoding and the final sort and CPU transfer. Stage medians need not sum to median elapsed time.}{llrrrrrrr}{Index&Mode&mAP&Recall@50&Median&95th&Search&Decode&Finish}{%
SF & QE & 65.37 & 80.29 & 9.03 & 10.39 & 8.99 & 0.00 & 0.03 \\
 & U50 & 69.91 & 81.08 & 152.89 & 172.33 & 6.69 & 14.86 & 131.38 \\
\midrule
Wide & QE & 56.36 & 76.45 & 9.04 & 10.36 & 9.01 & 0.00 & 0.03 \\
 & U50 & 65.88 & 76.39 & 152.30 & 168.39 & 6.69 & 13.70 & 131.33 \\
\midrule
Slide & QE & 61.22 & 79.99 & 8.83 & 10.14 & 8.80 & 0.00 & 0.03 \\
 & U50 & 68.13 & 79.54 & 151.79 & 168.66 & 6.62 & 13.49 & 131.30 \\
}

\DFtable{tab:follow_quantiles}{SF elapsed time divided by grid time at 50 visits. Ratios compare marginal quantiles. We report central 98.75\% percentile intervals for four comparisons within each resampling method.}{llrrrrr}{Grid&Quantile&SF (ms)&Grid (ms)&Ratio&By object&By square}{%
Wide & p50 & 152.89 & 152.30 & 1.004 & [0.997, 1.010] & [0.997, 1.010] \\
Wide & p95 & 172.33 & 168.39 & 1.023 & [0.914, 1.217] & [0.929, 1.217] \\
Slide & p50 & 152.89 & 151.79 & 1.007 & [0.999, 1.014] & [0.999, 1.014] \\
Slide & p95 & 172.33 & 168.66 & 1.022 & [0.873, 1.189] & [0.865, 1.190] \\
}

Draw one query per object and permute the objects with seed 1729. Use two checks, four warmups, 108 pilot objects, four more warmups and 882 further objects. Randomized Williams squares balance order. The follow-up has 147 squares of six objects and 36 requests each. We resample objects or intact squares 10,000 times. Both median intervals lie within the prespecified 0.90--1.10 band. Neither tail interval excludes a 10\% penalty. On the follow-up sample SF with 50 visits gains 4.53 points over SF with QE at 16.94 times the median latency. These figures describe one service pattern and hardware configuration.

\clearpage
\section{Matched Five-View Retrieval on Held-Out Videos}
\label{app:matched}
\subsection{Do the Two Stages Still Help under One Protocol?}
An offline layout can improve admission while leaving less for a second look to recover. To distinguish these effects we specified a single comparison on a source previously unused for method selection in this retrieval study. We retained the original maximum inner product and RawMax throughout. The local plan preceded retrieval on the new panel. We did not tune the layouts or select checkpoints on the results.

\paragraph{Object-to-frame retrieval.}
We use the semi-supervised train and validation videos from DAVIS 2017 (Pont-Tuset et al., \emph{The 2017 DAVIS Challenge on Video Object Segmentation}, 2017). We define a retrieval task on the 480p frames and track IDs. It is separate from the segmentation benchmark. Use a tight rectangular crop of each annotated first-frame object as query. The mask defines the box only. Search all full frames from the second half of all included clips. A positive shows the same annotated track in the same clip. We exclude three first-frame objects with no later positive. This gives 194 queries, 3,018 gallery frames, 6,403 positive pairs and 87 videos. Within-video background and pose can persist over time. Success does not establish cross-camera recognition.

\paragraph{Equal code and crop budgets.}
SF uses the original marginal centers and adaptive sides. Fix keeps the proposed centers and sets all sides to 0.35. Peak chooses four separated maxima of the smoothed attention--rarity map at side 0.35. Wide uses the four 0.60 corner windows. Every bank includes one full frame and stores five 128-byte PQ codes. Each retrieves its own top 50. Keep that head and its tail fixed while using no read ($b$), image saliency (Sal) or the actual query (Q) to guide three crops per admitted image. Sal uses the same two-peak rule and scales as Q, replacing only the localization map. The original query scores every crop.

\DFtable{tab:newpanel}{Mean AP and positive recall at 50 on the same 194 queries. The three score columns are $b$, Sal and Q. Changes in points are calculated before rounding. Reranking preserves the admitted set.}{llrrrrrr}{Encoder&Bank&$b$&Recall@50&Sal&Q&Q $-b$&Q $-$ Sal}{%
SigLIP-B & SF & 75.09 & 78.48 & 75.52 & 76.75 & +1.66 & +1.23 \\
 & Fix & 77.11 & 80.26 & 77.14 & 78.25 & +1.14 & +1.11 \\
 & Peak & 76.04 & 79.60 & 76.18 & 77.54 & +1.50 & +1.36 \\
 & Wide & 78.83 & 82.34 & 78.41 & 79.82 & +0.99 & +1.41 \\
\midrule
DINOv2-L & SF & 86.97 & 89.91 & 86.70 & 87.60 & +0.63 & +0.90 \\
 & Fix & 86.43 & 90.00 & 86.62 & 87.75 & +1.32 & +1.13 \\
 & Peak & 87.30 & 90.83 & 87.14 & 87.85 & +0.55 & +0.72 \\
 & Wide & 86.35 & 89.85 & 86.52 & 87.30 & +0.96 & +0.78 \\
}

\par\noindent\begin{minipage}{\linewidth}
\centering\includegraphics[width=.63\linewidth]{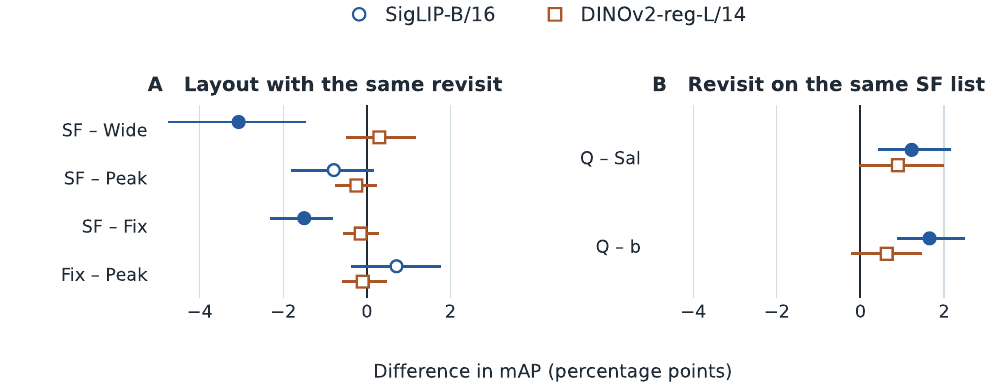}
\captionof{figure}{Paired effects on the same videos. Filled markers pass the 20-test Holm correction. Pointwise 95\% intervals and individual fits appear in Table~\ref{tab:newtests}.}\label{fig:newpanel}\end{minipage}\par
\paragraph{Scoring and ties.}
Rank by the maximum inner product. Within a tie at 50 prefer the lower gallery index for admission. Reorder the 50 by the larger of the stored score and the maximum over three crops, preserving the tail. AP includes all positives and uses precision at the last rank of a tied group, keeping the same head boundary for each visit rule. Two of 4,656 lists split a tie involving a positive, both for DINOv2 Wide. Without splitting ties the first-pass mean for that cell changes by 0.0024 points.

\clearpage
\subsection{Paired Comparisons and Interactions}
\label{app:paired}
\paragraph{Protocol and reuse.}
Order all 90 videos by SHA-256 of the fixed UTF-8 split key \texttt{v9check|} followed by the sequence name. The first two have 46 later frames, fewer than needed for a top 50. Following the fixed rule, reserve the first three for implementation checks. Use the remaining 87 for the reported results. For a clip of length $n$, gallery indices begin at $\lceil n/2\rceil$, starting from zero. Ignore background and void pixels. Exact file and RGB checks removed no duplicate frames. All layouts within each model use identical query images, gallery order and frozen preprocessing.

Fit the 256 centers in each subspace with 12 updates, using all 15,090 view vectors of that bank. Save byte codes and FP16 centroids. Sum inner-product lookups in FP32. Each encoder uses a single device throughout its comparisons (SigLIP on an RTX 4090 and DINOv2 on an RTX 5090). A hardware-only amendment preceded inference. Shared candidate pairs and identical pixel rectangles reuse scores and encodings within a model. We make no runtime comparison between the models.

\paragraph{Paired effects.}
For a baseline bank $G$ and visit rule $r$, let $I_G(r)$ be the query-level difference between the improvement from $r$ to Q on SF and the corresponding improvement on $G$. Positive values indicate a larger incremental benefit for SF. First average the three signed fit differences within a query. Resample complete videos with replacement 10,000 times (PCG64 seed 1729), dividing sampled sums by sampled query counts. Use pointwise percentile intervals, inclusive two-sided tails with add-one correction and one Holm family of 20 tests. The sample contains 87 clusters. Neither 194 queries nor three fits per setting constitute independent replicates.

\DFtable{tab:newtests}{Every planned comparison. The first three numeric columns are the signed differences by PQ seed. A star marks Holm $p<0.05$. Positive values favor the first named system or the larger incremental benefit for SF.}{llrrrcrr}{Encoder&Comparison&1729&1730&1731&Mean [95\% interval]&Raw $p$&Holm $p$}{%
SigLIP-B & SF $-$ Wide, Q & -3.01 & -3.03 & -3.17 & $-3.07^{*}\,[-4.77,-1.45]$ & 0.0004 & 0.0072 \\
 & SF $-$ Peak, Q & -0.69 & -0.92 & -0.76 & $-0.79\,[-1.82,0.17]$ & 0.1154 & 1.0000 \\
 & SF $-$ Fix, Q & -1.53 & -1.55 & -1.41 & $-1.50^{*}\,[-2.31,-0.81]$ & 0.0002 & 0.0040 \\
 & Fix $-$ Peak, Q & +0.84 & +0.63 & +0.65 & $+0.71\,[-0.38,1.76]$ & 0.1930 & 1.0000 \\
 & SF, Q $-$ Sal & +1.15 & +1.35 & +1.19 & $+1.23^{*}\,[0.42,2.16]$ & 0.0010 & 0.0170 \\
 & SF, Q $-$ b & +1.63 & +1.70 & +1.64 & $+1.66^{*}\,[0.88,2.51]$ & 0.0002 & 0.0040 \\
 & $I_{\rm Wide}(b)$ & +0.63 & +0.64 & +0.73 & $+0.66\,[-0.61,1.80]$ & 0.2874 & 1.0000 \\
 & $I_{\rm Wide}(\mathrm{Sal})$ & -0.36 & -0.06 & -0.13 & $-0.18\,[-1.29,0.78]$ & 0.7465 & 1.0000 \\
 & $I_{\rm Peak}(b)$ & +0.09 & +0.29 & +0.09 & $+0.16\,[-0.59,0.88]$ & 0.6735 & 1.0000 \\
 & $I_{\rm Peak}(\mathrm{Sal})$ & -0.22 & -0.04 & -0.15 & $-0.14\,[-0.58,0.29]$ & 0.5491 & 1.0000 \\
\midrule
DINOv2-L & SF $-$ Wide, Q & +0.32 & +0.29 & +0.28 & $+0.30\,[-0.50,1.18]$ & 0.5091 & 1.0000 \\
 & SF $-$ Peak, Q & -0.27 & -0.28 & -0.21 & $-0.25\,[-0.76,0.25]$ & 0.3264 & 1.0000 \\
 & SF $-$ Fix, Q & -0.11 & -0.23 & -0.11 & $-0.15\,[-0.58,0.28]$ & 0.4770 & 1.0000 \\
 & Fix $-$ Peak, Q & -0.15 & -0.05 & -0.10 & $-0.10\,[-0.60,0.48]$ & 0.6775 & 1.0000 \\
 & SF, Q $-$ Sal & +0.91 & +0.90 & +0.88 & $+0.90\,[-0.03,2.00]$ & 0.0620 & 0.9919 \\
 & SF, Q $-$ b & +0.86 & +0.38 & +0.65 & $+0.63\,[-0.22,1.47]$ & 0.1510 & 1.0000 \\
 & $I_{\rm Wide}(b)$ & -0.30 & -0.45 & -0.23 & $-0.33\,[-1.88,1.13]$ & 0.6989 & 1.0000 \\
 & $I_{\rm Wide}(\mathrm{Sal})$ & +0.15 & +0.16 & +0.05 & $+0.12\,[-0.29,0.58]$ & 0.6141 & 1.0000 \\
 & $I_{\rm Peak}(b)$ & +0.16 & -0.15 & +0.21 & $+0.08\,[-0.40,0.56]$ & 0.7295 & 1.0000 \\
 & $I_{\rm Peak}(\mathrm{Sal})$ & +0.18 & +0.15 & +0.22 & $+0.18\,[-0.02,0.43]$ & 0.0808 & 1.0000 \\
}

\textbf{Interpretation.} For SigLIP the query helps on a fixed SF list even against the saliency control. But SF starts below Wide in recall and finishes 3.07 points behind it. Fix also leads SF by 1.50. For DINOv2 neither within-SF gain passes correction. No interaction survives correction. The data support a conditional benefit from query guidance, without evidence of consistent positive synergy or a universal advantage over simpler window choices.

\clearpage
\section{Removing Weakly Assigned Patches Without Changing Ownership}
\label{app:cut}
\subsection{A Direct Intervention on the Voronoi Centroid}
A hard assignment gives every patch to an anchor even when no anchor resembles it. A large number of weakly affiliated patches can then pull the centroid away from its anchor. A comparison against static local weights alone also changes exclusivity and relative weights. We introduce just one intermediate readout to isolate the effect of removing the weak assignments.

\paragraph{What stays fixed.}
Return to the original 4,715 Core images. Select four anchors once per image by Eq.~\eqref{eq:fl} and retain the full frame and all four proposed anchors. Use the same weights, feature map, grid, side fraction 0.35, clipping and uncompressed first-pass MaxSim for all three rules. No reranking or PQ is involved. Given patch $i$, let $o_i$ be the first selected anchor maximizing $A_{ij}$ over the four, and let $a_i^*=A_{i,o_i}$. For each anchor $j$, the three centroids use the following weights:
\begin{align*}
 V_{ij}&=w_i\,\mathbf{1}\{o_i=j\},\\
 T_{ij}&=V_{ij}\,\mathbf{1}\{a_i^*\geq 0.01\},\\
 L_{ij}&=w_i A_{ij}.
\end{align*}
Each center is the weighted mean of patch coordinates for its column. An empty column falls back to its anchor. This fallback never occurs here. T does not reassign any patch. L is the static local readout and differs from the marginal-responsibility centroid in \SubFovea{}. The threshold came from the original low-affinity diagnostic. We fixed it before measuring T on this previously inspected gallery.

\DFtable{tab:cut}{Uncompressed first-pass mAP. The two contrasts form a single ten-test Holm family. Intervals are pointwise 95\% from 10,000 paired resamples of the 1,000 target instances. Stars indicate adjusted $p<0.05$.}{lrrrcrcr}{Task&V&T&L&$T-V$ [95\% interval]&Holm $p$&$L-T$ [95\% interval]&Holm $p$}{%
SigLIP I & 66.35 & 70.85 & 71.39 & $+4.50^{*}\,[3.61,5.37]$ & 0.0020 & $+0.54\,[-0.10,1.18]$ & 0.3472 \\
SigLIP T & 59.78 & 64.23 & 64.72 & $+4.45^{*}\,[3.53,5.40]$ & 0.0020 & $+0.49\,[-0.27,1.22]$ & 0.4076 \\
OpenCLIP I & 73.68 & 76.21 & 76.93 & $+2.54^{*}\,[1.93,3.17]$ & 0.0020 & $+0.71\,[0.04,1.39]$ & 0.1800 \\
OpenCLIP T & 68.87 & 71.34 & 71.97 & $+2.47^{*}\,[1.67,3.28]$ & 0.0020 & $+0.63\,[-0.09,1.34]$ & 0.3472 \\
DINOv2 I & 52.65 & 52.96 & 51.94 & $+0.31\,[-0.25,0.88]$ & 0.4076 & $-1.02^{*}\,[-1.65,-0.40]$ & 0.0036 \\
}

\DFtable{tab:cut_geo}{Recorded weak assignments and center movement. Weak counts patches below 0.01. Mass is their mean within-image share of weight. The last columns report mean Euclidean shifts in normalized image coordinates over 18,860 centers per encoder.}{lrrrrrr}{Model&Weak&All patches&Mass (\%)&V to T&T to L&V to L}{%
SigLIP-B & 352573 & 924140 & 32.98 & 0.0899 & 0.0315 & 0.1079 \\
OpenCLIP-L & 239888 & 1207040 & 15.80 & 0.0404 & 0.0477 & 0.0774 \\
DINOv2-L & 211847 & 1207040 & 11.51 & 0.0323 & 0.0563 & 0.0828 \\
}
\paragraph{What changes.}
Removing those assignments improves all four vision--language results by 2.47--4.50 points. For each of these tasks the remaining difference between L and T is positive but does not pass correction. DINOv2 behaves differently. The estimated gain from truncation is 0.31 points, with an interval spanning zero. L falls 1.02 points below T. These outcomes support the role of weak assignments for these vision--language models. They do not establish equivalence to L, a background interpretation of all removed patches, or a preferred threshold for new data.

\paragraph{Reuse and checks.}
We reused the archived queries and model weights. The original records did not retain all intermediate patch tensors for this intervention, so we computed the three readouts on the same newly accessed features. The ten control mAPs for V and L reproduce the earlier records. Independently counting tied positive ranks reproduces every query AP to within $10^{-10}$ points.

\clearpage
\section{Sensitivity to the Sampling Unit on ILIAS}
\label{app:cluster}
\subsection{What Can Be Recovered from the Archived Comparisons?}
Of the 163 original ILIAS image tests, 54 used individual queries as the resampling unit. These rows involve 1,232 queries for 1,000 instances. The numbers of instances with one, two, three and four queries are 795, 181, 21 and 3, respectively. A query-level bootstrap can understate variability when the errors on the same target are correlated.

\paragraph{Which records are available?}
The original summary files contain test statistics but do not certify a complete pair of original AP vectors for any of the 54 comparisons. Later archived exports retain paired APs and instance labels. We use these data for a sensitivity check. For each comparison we first check both arm means, the difference, both query-bootstrap interval limits and the raw probability at the original precision. All six fields agree for 33 rows. For 18 of the other 21, at least one mean or difference changes. The remaining three disagree on interval limits only. Agreement of rounded summaries does not prove identity of the individual APs.

\paragraph{Isolating the change of sampling unit.}
Let $d_q$ be paired AP difference for query $q$, $G_i$ the queries of object $i$ and $n_i=|G_i|$. For every re-exported pair we repeat the original query bootstrap and perform a grouped bootstrap on \emph{the same vectors}. For each grouped draw sample 1,000 object IDs $i_j$ with replacement and compute
\[
 \widehat \Delta^*=
 \frac{\sum_{j=1}^{1000}\sum_{q\in G_{i_j}} d_q}{\sum_{j=1}^{1000}n_{i_j}} .
\]
This preserves the original query weighting. Use 10,000 paired draws with seed 1729, percentile limits and inclusive two-sided tails with add-one correction. Replace the three affected image probabilities together in each of the 18 original families. Retain the 36 text and 36 landmark inputs in those families. Apply Holm to each complete family, including the retained entries. The original precision convention and a full-precision check agree on the decisions.

\DFtable{tab:resample54}{Results for the affected image comparisons. Match counts rows passing all six summary checks. Width is the median ratio of the grouped to query interval width on the re-export. Columns report wins, losses and unresolved comparisons in that order. Original uses the archived tests. The last two columns use the same later export.}{lrrrccc}{Comparison&Tests&Match&Width&Original&Query&Grouped}{%
Equal storage with revisits & 6 & 4 & 1.099 & 6/0/0 & 6/0/0 & 6/0/0 \\
Matched readout & 12 & 7 & 1.064 & 8/0/4 & 8/0/4 & 8/0/4 \\
Marginal vs. static medoid & 6 & 4 & 1.063 & 4/0/2 & 4/0/2 & 4/0/2 \\
Marginal vs. Voronoi & 6 & 6 & 1.073 & 4/0/2 & 4/0/2 & 4/0/2 \\
Fixed size, FP16 & 3 & 2 & 1.110 & 3/0/0 & 3/0/0 & 3/0/0 \\
PQ128 & 12 & 3 & 1.102 & 6/1/5 & 6/1/5 & 6/1/5 \\
INT8 & 3 & 2 & 1.154 & 3/0/0 & 3/0/0 & 3/0/0 \\
SuperGlobal controls & 6 & 5 & 1.110 & 6/0/0 & 6/0/0 & 6/0/0 \\
\midrule
All & 54 & 33 & 1.082 & 40/1/13 & 40/1/13 & 40/1/13 \\
}

\paragraph{Result and limitation.}
All 54 intervals widen with grouped resampling. The width ratio ranges from 1.027 to 1.207. The median is 1.082. None of the 126 Holm decisions changes, including the retained entries. The largest difference in the point estimate across exports is 0.109 points for SigLIP image in the PQ comparison to offline L2. This change precedes resampling. We keep the historical numbers in the original tables and do not present the grouped check as a reconstruction of missing observations.

The grouped results strengthen confidence in the stability of the recorded decisions under this re-export. They do not control error across all 51 families, address selection of tests, or show that a new set of encoders, codebooks or objects would reproduce the same effects.

\clearpage
\section{Additional Comparisons under the Original Protocol}
\label{app:legacy}
\subsection{Storage, Resolution and Center Readout}
\par\noindent\begin{minipage}{\linewidth}
\makeatletter\def\@captype{figure}\makeatother
\centering
\includegraphics[width=\linewidth]{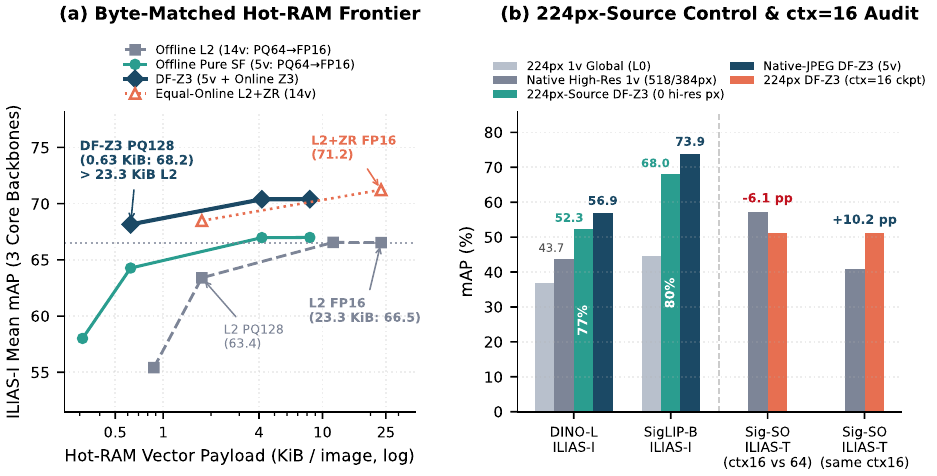}
\caption{\textbf{(a)~Equal bytes per view, different total payloads (KiB/image, three-encoder ILIAS-I mean).} The label ``Byte-Matched'' refers to each view. Total payloads differ. Offline 14v \texttt{L2} drops from $66.5$ to $63.4$ under \texttt{PQ-128B}, while $0.63$\,KiB \texttt{DF-Z3/PQ128} reaches $68.2$ (above $23.3$\,KiB \texttt{L2-FP16} at $1/37$ the vector payload). With equal online work, 14v \texttt{L2+ZR} leads at $2.8\times$ higher payload.
\textbf{(b)~224px-source control and \texttt{ctx=16} audit.} Crops from 224px-downsampled bitmaps retain $77$--$80\%$ of the gain on two ILIAS-I tracks and beat \texttt{DINOv2-L@518px} 1v ($43.7$) by $+8.6$\,pp; right bars show the sole negative track (\texttt{SigLIP-SO ILIAS-T}, $-6.1$\,pp) and its $+10.2$\,pp reversal under OOD \texttt{ctx=16} truncation.}
\label{fig:overview}
\end{minipage}\par

\paragraph{Frozen checkpoints at 224 pixels.}
We use the following model identifiers. The suffixes B, SO, L and G denote the base, SO400M, large and giant models. The two DINOv2 checkpoints use four registers. The 384-pixel tests involve separate checkpoints (Table~\ref{tab:app_native_highres}).

{\small\begin{tabular}{ll}
\toprule
Model & Identifier\\\midrule
SigLIP-B & \texttt{timm/ViT-B-16-SigLIP}\\
SigLIP-SO & \texttt{timm/ViT-SO400M-14-SigLIP}\\
SigLIP2-SO & \texttt{timm/ViT-SO400M-14-SigLIP2}\\
OpenCLIP-L & \texttt{laion/CLIP-ViT-L-14-DataComp.XL-s13B-b90K}\\
DINOv2-L & \texttt{timm/vit\_large\_patch14\_reg4\_dinov2.lvd142m}\\
DINOv2-G & \texttt{timm/vit\_giant\_patch14\_reg4\_dinov2.lvd142m}\\
\bottomrule
\end{tabular}\par}
\paragraph{Fixed layouts and scoring.}
All layouts retain the full frame. L1 uses the four cells of a $2\times2$ partition. L2 adds all nine cells of a $3\times3$ partition to L1. Wide takes side 0.60 at centers $\{0.30,0.70\}^2$. Slide takes side 0.50 at $\{0.25,0.50,0.75\}^2$. ILIAS uses full-ranking AP with precision at the end of a tie group. We use the Revisited benchmark's trapezoidal AP with the corresponding ignore sets for Medium and Hard.
\clearpage
\subsection{Separating the Solver from the Center Rule}
\medskip
\par\noindent\begin{minipage}{\linewidth}
\makeatletter\def\@captype{figure}\makeatother
\centering
\includegraphics[width=\linewidth]{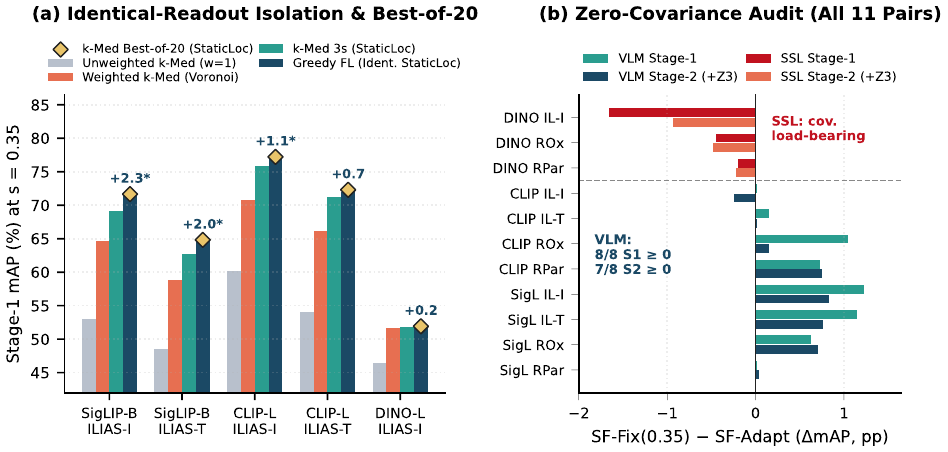}
\caption{\textbf{(a)~Identical-readout factor isolation ($s{=}0.35$, same min-max $w_i, A_{ij}$).} Under identical static local centering (\texttt{StaticLoc}), using local instead of Voronoi centering adds $+3.9$--$5.0$\,pp on VLMs, and 4-step greedy FL beats 15-step 3-seed $D^2$ $k$-medoids by $+0.7$--$2.3$\,pp ($*$: 3/4 Holm; $+1.3$--$2.2$\,pp, 4/4 Holm under identical medoid centering). With 20 restarts ($\diamond$), medoids reach or exceed all four VLM means at this readout.
\textbf{(b)~Zero-covariance audit (11 pairs).} \texttt{SF-Fix(0.35)} is non-negative on 8/8 VLM Stage-1 and 7/8 Stage-2 pairs, whereas \texttt{DINOv2-L} loses $1.66$\,pp on ILIAS-I. The SSL label refers only to that backbone.}
\label{fig:offline}
\end{minipage}\par
\medskip

\par\noindent\begin{minipage}{\linewidth}
\makeatletter\def\@captype{table}\makeatother
\centering
\caption{\textbf{Matched offline 5v decomposition at $s{=}0.35$ (8 core pairs, 100\% Mean(M,H) on \texttt{ROx5k}).}
Holding min-max $w_i$ and $A_{ij}$ ($\sigma_s{=}0.15$) identical so weighted $k$-medoids optimizes $\mathrm{const}-F(S)$, 15-step $D^2$ $k$-medoids converges early ($100\%$ of images, $3.2$--$3.5$ iters) to lower $F(S)$ on $89$--$98\%$ of images ($F_{\text{KM}}/F_{\text{G}}{=}0.950$--$0.966$). Under \emph{identical} direct medoid centering (\texttt{SF/KM-Med}), 4-step greedy FL wins \textbf{4/4 VLM ILIAS} ($+1.27$--$2.23$\,pp, Holm $^\dagger$, $p\le 0.0030$; also 4/4 at $0.45$); under \emph{identical} static local affinity (\texttt{SF/KM-StL}), greedy wins 3/4 VLM ILIAS Holm ($+0.74$--$2.26$\,pp), while \texttt{Best20} reaches the four VLM point estimates. $\Delta_{\text{Vor}}^{\text{SF}}{=}\texttt{SF-Loc}-\texttt{SF-Vor}$ ($+3.29$--$5.15$\,pp VLMs vs.\ $-0.58$ to $+0.74$\,pp SSL). Further controls in Tables~\ref{tab:app_holm}--\ref{tab:app_spatial_km} and Appendix~\ref{app:sources}.}
\label{tab:offline_disentangle}
\scriptsize

\setlength{\tabcolsep}{1.8pt}
\begin{tabular}{llrrcccccrccc}
\toprule
& & & & \multicolumn{7}{c}{Identical-Objective ($w_i, A_{ij}$) \& Identical-Readout Isolation ($s{=}0.35$)} & \multicolumn{2}{c}{Scale} \\
\cmidrule(lr){5-11}\cmidrule(lr){12-13}
Backbone & Bench & TokKM & $F_{\text{KM}}/F_{\text{G}}$ (G$>$) & KM-Unw & KM-Vor & KM-StL & SF-StL & Best20 & SF/KM-Med & $\Delta_{\text{Vor}}^{\text{SF}}$ & SF-Adp & Perm-X \\
\midrule
DINOv2-L & ILIAS-I & 44.05 & 0.962 (91\%) & 46.41 & 51.70 & 51.76 & \textbf{51.94} & 51.92 & 51.92/51.89 & -0.58 & 53.73 & 53.11$^\dagger$ \\
DINOv2-L & ROx5k & 68.62 & 0.966 (89\%) & 71.38 & 73.36 & 73.88 & \textbf{74.36} & 74.40 & 74.63/73.84 & +0.74 & 75.51 & 75.18 \\
OpenCLIP-L & ILIAS-I & 54.52 & 0.960 (94\%) & 60.21 & 70.79 & 75.80 & \textbf{76.93}$^\dagger$ & 77.22 & 76.35/74.92$^\dagger$ & +3.31$^\dagger$ & 76.98 & 76.54 \\
OpenCLIP-L & ILIAS-T & 52.75 & 0.960 (94\%) & 54.03 & 66.20 & 71.22 & \textbf{71.97} & 72.30 & 71.33/70.06$^\dagger$ & +3.29$^\dagger$ & 72.00 & 71.49 \\
OpenCLIP-L & ROx5k & 31.78 & 0.959 (94\%) & 37.17 & 38.56 & 41.60 & \textbf{41.73} & 42.18 & 41.95/41.11 & +1.78 & 40.97 & 40.47 \\
SigLIP-B & ILIAS-I & 51.22 & 0.950 (98\%) & 53.02 & 64.62 & 69.13 & \textbf{71.39}$^\dagger$ & 71.66 & 69.50/67.64$^\dagger$ & +5.15$^\dagger$ & 70.27 & 69.46$^\dagger$ \\
SigLIP-B & ILIAS-T & 48.98 & 0.950 (98\%) & 48.50 & 58.84 & 62.75 & \textbf{64.72}$^\dagger$ & 64.82 & 63.89/61.66$^\dagger$ & +4.99$^\dagger$ & 63.63 & 62.79$^\dagger$ \\
SigLIP-B & ROx5k & 21.56 & 0.958 (96\%) & 30.40 & 30.39 & 33.43 & \textbf{33.78} & 34.85 & 34.02/33.58 & +1.81 & 32.76 & 30.80 \\
\bottomrule
\end{tabular}
\end{minipage}\par

\paragraph{Matching the optimization problem.}
The dissimilarity $1-A_{ij}$ makes the weighted medoid cost equal to $\sum_i w_i-F(S)$, where $F(S)=\sum_i w_i\max_{j\in S}A_{ij}$. We use alternating updates. Swap-based solvers~\citep{schubert2019faster} are outside this comparison. The medoid, static local and hard assignment readouts in Appendix~\ref{app:protocol} can each be applied to either solution. The marginal readout of SF additionally depends on the order of selection.
\clearpage
\subsection{Localization Controls and Compression}
\par\noindent\begin{minipage}{\linewidth}
\makeatletter\def\@captype{figure}\makeatother
\centering
\includegraphics[width=.82\linewidth]{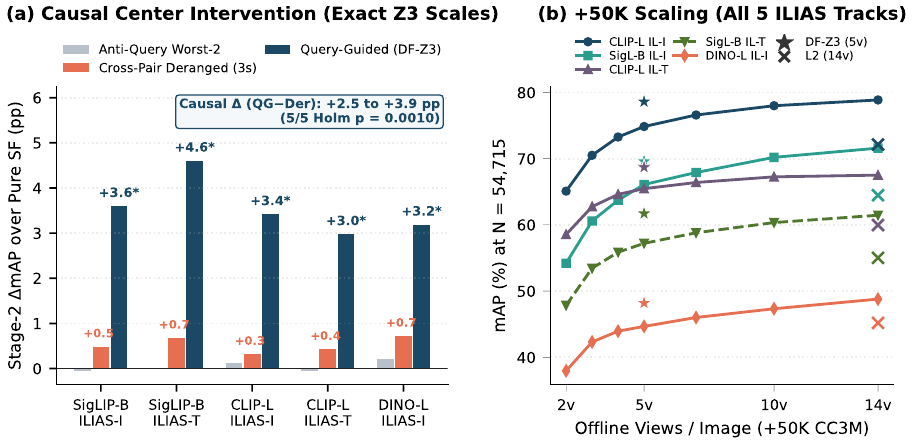}
\caption{\textbf{(a)~Ranking change from replacing crop centers on five ILIAS tasks.} Bar heights and labels show Stage-2 $\Delta$mAP over \texttt{Pure SF}; holding Top-50, Z3 scales, 3 crops, and \texttt{RawMax} fixed, derangement drops gain to $+0.3$--$0.7$\,pp, a $+2.5$--$3.9$\,pp gain over derangement ($*$: 5/5 Holm $p{=}0.0010$).
\textbf{(b)~$+50\text{K}$ CC3M scaling (all 5 ILIAS tracks).} Offline \SubFovea{} rises monotonically ($2\text{v}\to 14\text{v}$); 5v \texttt{DF-Z3} ($\star$) reaches $97.2$--$101.8\%$ of 14v \texttt{SF-K13} absolute mAP and beats 14v \texttt{L2} ($\times$) by $+3.00$--$8.73$\,pp.}
\label{fig:causal_50k}
\end{minipage}\par
\medskip

\par\noindent\begin{minipage}{\linewidth}
\makeatletter\def\@captype{table}\makeatother
\centering
\caption{\textbf{Top: Controlled center intervention on 5/5 ILIAS} holding Top-50, Z3 scales, 3 crops, and \texttt{RawMax} fixed ($^\dagger$: 5/5 Holm $p{=}0.0010$).
\textbf{Bottom: Zero-decode rerankers (incl.\ adapted \texttt{SuperGlobal}~\citep{shao2023superglobal}) and per-view \texttt{PQ-128B} ($0.625$ vs.\ $1.75$\,KiB).} All 5 zero-decode rerankers trail \texttt{DF-Z3} on 5/5 ILIAS ($1.86$--$12.37$\,pp), while \texttt{DBA+QE} leads VLM \texttt{RPar6k-Hard} ($+7.43$/$+8.34$\,pp vs.\ \texttt{SF}, exact $p_{\text{sf}}{=}0.0010$). Focusing narrows four of five FP16--PQ gaps ($1.57$--$2.77$\,pp residual, $68$--$86\%$ from $s_1$ drift in \texttt{RawMax}): $0.625$\,KiB \texttt{DF/PQ128} beats offline $1.75$\,KiB \texttt{L2/PQ128} on 5/5 ILIAS, combined \texttt{Fix35/PQ+ZR} beats uncompressed $21$\,KiB \texttt{L2-FP16} on 4/4 VLM ILIAS (Holm $p{=}0.0010$), while equal-online \texttt{L2/PQ128+ZR} leads 3/5 ILIAS (Table~\ref{tab:app_sota_rerank}).}
\label{tab:online_controls_50k}
\scriptsize

\setlength{\tabcolsep}{2.2pt}
\begin{tabular}{llrrrrrccc}
\toprule
Backbone & Bench & Pure SF & AntiQ & Rand (3s) & Derang (3s) & DF-Z3 & QG$-$Derang [95\% CI] & SelGap (Anti/Der/QG) & Fav\% (Der/QG) \\
\midrule
DINOv2-L & ILIAS-I & 53.73 & 53.94 & 54.50 & 54.44 & \textbf{56.92} & \textbf{+2.47}$^\dagger$ [+1.97,+3.00] & +0.0006 / +0.0046 / \textbf{+0.0196} & 61.4\% / \textbf{73.0\%} \\
OpenCLIP-L & ILIAS-I & 76.98 & 77.10 & 77.70 & 77.29 & \textbf{80.39} & \textbf{+3.10}$^\dagger$ [+2.63,+3.60] & +0.0001 / +0.0030 / \textbf{+0.0181} & 61.5\% / \textbf{77.8\%} \\
OpenCLIP-L & ILIAS-T & 72.00 & 71.95 & 72.29 & 72.43 & \textbf{74.98} & \textbf{+2.55}$^\dagger$ [+1.99,+3.12] & -0.0000 / +0.0017 / \textbf{+0.0083} & 62.2\% / \textbf{74.4\%} \\
SigLIP-B & ILIAS-I & 70.27 & 70.21 & 70.99 & 70.75 & \textbf{73.87} & \textbf{+3.12}$^\dagger$ [+2.58,+3.67] & -0.0001 / +0.0019 / \textbf{+0.0144} & 67.9\% / \textbf{83.8\%} \\
SigLIP-B & ILIAS-T & 63.63 & 63.64 & 64.31 & 64.30 & \textbf{68.23} & \textbf{+3.93}$^\dagger$ [+3.19,+4.69] & +0.0001 / +0.0015 / \textbf{+0.0088} & 63.1\% / \textbf{74.9\%} \\
\bottomrule
\end{tabular}

\vspace{3.5pt}
\setlength{\tabcolsep}{2.0pt}
\begin{tabular}{llccccccccc}
\toprule
Backbone & Bench & SF & +$\alpha$-QE & +DBA+QE & +$k$-Rec. & +SuperGl. & L2 PQ128 & DF PQ128 & Fix35/PQ+ZR & DF FP16 \\
\midrule
DINOv2-L & ILIAS-I & 53.73 & 53.38 & 51.52 & 48.32 & 46.79 & 53.28 & \textbf{54.82} & \textbf{54.10} & \textbf{56.92} \\
DINOv2-L & ROx5k (M/H) & 84.1/66.9 & 85.4/68.1 & 83.7/63.1 & 84.9/69.3 & 78.2/54.3 & 80.4/63.1 & 81.4/63.5 & --- & 84.4/67.0 \\
DINOv2-L & RPar6k (M/H) & 94.7/87.8 & 94.8/88.0 & 94.5/87.7 & 94.6/87.7 & 94.3/86.5 & 95.0/88.5 & 94.7/88.1 & --- & 94.7/87.9 \\
OpenCLIP-L & ILIAS-I & 76.98 & 77.49 & 70.94 & 73.01 & 76.91 & 70.97 & \textbf{78.54} & \textbf{78.36} & \textbf{80.39} \\
OpenCLIP-L & ILIAS-T & 72.00 & 73.12 & 72.89 & 71.45 & 71.38 & 60.12 & \textbf{73.41} & \textbf{73.50} & \textbf{74.98} \\
OpenCLIP-L & ROx5k (M/H) & 55.2/26.8 & 54.8/28.3 & 58.6/31.6 & 55.4/29.7 & 54.8/25.9 & 46.6/25.4 & 51.9/24.0 & --- & 56.7/28.1 \\
OpenCLIP-L & RPar6k (M/H) & 80.9/60.8 & 81.3/61.2 & 84.1/68.3 & 81.0/61.2 & 80.9/60.9 & 81.7/61.0 & 78.9/57.0 & --- & 80.8/60.7 \\
SigLIP-B & ILIAS-I & 70.27 & 69.11 & 61.50 & 67.11 & 69.85 & 65.97 & \textbf{71.10} & \textbf{71.98} & \textbf{73.87} \\
SigLIP-B & ILIAS-T & 63.63 & 63.75 & 62.73 & 62.36 & 63.30 & 57.36 & \textbf{66.08} & \textbf{66.80} & \textbf{68.23} \\
SigLIP-B & ROx5k (M/H) & 47.0/18.5 & 48.0/23.4 & 45.3/15.9 & 49.7/22.5 & 47.4/18.7 & 41.1/19.7 & 42.8/17.9 & --- & 48.8/19.7 \\
SigLIP-B & RPar6k (M/H) & 76.3/53.5 & 77.9/55.9 & 80.0/61.9 & 76.9/54.6 & 76.3/53.6 & 76.5/53.4 & 74.7/50.9 & --- & 76.5/53.6 \\
\bottomrule
\end{tabular}
\end{minipage}\par

\paragraph{What remains after revisiting?}
With 128-byte codes per view and visits on both banks, the larger L2 bank leads on three of five ILIAS tasks. Only one loss for SF passes correction. The residual within SF relative to FP16 is 1.57--2.77 points. Replacing the shortlist and tail first accounts for 14--32\% of this gap. Replacing $s_1$ in RawMax then accounts for 68--86\% (Table~\ref{tab:pqpath}). These shares depend on the order of replacement.
\clearpage
\subsection{Feedback and Routing Across Galleries}
\label{sec:res_gpr}
\par\noindent\begin{minipage}{\linewidth}
\makeatletter\def\@captype{figure}\makeatother
\centering
\includegraphics[width=\linewidth]{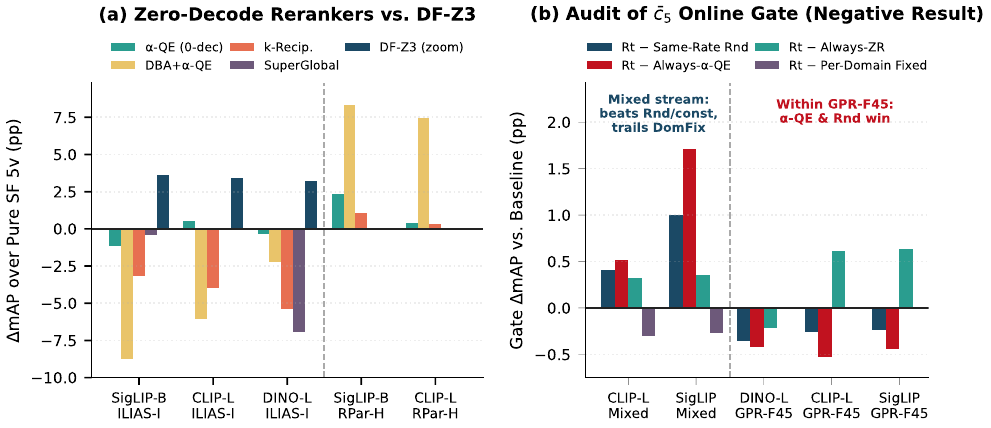}
\caption{\textbf{(a)~Zero-decode rerankers vs.\ \texttt{DF-Z3}} (4 of 5 plotted; full 5 incl.\ \texttt{DBA} in Table~\ref{tab:app_sota_rerank}). All 5 trail \texttt{DF-Z3} on ILIAS-I ($2.9$--$12.4$\,pp); on VLM \texttt{RPar6k-Hard}, \texttt{DBA+$\alpha$-QE} leads ($+7.4$--$8.3$\,pp).
\textbf{(b)~Negative audit of $\bar{c}_5$ gate.} Trails \texttt{DomFix} ($-0.27$--$0.30$\,pp) on mixed streams and loses to Always-$\alpha$-QE and same-rate random within \texttt{GPR-F45}.}
\label{fig:gpr_rerank}
\end{minipage}\par
\medskip

\par\noindent\begin{minipage}{\linewidth}
\makeatletter\def\@captype{table}\makeatother
\centering
\caption{\textbf{Top: External 6-domain GPR1200 scale audit} (\texttt{Full 12K} vs.\ \texttt{Strat 1.2K}; 3-seed \texttt{KM-F45} shrinks the adaptive gap $79.2$--$100\%$ Full 12K, $67.5\%$/$>100\%$/$96.3\%$ Strat 1.2K, 3/3 Holm n.s.; Table~\ref{tab:app_gpr_full}).
\textbf{Bottom: Negative audit of $\bar{c}_5$ gate} ($\bar{c}_5 \ge \tau_b \to \alpha\text{-QE}$, else \texttt{ZR}; $\tau_b{=}0.633/0.720/0.761$ for DINO/CLIP/SigB). \texttt{DomFix} assigns fixed actions per domain. $\bar{c}_5$ trails \texttt{DomFix} by $0.27$--$0.30$\,pp on mixed streams, and within \texttt{GPR1200} is dominated by Always-$\alpha$-QE ($-0.09$ to $-0.53$\,pp) and trails same-rate random ($-0.12$ to $-0.36$\,pp; 4/6 raw $p\le 0.044$, 1/6 Holm; Table~\ref{tab:app_causal_flips}).}
\label{tab:gpr1200_external}
\scriptsize

\setlength{\tabcolsep}{2.6pt}
\begin{tabular}{lccccccc}
\toprule
Backbone (GPR1200) & \shortstack{Full 12K SF/KM\\(Adp)} & \shortstack{Full 12K SF/KM\\(@.45, 3s)} & Strat 1.2K $\Delta_{.45}$ ($p$) & L2 (1.2K) & DF-Z3 (1.2K) & $\alpha$-QE (1.2K) & INSTRE DF$-$SF (Fav\%) \\
\midrule
DINOv2-L & 61.01 / 61.65 & 61.41 / 61.54 & -0.21 (0.025) & 61.19 & 61.51 & 61.39 & +1.62 (71\%) \\
OpenCLIP-L & 70.00 / 70.76 & 70.45 / 70.45 & +0.06 (0.493) & 69.44 & 70.35 & 70.98 & +1.85 (84\%) \\
SigLIP-B & 66.22 / 67.44 & 66.89 / 67.00 & -0.04 (0.751) & 65.33 & 66.07 & 66.72 & +1.77 (76\%) \\
\bottomrule
\end{tabular}

\vspace{3.5pt}
\setlength{\tabcolsep}{2.3pt}
\begin{tabular}{llrrrrrrrrr}
\toprule
Backbone & Split & \%$\to$QE & ZR & $\alpha$-QE & Rnd & DomFix & Gate $\bar{c}_5$ & Rt$-$Rnd (raw $p$) & Oracle & ActAUROC \\
\midrule
OpenCLIP-L & ILIAS-T (Near-Dom) & 3.5\% & 74.98 & 73.12 & 74.91 & --- & \textbf{74.96} & +0.05 (0.327) & 76.80 & 0.53 \\
SigLIP-B & ILIAS-T (Near-Dom) & 5.1\% & 68.23 & 63.75 & 68.00 & --- & \textbf{68.16} & +0.15 (0.0092) & 69.64 & 0.49 \\
SigLIP-B & RPar6k (Near-Dom) & 100.0\% & 65.04 & 66.88 & 66.88 & --- & \textbf{66.88} & +0.00 (1.000) & 67.44 & 0.45 \\
\midrule
DINOv2-L & GPR-F45 (External) & 71.1\% & 61.69 & 61.89 & 61.83 & --- & \textbf{61.47} & -0.36 (0.0004) & 63.41 & 0.43 \\
OpenCLIP-L & GPR-F45 (External) & 76.0\% & 70.40 & 71.54 & 71.27 & --- & \textbf{71.01} & -0.26 (0.011) & 73.01 & 0.54 \\
SigLIP-B & GPR-F45 (External) & 81.1\% & 66.46 & 67.53 & 67.33 & --- & \textbf{67.09} & -0.24 (0.018) & 69.24 & 0.53 \\
\midrule
OpenCLIP-L & Mixed Stream (2.27K) & 44.8\% & 72.43 & 72.23 & 72.34 & 73.05 & \textbf{72.75} & +0.42 (0.0002) & 74.65 & 0.55 \\
SigLIP-B & Mixed Stream (2.27K) & 48.2\% & 67.20 & 65.84 & 66.55 & 67.82 & \textbf{67.55} & +1.01 (0.0002) & 69.36 & 0.58 \\
\bottomrule
\end{tabular}
\end{minipage}\par

\paragraph{GPR1200 equal-scale audit and negative $\bar{c}_5$ gate result.}
On external \texttt{GPR1200}~\citep{schall2022gpr1200} (Table~\ref{tab:gpr1200_external} top, Table~\ref{tab:app_gpr_full}), \texttt{KM++(Adapt)} leads \texttt{SF-Adapt} by $0.64$/$0.76$/$1.22$\,pp Full 12K ($0.64$/$0.68$/$1.06$\,pp Strat 1.2K) with larger crops; matching $s{=}0.45$ (3s) shrinks the gap $79.2$--$100\%$ Full 12K and $67.5\%$/$>100\%$/$96.3\%$ Strat 1.2K (3/3 Holm n.s.). \texttt{DF-Z3} beats \texttt{L2} ($+0.32$--$0.91$\,pp) and \texttt{Extra3} ($+0.32$--$0.66$\,pp, Holm $p \le 0.019$; \texttt{INSTRE} \texttt{DF$-$SF} $+1.62$--$1.85$\,pp, \texttt{DF$-$L2} $+0.7$--$2.6$\,pp), though zero-decode \texttt{SF+$\alpha$-QE} beats \texttt{DF-Z3} on both VLMs. Auditing $\bar{c}_5$ ($\bar{c}_5 \ge \tau_b \to \alpha$-QE; Table~\ref{tab:gpr1200_external} bottom, Fig.~\ref{fig:gpr_rerank}(b), Table~\ref{tab:app_causal_flips}): $\bar{c}_5$ separates coarse benchmarks (domain AUROC $0.991$--$0.999$ \texttt{RPar6k} vs.\ \texttt{ILIAS-I}; $0.890$--$0.925$ \texttt{GPR1200} vs.\ \texttt{ILIAS-I}) and beats same-rate random on the mixed stream ($+0.42$/$+1.01$\,pp, $p{=}0.0002$), yet \textbf{trails \texttt{DomFix} by $0.27$--$0.30$\,pp} (ActAUROC $0.55$--$0.58$). \emph{Within GPR1200}, $\bar{c}_5$ is Pareto-dominated on 6/6 configs by \texttt{Always-$\alpha$-QE} ($-0.09$ to $-0.53$\,pp) and trails same-rate random ($-0.12$ to $-0.36$\,pp; 4/6 raw $p \le 0.044$, 1/6 Holm; ActAUROC $0.43$--$0.54$), routing $175$/$190$/$191$ of $200$ \texttt{iNaturalist} queries ($87.5$--$95.5\%$) to $\alpha$-QE where \ZoomRank{} leads domain-mean mAP by $+1.35$/$+1.99$/$+2.36$\,pp on \texttt{Adp}—a negative result for within-gallery routing.

\clearpage
\section{When the Target Occupies a Small Part of the Gallery Image}
\label{app:objectscale}
\begingroup\setlength{\parskip}{1.5pt}
\paragraph{What the groups mean.}
We use the relative area supplied for each ILIAS gallery positive from the annotated object boxes~\citep{kordopatis2025ilias}. The cut points between Tiny, Small, Medium and Large are 6.88\%, 13.53\% and 27.30\% (rounded, see Appendix~\ref{app:brands}). A value on a boundary enters the larger group. For each query, keep all negatives, ignore positives outside the group, and compute AP on the resulting full ranking. Omit a query if it has no positive in that group. The four groups contain 630, 805, 794 and 675 image queries and 500, 628, 619 and 513 text queries. One query can enter several groups. Averaging their mAP values does not recover overall mAP.

\DFtable{tab:sizefp}{Core, FP16. SF minus Wide in mAP points within the run underlying the paired comparison in Table~\ref{tab:app_recall_oracle}. Every layout stores one global view and four crops. Each uses its own top 50 for ZR. Differences use unrounded scores. Means weight the five tasks equally.}{lrrrrrrrr}{&\multicolumn{4}{c}{First pass}&\multicolumn{4}{c}{After the same visit rule}\\\cmidrule(lr){2-5}\cmidrule(lr){6-9}Task&Tiny&Small&Medium&Large&Tiny&Small&Medium&Large}{%
SigLIP I & +16.76 & +12.81 & +5.16 & -3.15 & +6.97 & +4.83 & +0.29 & -2.33 \\
SigLIP T & +13.68 & +9.75 & +4.10 & -3.26 & +5.29 & +2.59 & +1.32 & -2.54 \\
OpenCLIP I & +22.45 & +14.91 & +8.11 & -1.08 & +10.32 & +4.02 & +1.29 & -1.45 \\
OpenCLIP T & +17.17 & +14.71 & +7.63 & -2.21 & +5.11 & +3.23 & +1.89 & -0.76 \\
DINOv2 I & +8.81 & +9.31 & +8.41 & -0.33 & +4.65 & +4.43 & +5.04 & -0.38 \\
\midrule Mean & +15.77 & +12.30 & +6.68 & -2.01 & +6.47 & +3.82 & +1.96 & -1.49 \\
}

\DFtable{tab:sizepq}{SF minus Wide after ZR with 640 code bytes per image and maximum inner-product search. Both banks use five 128-byte codes. The second panel adds distractors to the same positives and queries. Each bank has a separate fit per gallery. The cosine comparison in Table~\ref{tab:follow_expanded} uses a different score.}{lrrrrrrrr}{&\multicolumn{4}{c}{Core, 4,715 images}&\multicolumn{4}{c}{Expanded, 54,715 images}\\\cmidrule(lr){2-5}\cmidrule(lr){6-9}Task&Tiny&Small&Medium&Large&Tiny&Small&Medium&Large}{%
SigLIP I & +6.64 & +4.63 & +0.52 & -2.06 & +9.09 & +6.82 & +1.55 & -2.80 \\
SigLIP T & +4.94 & +2.27 & +0.64 & -1.04 & +5.47 & +1.99 & +0.76 & -1.49 \\
OpenCLIP I & +8.21 & +3.79 & +2.34 & -0.34 & +9.19 & +4.18 & +2.40 & -0.09 \\
OpenCLIP T & +4.74 & +2.58 & +1.03 & -1.30 & +5.86 & +3.32 & +1.00 & -2.34 \\
DINOv2 I & +3.14 & +3.39 & +3.69 & +0.65 & +2.23 & +2.86 & +3.84 & +0.88 \\
\midrule Mean & +5.54 & +3.33 & +1.65 & -0.82 & +6.37 & +3.83 & +1.91 & -1.17 \\
}

\DFtable{tab:sizeother}{Which comparison changes the interpretation? Mean difference in final mAP points across five tasks, with the number of positive differences in parentheses. All rows use Core. Each difference uses only its own experiment. The first three rows use FP16 and ZR on both banks. L2 stores fourteen views. Fix uses side 0.35. The fourth row uses the fixed-side PQ comparison of Table~\ref{tab:follow_positions}. The last row holds the SF list fixed as in Table~\ref{tab:guidance}.}{lrrrr}{First minus second&Tiny&Small&Medium&Large}{%
SF vs. L1 & +9.45 \,(5/5) & +6.10 \,(5/5) & +3.43 \,(5/5) & -0.61 \,(1/5) \\
SF vs. L2 & -0.79 \,(2/5) & -0.39 \,(2/5) & +0.07 \,(2/5) & -0.81 \,(1/5) \\
SF vs. Fix & +0.74 \,(3/5) & +0.23 \,(2/5) & -0.39 \,(1/5) & -0.63 \,(0/5) \\
Fix vs. Peak & +0.03 \,(3/5) & +1.54 \,(5/5) & +1.87 \,(5/5) & +1.23 \,(5/5) \\
Q vs. Sal & +1.83 \,(5/5) & +1.67 \,(5/5) & +1.67 \,(5/5) & +0.86 \,(5/5) \\
}

\paragraph{Interpretation.}
The wide-grid reversal is visible before reranking. Smaller windows can magnify a small target and lose context around a large one. This is a plausible explanation. The stored windows also differ in location, and the size groups differ in object composition. With both banks allowed narrow windows, Fix and Peak have almost identical mean scores on Tiny. With fourteen views, L2 leads SF on average in that group. These checks limit the finding to the named comparisons.

\paragraph{Inference.}
These are exploratory summaries of existing per-group scores. We have no paired test of a size-by-layout interaction. Neither the full-gallery significance tests nor the number of positive differences supplies one. The expanded gallery tests sensitivity to distractors. Appendix~\ref{app:litw} tests the directional prediction on a separate source with the same queries in both endpoint groups.
\par\endgroup

\clearpage
\section{A Separate Test of Scale in Web Photographs}
\label{app:litw}
\paragraph{Source and protocol.}
We used the 8,389-image public Parquet mirror of Logos in the Wild~\citep{tuzko2018} (Hugging Face, dataset \texttt{LogosInTheWild}, revision \texttt{ddd49dac8a12abd7acc75cd9a3eec071824480a1}). No earlier use appeared in our project records. No retained file or decoded RGB image exactly matched 58,137 prior entries. Near copies, missed annotations and pretraining exposure remain possible.

\paragraph{Selection without retrieval scores.}
Exclude 113 images with inconsistent dimensions, then skip eight exact duplicates and 26 near copies in ascending ID order. The latter use Hamming distance at most four on a 63-bit hash of grayscale DCT coefficients. For each exact label, including variant suffixes, take its largest annotated box per image. Consider labels in ID order. Select one unused source whose box has short side at least 32 pixels and leaves both extremes represented. Minimize absolute log distance of the box area fraction to 0.1352657, breaking ties by image ID. Use the tight RGB crop. Remove all 65 reserved source images. One label then lacks an extreme and is dropped. The remaining 64 queries search all 8,177 gallery images.

\paragraph{Analysis fixed locally before encoding.}
The SF, Fix and Wide plan followed annotation counts and preceded scoring. Peak came later (Appendix~\ref{app:peaklogos}). Both encoders ran on an RTX 5090. Use the same Tiny and Large cutoffs as Appendix~\ref{app:objectscale}. For each group retain all negatives and ignore other positives only for evaluation. Weight queries equally and evaluate ties at the last rank. No first-pass tie crossed the cutoff. Resample the 53 brand groups 20,000 times with replacement, keeping all label variants together. For clustering only, remove text and symbol suffixes and merge Mercedes-Benz variants. Use PCG64 seed 1729, percentile intervals and twice the smaller inclusive tail with an add-one correction, capped at one.

\DFtable{tab:litwtests}{Paired final differences in points. Contrast is the Tiny difference minus the Large difference on the same queries. W/T/L counts positive, zero and negative query differences. Holm correction is over six comparisons per comparator, across both encoders. Stars mark adjusted $p<0.05$. Intervals are pointwise and conditional on this gallery.}{lllc rr r}{Encoder&Comparison&Group&Mean [95\% interval]&Raw $p$&Holm $p$&W/T/L}{%
SigLIP-B & SF $-$ Wide & Tiny & $+6.52^{*}\,[4.73, 8.46]$ & 0.0001 & 0.0006 & 49/0/15 \\
 &  & Large & $-7.21^{*}\,[-12.29, -2.86]$ & 0.0002 & 0.0008 & 3/38/23 \\
 &  & Contrast & $+13.73^{*}\,[8.94, 19.15]$ & 0.0001 & 0.0006 & 52/0/12 \\
\midrule DINOv2-L & SF $-$ Wide & Tiny & $+0.74\,[-0.01, 1.47]$ & 0.0524 & 0.0524 & 42/0/22 \\
 &  & Large & $-3.06^{*}\,[-5.99, -0.68]$ & 0.0076 & 0.0152 & 14/7/43 \\
 &  & Contrast & $+3.80^{*}\,[1.13, 6.89]$ & 0.0033 & 0.0099 & 44/0/20 \\
\midrule SigLIP-B & SF $-$ Fix & Tiny & $+1.65^{*}\,[0.70, 2.78]$ & 0.0004 & 0.0024 & 46/0/18 \\
 &  & Large & $-2.64\,[-5.70, 0.24]$ & 0.0729 & 0.2187 & 5/36/23 \\
 &  & Contrast & $+4.29^{*}\,[1.20, 7.53]$ & 0.0052 & 0.0260 & 44/0/20 \\
\midrule DINOv2-L & SF $-$ Fix & Tiny & $+0.53\,[0.08, 1.05]$ & 0.0191 & 0.0764 & 36/0/28 \\
 &  & Large & $-0.41\,[-1.25, 0.44]$ & 0.3324 & 0.3324 & 18/13/33 \\
 &  & Contrast & $+0.94\,[-0.14, 1.96]$ & 0.0845 & 0.2187 & 42/0/22 \\
}

\paragraph{Unequal numbers of positives.}
For the 4,790 Tiny and 217 Large positives take $1/(1+n)$ for $n$ negatives scoring at least as high. Average within query, then across queries. The SF minus Wide contrast is 14.25 and 3.27 points respectively on SigLIP-B and DINOv2-L. This is a descriptive check.

\DFtable{tab:litwrobust}{Recall at 50 and single-positive reciprocal rank after ZR, in percent. All banks use five FP16 descriptors.}{llrrrr}{Encoder&Bank&Tiny recall&Large recall&Tiny reciprocal rank&Large reciprocal rank}{%
SigLIP-B & SF & 46.68 & 74.36 & 47.77 & 74.41 \\
 & Fix & 44.24 & 76.70 & 45.75 & 77.00 \\
 & Wide & 39.94 & 88.64 & 40.89 & 81.78 \\
\midrule DINOv2-L & SF & 14.07 & 41.74 & 6.33 & 21.47 \\
 & Fix & 13.32 & 43.58 & 5.91 & 21.73 \\
 & Wide & 13.05 & 47.62 & 5.88 & 24.29 \\
}

\clearpage
\section{A Matched Narrow-Window Control on the Logo Panel}
\label{app:peaklogos}
\paragraph{Timing of the comparison.}
We specified this exploratory control after seeing Appendix~\ref{app:litw} but before scoring Peak. The SF, Fix and Wide results are unchanged. Both encoders use the same precision, 64 queries, 53 brand groups, 8,177 images and annotation rules. Each bank has its own top 50. We reused 5,267 of 6,400 query--candidate pairs, computed 1,133 new pairs and report no timing for shared computation.

\paragraph{What is held fixed.}
Each index stores the full image and four crops of side 0.35. Peak smooths the common attention and rarity map and suppresses nearby maxima (Appendix~\ref{app:peakdetails}). Fix discounts previously covered patches and centers on new mass. Both anchor selection and centering change.

\DFtable{tab:peakfinal}{Final mAP differences after ZR in points. The first comparison is Fix minus Peak. Contrast is the within-query difference between Tiny and Large effects. Counts are positive, zero and negative query differences. The last column is a descriptive check on how much of the size pattern appears with Peak alone relative to Wide.}{llcrrcr}{Encoder&Group&Fix $-$ Peak [95\% interval]&Raw $p$&Holm $p$&W/T/L&Peak $-$ Wide}{%
SigLIP-B & All & $+0.612\,[-0.63, 1.85]$ & 0.3355 & 1.0000 & 36/0/28 & +3.27 \\
 & Tiny & $-0.004\,[-1.43, 1.33]$ & 0.9971 & 1.0000 & 36/0/28 & +4.87 \\
 & Large & $+5.438\,[1.02, 10.34]$ & 0.0114 & 0.0832 & 15/36/13 & -10.01 \\
 & Contrast & $-5.442\,[-10.39, -0.93]$ & 0.0139 & 0.0834 & 29/0/35 & +14.88 \\
\midrule DINOv2-L & All & $+0.642\,[0.14, 1.19]$ & 0.0104 & 0.0832 & 42/0/22 & -0.16 \\
 & Tiny & $+0.026\,[-0.41, 0.45]$ & 0.8932 & 1.0000 & 32/0/32 & +0.18 \\
 & Large & $+1.124\,[-1.27, 3.43]$ & 0.3289 & 1.0000 & 30/9/25 & -3.78 \\
 & Contrast & $-1.098\,[-3.42, 1.34]$ & 0.3491 & 1.0000 & 24/0/40 & +3.96 \\
}

\DFtable{tab:peakdiag}{Fix minus Peak before ZR. The two endpoints are first-pass mAP and the fraction of positives admitted to the top 50, in points. Each query receives equal weight.}{llcrcr}{Encoder&Group&First [95\% interval]&Holm $p$&Recall [95\% interval]&Holm $p$}{%
SigLIP-B & All & $+1.082\,[-0.22, 2.39]$ & 0.9324 & $+0.200\,[-1.14, 1.54]$ & 1.0000 \\
 & Tiny & $+0.424\,[-0.96, 1.80]$ & 1.0000 & $-1.190\,[-2.82, 0.37]$ & 1.0000 \\
 & Large & $+4.124\,[-0.56, 9.05]$ & 0.8640 & $+0.405\,[-4.68, 5.35]$ & 1.0000 \\
\midrule DINOv2-L & All & $+0.643\,[0.13, 1.19]$ & 0.1562 & $+0.432\,[-0.28, 1.11]$ & 1.0000 \\
 & Tiny & $-0.055\,[-0.58, 0.44]$ & 1.0000 & $-0.307\,[-1.08, 0.39]$ & 1.0000 \\
 & Large & $+3.653^{*}\,[0.84, 7.49]$ & 0.0420 & $+2.920\,[-3.19, 8.93]$ & 1.0000 \\
}

\paragraph{Uncertainty.}
Use the brand bootstrap of Appendix~\ref{app:litw} for both tables. Intervals are pointwise. Stars denote Holm $p<0.05$ within eight final comparisons or, separately, twelve first-pass and recall comparisons. These adjustments do not account for choosing the follow-up after seeing the original results.

\DFtable{tab:peakgeom}{Geometry of the four stored crops on all positives, including those outside the shortlist. Report the mean best retained fraction and best intersection over union (IoU) in percent. Differences use unrounded values.}{llrrrrrr}{& &\multicolumn{3}{c}{Target retained}&\multicolumn{3}{c}{IoU}\\\cmidrule(lr){3-5}\cmidrule(lr){6-8}Encoder&Group&Fix&Peak&Diff.&Fix&Peak&Diff.}{%
SigLIP-B & All & 73.79 & 70.90 & +2.89 & 17.07 & 14.82 & +2.25 \\
 & Tiny & 77.92 & 76.35 & +1.57 & 11.64 & 10.96 & +0.68 \\
 & Large & 30.61 & 24.64 & +5.97 & 30.31 & 23.53 & +6.78 \\
\midrule DINOv2-L & All & 61.85 & 48.53 & +13.32 & 14.70 & 9.94 & +4.75 \\
 & Tiny & 64.56 & 52.36 & +12.20 & 9.50 & 7.21 & +2.29 \\
 & Large & 30.22 & 20.23 & +9.99 & 29.91 & 19.44 & +10.47 \\
}

For each positive, take its largest matching box $B$ and four stored local rectangles $C_j$. Compute $\max_j |B\cap C_j|/|B|$ and $\max_j |B\cap C_j|/|B\cup C_j|$ separately. Average over positives within each query, then across queries. A window can retain a tiny logo in full and still have low IoU. These descriptive measures exclude the global view and the three online crops.

\clearpage
\section{Crossing Crop Size and Placement on ILIAS}
\label{app:placement}
\paragraph{First-pass comparison.}
We tabulate archived ILIAS Core mAP from Appendix~\ref{app:later}. All four cells use the same 4,715 images, a shared global view, four local slots, inner-product scoring and identical eligible queries within a task and group. PQ uses five 128-byte codes fitted separately per bank. Only 255 image and 176 text queries span both extreme groups (Appendix~\ref{app:objectscale}).

For placement $p$ define $\Delta_p=\mathrm{mAP}_{p,0.35}-\mathrm{mAP}_{p,0.60}$ and $D=\Delta_{\rm Own}-\Delta_{\rm Grid}$. Both methods can lose accuracy while $D$ is positive.
\begingroup

\DFtable{tab:cross}{Five-task means in percent. Differences in points precede rounding. All is evaluated on the full rankings.}{llrrrrrrr}{&&\multicolumn{3}{c}{Own centers}&\multicolumn{3}{c}{Grid centers}&\\\cmidrule(lr){3-5}\cmidrule(lr){6-8}Format&Target&0.60&0.35&$\Delta_{\rm Own}$&0.60&0.35&$\Delta_{\rm Grid}$&$D$}{%
FP16 & Tiny & 32.85 & 44.53 & +11.67 & 30.31 & 22.84 & -7.47 & +19.14 \\
 & Small & 53.52 & 61.49 & +7.97 & 48.89 & 39.83 & -9.07 & +17.04 \\
 & Medium & 67.09 & 70.18 & +3.09 & 62.74 & 55.87 & -6.87 & +9.95 \\
 & Large & 76.26 & 73.92 & -2.34 & 75.08 & 70.88 & -4.20 & +1.86 \\
 & All & 62.28 & 67.51 & +5.23 & 59.35 & 52.06 & -7.29 & +12.52 \\
\midrule PQ & Tiny & 29.80 & 41.68 & +11.88 & 27.04 & 20.40 & -6.64 & +18.52 \\
 & Small & 49.76 & 57.28 & +7.52 & 45.37 & 36.08 & -9.29 & +16.81 \\
 & Medium & 62.85 & 66.45 & +3.59 & 58.62 & 50.21 & -8.41 & +12.00 \\
 & Large & 73.06 & 69.76 & -3.30 & 71.78 & 65.72 & -6.06 & +2.76 \\
 & All & 58.82 & 63.73 & +4.91 & 55.58 & 47.66 & -7.92 & +12.83 \\
}

\par\medskip\noindent\begin{minipage}{\linewidth}
\captionof{table}{Each block gives the two changes on Tiny, then $D$ by target size. Tasks share images. For DINOv2-L, $D$ is greatest on Medium. All values use unrounded scores.}\label{tab:crosstask}
\centering\footnotesize\setlength{\tabcolsep}{1.9pt}
\renewcommand{\arraystretch}{1.08}
\begin{tabular*}{\linewidth}{@{\extracolsep{\fill}}lrrrrrr@{\hspace{9pt}}rrrrrr@{}}
\toprule
&\multicolumn{6}{c}{FP16}&\multicolumn{6}{c}{PQ at 640 bytes per image}\\
\cmidrule(lr){2-7}\cmidrule(lr){8-13}
Task&$\Delta_{\rm Own}$&$\Delta_{\rm Grid}$&$D_{\rm Tiny}$&$D_{\rm Small}$&$D_{\rm Med}$&$D_{\rm Large}$&$\Delta_{\rm Own}$&$\Delta_{\rm Grid}$&$D_{\rm Tiny}$&$D_{\rm Small}$&$D_{\rm Med}$&$D_{\rm Large}$\\
\midrule
SigLIP I & +13.34 & -9.31 & +22.65 & +20.21 & +9.92 & +0.97 & +13.24 & -8.05 & +21.29 & +19.83 & +12.09 & +1.68 \\
SigLIP T & +9.60 & -9.07 & +18.67 & +15.33 & +7.85 & +0.25 & +11.41 & -7.39 & +18.80 & +15.91 & +9.16 & +0.84 \\
OpenCLIP I & +17.44 & -8.56 & +26.00 & +21.33 & +12.07 & +3.20 & +17.98 & -7.77 & +25.75 & +20.91 & +12.65 & +4.16 \\
OpenCLIP T & +12.71 & -10.03 & +22.74 & +20.95 & +11.93 & +4.09 & +11.22 & -9.67 & +20.89 & +19.78 & +18.14 & +5.30 \\
DINOv2 I & +5.27 & -0.36 & +5.63 & +7.35 & +8.00 & +0.79 & +5.54 & -0.32 & +5.86 & +7.60 & +7.96 & +1.81 \\
\bottomrule\end{tabular*}
\end{minipage}\par\smallskip

\DFtable{tab:crosschecks}{Left, mean $D$ relative to each control. Right, mean Own minus control on Tiny. Donor transfers centers between images. Random samples valid centers uniformly. Both use seed 1729.}{llrrrrrrr}{&&\multicolumn{4}{c}{Difference in changes}&\multicolumn{3}{c}{Tiny, gap at each side}\\\cmidrule(lr){3-6}\cmidrule(lr){7-9}Format&Control&Tiny&Small&Medium&Large&0.60&0.45&0.35}{%
FP16 & Grid & +19.14 & +17.04 & +9.95 & +1.86 & +2.54 & +13.63 & +21.68 \\
 & Donor & +13.90 & +12.58 & +6.88 & +1.19 & +4.61 & +10.89 & +18.51 \\
 & Random & +11.14 & +8.85 & +5.61 & +0.43 & +6.61 & +12.47 & +17.75 \\
\midrule PQ & Grid & +18.52 & +16.81 & +12.00 & +2.76 & +2.76 & +13.35 & +21.27 \\
 & Donor & +14.36 & +12.19 & +8.78 & +1.86 & +4.37 & +10.60 & +18.73 \\
 & Random & +11.60 & +8.85 & +7.23 & +0.90 & +5.92 & +11.60 & +17.53 \\
}

\endgroup
\paragraph{Geometry.}
Own keeps the same proposed centers. Grid uses $\{0.25,0.75\}^2$ before clipping. At 0.60 the grid moves to $\{0.30,0.70\}^2$, matching Wide geometrically. The four grid windows cover 49\%, 81\% and 100\% at the three increasing sides before pixel rounding. The global view is always present.

\paragraph{Limits.}
The archive contains means and counts by target size. Per-query AP is available for the overall ranking. The tests in Table~\ref{tab:follow_gap} concern Donor on overall PQ scores. They do not test these strata. This run revisited only PQ layouts at side 0.35. We do not splice in results from Table~\ref{tab:budget} or infer the same contrast after ZR.

\clearpage
\section{Which Fixed-Width Bank Supports Each Comparison?}
\label{app:history}
\paragraph{Three records with the same nominal width.}
The word Fix specifies how to place a window. It does not identify a particular stored index. Table~\ref{tab:guidance}B uses the original storage run. Table~\ref{tab:follow_side} varies side length at proposed coverage centers. Tables~\ref{tab:follow_centers} and~\ref{tab:follow_positions} vary placement at fixed side. We call these records Original, Side and Position. All comparisons below use the paired arms from the indicated record.

\DFtable{tab:bank-pairs}{Fix at 640 bytes with ZR versus static L2 FP16. Left, the original five-task comparison (family 30 in Table~\ref{tab:app_holm}, counted down the left block first). Right, a separate export with paired APs. Both report final mAP, difference in points and their own adjusted $p$. The two text tasks each have one query per instance.}{lrrrrrrrr}{&\multicolumn{4}{c}{Original, paired summaries}&\multicolumn{4}{c}{Side, paired APs by instance}\\\cmidrule(lr){2-5}\cmidrule(lr){6-9}Task&Fix&L2&Diff.&Holm $p$&Fix&L2&Diff.&Holm $p$}{%
SigLIP I & 71.9754 & 70.1867 & +1.7887 & 0.0010 & 71.9754 & 70.1939 & +1.7815 & 0.0096 \\
SigLIP T & 66.8028 & 63.7252 & +3.0776 & 0.0010 & 66.8028 & 63.7507 & +3.0521 & 0.0010 \\
OpenCLIP I & 78.3572 & 74.5119 & +3.8453 & 0.0010 & 78.3572 & 74.5119 & +3.8453 & 0.0010 \\
OpenCLIP T & 73.5020 & 68.3551 & +5.1468 & 0.0010 & 73.5020 & 68.3551 & +5.1468 & 0.0010 \\
DINOv2 I & 54.1013 & 54.9011 & -0.7998 & 0.0722 & 54.1003 & 54.9011 & -0.8007 & 0.1068 \\
}

Original resamples 1,232 image or 1,000 text queries. Side uses 1,000 instances. For PQ, Original scores FP16 reconstructions. Side sums lookup scores in FP32. All four vision--language decisions persist. The DINOv2-L point estimate favors L2 in both records and neither comparison resolves the difference. Because the endpoints also change, the difference between these columns cannot be attributed to grouping alone. Table~\ref{tab:resample54} holds the later export fixed when comparing sampling units. Its grouped sensitivity analysis changes the image entries only.

\DFtable{tab:bank-runs}{Fix mAP by record and stage, with Peak's own final score for reference. The last comparison in Table~\ref{tab:grid}B takes the Position final minus Peak, never Side minus Peak. Scores are displayed to four decimals to reveal differences hidden at two.}{lrrrrrrr}{&\multicolumn{2}{c}{FP16 first pass}&\multicolumn{2}{c}{PQ first pass}&\multicolumn{2}{c}{PQ with ZR}&Peak\\\cmidrule(lr){2-3}\cmidrule(lr){4-5}\cmidrule(lr){6-7}Task&Side&Position&Side&Position&Side&Position&PQ with ZR}{%
SigLIP I & 71.4982 & 71.3336 & 68.2433 & 67.7437 & 71.9754 & 71.5773 & 70.0302 \\
SigLIP T & 64.7688 & 64.6336 & 60.7764 & 60.3118 & 66.8028 & 66.4352 & 65.5823 \\
OpenCLIP I & 76.9884 & 77.1880 & 73.7747 & 73.6241 & 78.3572 & 78.7265 & 77.0579 \\
OpenCLIP T & 72.1579 & 72.2904 & 66.4849 & 66.3533 & 73.5020 & 73.3049 & 72.4874 \\
DINOv2 I & 52.0702 & 52.1172 & 50.6676 & 50.6100 & 54.1003 & 54.3009 & 52.5948 \\
}

\paragraph{What can be paired exactly?}
The Position record and the separately stored Peak comparison agree in query order, instance labels and every Fix AP for all three stages. This covers 5,696 task--query pairs per stage and 15 vectors in total. In contrast, Side and Position differ even before compression on every task. Neither quantization nor the second pass alone can explain the difference. We did not recover the original window array for Side.

\paragraph{A one-pixel ambiguity.}
The Side path bounds the crop origin in the crop routine. Position first clips the floating-point center to the feasible interval and then applies the crop routine. Conversion to integer endpoints can differ at an edge. Applying both coordinate formulas to the same saved Position proposals and image sizes changes at least one endpoint in 4,865, 3,261 and 3,418 of 18,860 windows for SigLIP-B, OpenCLIP-L and DINOv2-L, respectively. The largest change is one pixel. This arithmetic check measures sensitivity to rounding. It cannot tell us which Side pixels were actually encoded or how many AP points they account for.

\paragraph{Reading the wider ledger.}
We located the recorded statistics for all 470 tests in the 51 families. Of 54 re-exported image comparisons, 33 match all six summary fields. Among the 21 others, 18 change an arm mean or the difference and three change only interval limits. The PQ128 row of Table~\ref{tab:resample54} pools families 30--33. Only 3 of 12 match all six fields. Within family 30, OpenCLIP image matches, SigLIP image changes on L2 and DINOv2 image changes on Fix. The 0.109-point shift concerns compressed L2 in family 31. Appendix~\ref{app:match} gives all 54 comparisons.

\clearpage
\section{Overall Gains and Size Contrasts on the Same Logo Queries}
\label{app:brands}
\paragraph{Which question does Peak answer?}
A gain over Peak need not favor tiny logos. We compare the recorded outcomes from Tables~\ref{tab:litwtests} and~\ref{tab:peakfinal} directly. This retrospective comparison has no new significance test.

\DFtable{tab:brand-direct}{Differences in points on 64 queries, using each index's own top 50. The first three numeric columns compare adaptive SF with Peak. The last two add to the final difference before rounding. T$-$L subtracts the Large effect from the Tiny effect. All includes intermediate sizes.}{llrrrrr}{&&\multicolumn{3}{c}{SF $-$ Peak}&\multicolumn{2}{c}{Final mAP components}\\\cmidrule(lr){3-5}\cmidrule(lr){6-7}Encoder&Group&First mAP&Recall@50&Final mAP&SF $-$ Fix&Fix $-$ Peak}{%
SigLIP-B & All & +1.606 & +1.187 & +1.456 & +0.844 & +0.612 \\
 & Tiny & +1.618 & +1.250 & +1.648 & +1.652 & -0.004 \\
 & Large & +1.216 & -1.930 & +2.795 & -2.643 & +5.438 \\
 & T$-$L & +0.402 & +3.180 & -1.147 & +4.295 & -5.442 \\
\midrule DINOv2-L & All & +1.085 & +0.960 & +1.087 & +0.445 & +0.642 \\
 & Tiny & +0.370 & +0.448 & +0.554 & +0.528 & +0.026 \\
 & Large & +4.062 & +1.083 & +0.713 & -0.411 & +1.124 \\
 & T$-$L & -3.692 & -0.634 & -0.159 & +0.940 & -1.098 \\
}

\paragraph{A fixed-width comparison within the same panel.}
All 65,416 proposed centers match between SF and Fix. Size changes can shift realized centers near an edge. Fix and Peak both use side 0.35 with different placement. Holding query weights and scores fixed, the two differences sum to the total by construction. This identity does not assign causes.

\DFtable{tab:brand-delete}{SF minus Peak after ZR. Signs count positive, tied and negative differences, first by query and then by the mean within each brand group. Median is over queries. Equal gives each group weight $1/53$. Min and Max are the extreme query-weighted means obtained by omitting one whole group at a time. All values except counts are mAP points.}{llccccrr}{Encoder&Group&Query signs&Brand signs&Median&Equal&Min&Max}{%
SigLIP-B & All & 43/0/21 & 35/0/18 & +0.92 & +1.52 & +1.28 & +1.76 \\
 & Tiny & 42/0/22 & 34/0/19 & +0.95 & +1.77 & +1.43 & +1.98 \\
 & Large & 11/36/17 & 11/28/14 & +0.00 & +1.90 & +1.35 & +3.63 \\
 & T$-$L & 38/0/26 & 34/0/19 & +0.75 & -0.13 & -1.65 & +0.18 \\
\midrule DINOv2-L & All & 44/0/20 & 36/0/17 & +0.36 & +1.01 & +0.89 & +1.23 \\
 & Tiny & 41/0/23 & 36/0/17 & +0.11 & +0.56 & +0.39 & +0.71 \\
 & Large & 27/7/30 & 25/5/23 & +0.00 & +0.55 & -0.06 & +1.52 \\
 & T$-$L & 33/0/31 & 28/0/25 & +0.01 & +0.01 & -0.97 & +0.60 \\
}

\paragraph{Does one brand drive the advantage?}
Forty-two groups have one query and eleven have two. For a total difference $D$ summed over 64 queries and group sum $D_g$ from $n_g$ queries, the retained mean is $(D-D_g)/(64-n_g)$. The overall mean remains positive after omitting any single group on both encoders. The T$-$L differences can change sign. These ranges measure sensitivity to individual groups. They are neither confidence intervals nor evidence of equivalence. A tolerance of $10^{-10}$ points treats floating-point noise as zero for the sign counts.

\paragraph{How the two encoders differ.}
For SigLIP-B, SF admits fewer Large positives than Peak but ranks the set better on average. For DINOv2-L the Large advantage falls from 4.06 to 0.71 points after revisiting. The final size difference against Wide also forms at different stages. For SigLIP-B it starts near 18 points and narrows to 13.73. For DINOv2-L it starts below one point and grows to 3.80. Neither recall nor the final contrast alone identifies a single mechanism.

\paragraph{Record alignment.}
We checked the same 64 query keys, 8,177 gallery IDs in order, 53 group assignments and positive counts across the two encoders and four layouts. All, Tiny and Large yield 1,536 rows. The relative area cutoffs are 0.06880213760855043 and 0.2729876723163842, with equality assigned to the larger group. The selection reference area is 0.13526567164179104. We matched each query by its source image ID, category ID and brand group.

\clearpage
\section{Separating Anchor Selection from Crop Centering}
\label{app:selectors}
\paragraph{Which operation changes?}
Fix and Peak differ in two operations. A selector picks four anchors, then a rule converts each anchor to a crop center. The archived comparison varies each operation separately. It reuses the Core image queries after inspection of the earlier results.

\paragraph{Four layouts at side 0.35.}
Let $C$ select four anchors by coverage and $P$ take the four separated saliency peaks of Appendix~\ref{app:peakdetails}. Use the selected patch directly ($a$) or center the crop on the newly covered mass ($m$). For $Pm$, take the peaks in selection order. At each step compute the marginal weights using the preceding peaks, and fall back to the anchor if the mass is zero. All centers are clipped at the image boundaries. $Cm$ is Fix and $Pa$ is Peak. This comparison keeps width fixed, unlike the adaptive SF comparison on logos.

\DFtable{tab:matched-factor}{ILIAS Core image queries. First-pass changes in mAP or recall at 50, in points. The first two columns change the selector, the next two change the center rule. The interaction subtracts the first column from the second. Each effect has its adjusted probability beneath it. Stars indicate $p<0.05$ after Holm correction over all 30 entries.}{llrrrrr}{Encoder&Metric&$Ca-Pa$&$Cm-Pm$&$Cm-Ca$&$Pm-Pa$&Interaction}{%
SigLIP-B & mAP & +1.314 & +1.605 & +1.933$^{*}$ & +1.641$^{*}$ & +0.291 \\
 & \textit{adj.} $p$ & 0.4224 & 0.1056 & 0.0060 & 0.0060 & 1.0000 \\
 & R50 & +1.083 & +1.450 & +0.698 & +0.331 & +0.367 \\
 & \textit{adj.} $p$ & 0.7867 & 0.1440 & 0.1176 & 1.0000 & 1.0000 \\
OpenCLIP-L & mAP & +0.536 & +1.152 & +0.899$^{*}$ & +0.283 & +0.616 \\
 & \textit{adj.} $p$ & 1.0000 & 0.1440 & 0.0240 & 1.0000 & 1.0000 \\
 & R50 & +1.154 & +1.529$^{*}$ & +0.503 & +0.128 & +0.375 \\
 & \textit{adj.} $p$ & 0.1440 & 0.0060 & 0.7829 & 1.0000 & 1.0000 \\
DINOv2-L & mAP & +1.285$^{*}$ & +1.578$^{*}$ & +0.246 & -0.047 & +0.292 \\
 & \textit{adj.} $p$ & 0.0322 & 0.0060 & 1.0000 & 1.0000 & 1.0000 \\
 & R50 & +1.939$^{*}$ & +2.453$^{*}$ & +0.618 & +0.104 & +0.514 \\
 & \textit{adj.} $p$ & 0.0060 & 0.0060 & 0.2278 & 1.0000 & 1.0000 \\
}

\paragraph{How the comparisons were formed.}
All four layouts store the global image and four local views with 128 code bytes each. Each fits its own quantizer. For each query the three paired fit differences (seeds 1729--1731) are averaged before computing a mean across 1,232 queries. The stored tests use 10,000 paired draws of the 1,000 instances, retaining query weights, with two-sided tail probabilities. Neither the fits nor the encoders provide independent query samples. No online crops enter this comparison.

\paragraph{How to read the effects.}
DINOv2-L gains in both mAP and recall from coverage at both center rules. For SigLIP-B the clearest mAP gains come from moving each crop to a centroid, even when starting from a peak. OpenCLIP-L shows a recall gain for coverage with centroid readout and an mAP gain for recentering coverage anchors. No interaction passes correction. Different patterns of significant effects do not establish differences between encoders. The much smaller marginal-versus-static weight differences in Appendix~A use two centroids, whereas the comparison here includes the anchor itself.

\DFtable{tab:matched-repeat}{Descriptive repeat on the two vision--language models, using the same three seed values. Entries are differences in points with the same column definitions as Table~\ref{tab:matched-factor}. No additional tests.}{llrrrrr}{Encoder&Metric&$Ca-Pa$&$Cm-Pm$&$Cm-Ca$&$Pm-Pa$&Interaction}{%
SigLIP-B & mAP & +1.090 & +1.358 & +1.817 & +1.549 & +0.268 \\
 & R50 & +0.986 & +1.513 & +0.997 & +0.470 & +0.527 \\
OpenCLIP-L & mAP & +0.691 & +1.000 & +0.791 & +0.482 & +0.309 \\
 & R50 & +1.467 & +1.666 & +0.584 & +0.386 & +0.198 \\
}

\paragraph{Numerical scope.}
The initial RTX 4090 run showed drift from earlier vision--language scores. An RTX 5090 repeat preserved all 20 signs, including unresolved effects. Both hardware and software differed. We keep the original tests. Neither run enters the five-task Peak family in Table~\ref{tab:follow_positions}.

\clearpage
\section{Holding the First-Pass Score or Candidate List Fixed}
\label{app:swaps}
\paragraph{Tracing Fix versus Peak.}
A bank determines both the top 50 and the initial scores used in the maximum with the three online scores. The archived comparisons below exchange these roles. Let $A$ denote Fix and $B$ denote Peak. In $Y_{ij}$, index $i$ supplies the candidate identities and the entire tail in its original order. Index $j$ supplies the offline score on those candidates. The query-specific crops for a given pair stay fixed. Average the change from exchanging lists over the two choices of scoring bank. This gives
\[
L=\tfrac12[(Y_{AA}-Y_{BA})+(Y_{AB}-Y_{BB})],\qquad
H=\tfrac12[(Y_{AA}-Y_{AB})+(Y_{BA}-Y_{BB})].
\]
The final gap is $L+H=Y_{AA}-Y_{BB}$. This accounting includes negative competitors and tail rank in $L$. It cannot identify a causal effect of recall alone. Table~\ref{tab:guidance}A instead fixes a single list and changes the localization map.

\DFtable{tab:swap-checks}{Image queries. Both banks store five 128-byte codes and crop at side 0.35. R is Fix minus Peak recall at 50, AA through BB are final mAP, $L$ is the list and tail contribution, $H$ the within-head score contribution, and $\Delta$ the final Fix minus Peak difference. Units are points. Entries use unrounded values. Only the R and $\Delta$ columns have tests.}{llrrrrrrrr}{Gallery&Encoder&R&AA&AB&BA&BB&$L$&$H$&$\Delta$}{%
Core & SigLIP-B & +1.80$^{*}$ & 71.58 & 70.93 & 70.02 & 70.03 & +1.230 & +0.317 & +1.55$^{*}$ \\
 & OpenCLIP-L & +2.10$^{*}$ & 78.73 & 78.57 & 77.03 & 77.06 & +1.608 & +0.060 & +1.67$^{*}$ \\
 & DINOv2-L & +2.44$^{*}$ & 54.30 & 54.22 & 52.55 & 52.59 & +1.686 & +0.020 & +1.71$^{*}$ \\
\midrule ABO & SigLIP-B & +2.22$^{*}$ & 34.36 & 34.10 & 33.86 & 33.56 & +0.516 & +0.283 & +0.80$^{*}$ \\
 & OpenCLIP-L & +1.89$^{*}$ & 36.50 & 36.50 & 36.06 & 36.10 & +0.420 & -0.020 & +0.40 \\
 & DINOv2-L & +1.87$^{*}$ & 24.86 & 24.81 & 24.23 & 24.22 & +0.614 & +0.028 & +0.64$^{*}$ \\
\midrule Holidays & SigLIP-B & -0.24 & 83.39 & 83.29 & 83.31 & 83.17 & +0.101 & +0.125 & +0.23 \\
 & OpenCLIP-L & -0.17 & 88.40 & 88.06 & 88.66 & 88.28 & -0.243 & +0.362 & +0.12 \\
 & DINOv2-L & +0.00 & 89.55 & 89.56 & 89.56 & 89.57 & -0.011 & -0.011 & -0.02 \\
\midrule CUTE & SigLIP-B & +0.56 & 61.60 & 63.66 & 62.08 & 63.76 & -0.284 & -1.868 & -2.15 \\
 & OpenCLIP-L & -0.56 & 70.70 & 71.58 & 70.73 & 71.57 & -0.014 & -0.860 & -0.87 \\
 & DINOv2-L & +0.00 & 69.79 & 70.93 & 69.80 & 71.05 & -0.066 & -1.197 & -1.26 \\
}

\DFtable{tab:swap-wide}{Companion outcomes in the same external records. Replace Peak by Wide (side 0.60). These differences also change window size. R and $\Delta$ have the same meaning as above.}{lrrrrrr}{&\multicolumn{2}{c}{SigLIP-B}&\multicolumn{2}{c}{OpenCLIP-L}&\multicolumn{2}{c}{DINOv2-L}\\\cmidrule(lr){2-3}\cmidrule(lr){4-5}\cmidrule(lr){6-7}Gallery&R&$\Delta$&R&$\Delta$&R&$\Delta$}{%
ABO & +2.82$^{*}$ & +0.45 & +1.98$^{*}$ & +0.31 & +3.00$^{*}$ & +0.77$^{*}$ \\
Holidays & -1.49$^{*}$ & -2.44$^{*}$ & -0.15 & -1.15$^{*}$ & +0.10 & -0.25 \\
CUTE & -0.93 & -1.94 & -0.56 & -0.76 & +0.00 & -0.54 \\
}

\paragraph{Scope and provenance.}
Core differences match the source records of Table~\ref{tab:follow_positions} (seed 1729). On Core, $L$ accounts for most of each gain. On CUTE, the negative $H$ accounts for most of each loss. We recovered these descriptive comparisons from earlier runs. They do not test the adaptive width or the relative size prediction.

\paragraph{External records.}
The custom Amazon Berkeley Objects (ABO) catalog split~\citep{collins2022abo} uses 818 queries against 3,492 images and 324 product groups. CUTE~\citep{kotar2023apple} uses 180 queries in the wild against 180 studio images, with one positive per query and 50 categories. Both splits had prior research use. INRIA Holidays~\citep{jegou2008hamming} uses 500 first-image queries, excluding each query itself from 1,491 images. In our copy, groups 1031 and 1039 are pixel duplicates. Their original labels remain separate but they form one resampling unit. Dropping both queries leaves all six final difference signs unchanged. We use precision at tie ends, not the leaderboard convention.

\paragraph{Uncertainty.}
Stars denote archived Holm $p<0.05$. Core retains its original 15 tests. For ABO and Holidays, the two tables together retain one family of 12 tests per gallery, with paired draws of 324 and 499 groups respectively. Each uses 10,000 draws after averaging fits 1729--1731 within query. CUTE is descriptive. No adjustment covers the retrospective selection of these diagnostics. All numbers condition on the recorded fits and galleries.

\clearpage
\section{A Row Key for the Historical Sensitivity Check}
\label{app:match}
\paragraph{What is verifiable?}
For each of the 470 comparisons we located the recorded difference, interval endpoints and raw probability and checked the adjusted value against the historical ledger. A test summary can be verified even when the observations behind it cannot be recovered. Table~\ref{tab:matchfields} covers the 54 image comparisons in Table~\ref{tab:resample54}. Each entry is identified by family number and encoder, all with ILIAS image queries.

\DFtable{tab:matchfields}{Flags compare the original and later summaries with individual queries as sampling units. A dash means all six fields match at the recorded precision. The pair of numbers gives the original adjusted $p$ and the adjusted $p$ after grouping the later export by instance. The latter can differ even when all six fields agree. Probabilities are rounded here to four decimal places.}{rlcrcrcr}{&&\multicolumn{2}{c}{SigLIP-B}&\multicolumn{2}{c}{OpenCLIP-L}&\multicolumn{2}{c}{DINOv2-L}\\\cmidrule(lr){3-4}\cmidrule(lr){5-6}\cmidrule(lr){7-8}ID&Comparison&Flags&Orig./group&Flags&Orig./group&Flags&Orig./group}{%
5 & DF vs L1+ZR & BDLU & 0.0022/0.0022 & -- & 0.0022/0.0022 & -- & 0.0022/0.0022 \\
6 & DF vs Wide+ZR & BDLU & 0.0022/0.0022 & -- & 0.0022/0.0022 & -- & 0.0022/0.0022 \\
\midrule 8 & Direct .35 & DU & 0.0016/0.0016 & -- & 0.0016/0.0016 & -- & 0.8675/0.8729 \\
9 & Direct .45 & BDLU & 0.0016/0.0016 & -- & 0.0016/0.0016 & U & 0.4408/0.5079 \\
10 & Static .35 & A & 0.0016/0.0016 & -- & 0.0016/0.0016 & -- & 1.0000/1.0000 \\
11 & Static .45 & DU & 0.0016/0.0016 & -- & 0.0024/0.0016 & -- & 1.0000/1.0000 \\
\midrule 12 & Marg. vs KM .35 & L & 0.0016/0.0016 & -- & 0.0016/0.0016 & -- & 0.7613/0.8399 \\
13 & Marg. vs KM .45 & L & 0.0016/0.0016 & -- & 0.0016/0.0016 & -- & 0.9233/0.9947 \\
14 & Marg. vs Vor. .35 & -- & 0.0016/0.0016 & -- & 0.0016/0.0016 & -- & 0.1963/0.2656 \\
15 & Marg. vs Vor. .45 & -- & 0.0016/0.0016 & -- & 0.0016/0.0016 & -- & 0.3368/0.4320 \\
\midrule 29 & Fix FP vs L2 FP & BDLU & 0.0010/0.0010 & -- & 0.0010/0.0010 & -- & 0.0108/0.0194 \\
30 & Fix PQ vs L2 FP & BDLU & 0.0010/0.0096 & -- & 0.0010/0.0010 & ADLUP & 0.0722/0.1068 \\
31 & DF PQ vs L2 PQ & BDLU & 0.0010/0.0010 & -- & 0.0010/0.0010 & BDLU & 0.0020/0.0036 \\
32 & DF PQ vs L2 FP & BDLUP & 0.1972/0.2924 & D & 0.0010/0.0010 & -- & 0.8477/0.8771 \\
33 & DF PQ vs L2 PQ+ZR & BDLUP & 0.3492/0.3978 & BDLUP & 0.4534/0.4914 & BDLU & 0.0140/0.0190 \\
\midrule 34 & INT8 & BDLU & 0.0010/0.0010 & -- & 0.0010/0.0010 & -- & 0.0010/0.0010 \\
\midrule 38 & DF vs SG(SF) & -- & 0.0010/0.0010 & -- & 0.0010/0.0010 & -- & 0.0010/0.0010 \\
39 & DF vs SG(L2) & BDLU & 0.0010/0.0010 & -- & 0.0010/0.0010 & -- & 0.0010/0.0010 \\
}

\paragraph{Flag definitions.}
A or B marks a change in the left or right arm mean. D marks the difference, L and U the lower and upper limits, and P the unadjusted probability. Their respective counts are 2, 13, 17, 16, 17 and 4. Flags can overlap. A difference computed before rounding may change even when neither rounded arm changes. Of the 21 rows with flags, 18 involve A, B or D and three concern interval endpoints alone.

\paragraph{Reading the family IDs.}
Number the two halves of Table~\ref{tab:app_holm} down the left block and then down the right. Families 5 and 6 allow equal revisits. Families 8--11 compare greedy selection with alternating medoids at matched direct or static readout. Families 12 and 13 use marginal centering against static medoids. Families 14 and 15 use a Voronoi control. Families 29--34 compare storage and visit rules. FP denotes FP16. PQ uses 128 bytes per view. Fix and DF in these rows include the second pass. Family 34 uses INT8 and static L2. SG denotes the adapted SuperGlobal procedure on the indicated bank.

\paragraph{Why a decision can persist.}
In family 30 the SigLIP image comparison moves from $+1.7887$ to $+1.7815$ points. The raw query-level probability is unchanged at 0.0004. With grouped sampling, the adjusted probability rises to 0.0096, still below 0.05. DINOv2-L remains unresolved. The two text entries retain their historical probabilities in this sensitivity check. The separate five-row Side comparison in Table~\ref{tab:bank-pairs} reports its own endpoints, including a different SigLIP text L2 mean.

\paragraph{Scope of the numerical audit.}
We checked the 470 historical summaries, all 126 members of the 18 affected families, and the six fields described above. Each of the 108 arm references in the 54 later pairs resolves to one of 75 stored AP vectors. These later matches do not certify any of the 54 original vector pairs. The fixed-side records separately map the five tasks in Tables~\ref{tab:guidance}B, \ref{tab:follow_side}, \ref{tab:follow_centers} and~\ref{tab:follow_positions}.

\end{document}